\documentclass[11pt]{article}
\usepackage[margin=1in]{geometry}
\usepackage[T1]{fontenc}
\usepackage{hyperref}

\RequirePackage{amsthm,amsmath,amsfonts,amssymb}
\RequirePackage[authoryear,round]{natbib}
\RequirePackage{graphicx}
\RequirePackage{algorithm,algorithmic}
\RequirePackage{booktabs}

\newtheorem{theorem}{Theorem}
\newtheorem{lemma}{Lemma}
\newtheorem{proposition}{Proposition}
\newtheorem{corollary}{Corollary}

\theoremstyle{definition}
\newtheorem{remark}{Remark}

\def\bR{\mathbb{R}}
\def\mE{\mathbb{E}}
\def\bP{\mathbb{P}}
\def\mQ{\mathbb{Q}}
\def\bx{{\bf x}}
\def\by{{\bf y}}
\def\bz{{\bf z}}
\def\bb{{\bf b}}
\def\bu{{\bf u}}
\def\bs{{\bf s}}
\def\bm{{\bf m}}
\def\br{{\bf r}}
\def\bw{{\bf w}}
\def\bA{{\bf A}}
\def\bS{{\bf S}}
\def\bC{{\bf C}}
\def\bM{{\bf M}}
\def\bI{{\bf I}}
\def\bV{{\bf V}}
\def\bGamma{\boldsymbol{\Gamma}}
\def\bzeta{\boldsymbol{\zeta}}
\def\bLambda{\boldsymbol{\Lambda}}
\def\bfeta{\boldsymbol{\eta}}
\def\bSigma{\boldsymbol{\Sigma}}
\def\bxi{\boldsymbol{\xi}}
\def\bF{{\bf F}}
\def\bB{{\bf B}}
\def\bG{{\bf G}}
\def\bH{{\bf H}}
\def\bh{{\bf h}}
\def\bn{{\bf n}}
\def\bv{{\bf v}}
\def\bbeta{\boldsymbol{\beta}}
\def\bD{{\bf D}}
\newcommand{\mM}{\mathbb{M}}
\newcommand{\Nor}{\mathcal{N}}
\newcommand{\rhoh}{\hat{\rho}}
\numberwithin{equation}{section}
\def\bdelta{\boldsymbol{\delta}}
\def\bmu{\boldsymbol{\mu}}
\def\bell{\boldsymbol{\ell}}

\begin{document}

\title{When Are Lifted Schr\"odinger Bridges between Gaussian Mixtures Optimal? Sharp Asymptotics and Two-Sided Bounds}
\author{Hanwen Huang\thanks{Department of Biostatistics, Data Science and Epidemiology, Medical College of Georgia, Augusta University. Email: HHUANG1@augusta.edu}}
\date{}
\maketitle

\begin{abstract}
Lifted constructions are the standard way to build Schr\"odinger bridges (SBs) between Gaussian mixtures: they couple the mixture labels, join the components by Gaussian bridges, and possibly take a Markovian projection. We determine when such constructions are optimal and how much they lose otherwise. As the noise $\varepsilon$ vanishes, their relative error converges, uniformly over label couplings, to an explicit constant, which is zero if and only if a single affine map carries every source component to a target component of equal weight. At fixed noise and growing separation $s$, the answer depends on the weights. If they match and a cycle condition holds, the error decays like $e^{-cs^2}$. If not, the error of the best lifted mixture is $\varkappa s/(2\varepsilon)+O(1)$, where $\varkappa>0$ is given by optimal cuts of the components through semi-discrete transport, and Markovian projection only lowers the slope to $\varkappa_M\in(0,\varkappa]$, an integrated estimation error in a Gaussian channel. After rescaling, this is a joint small-noise limit in which the components shrink at the scale of the entropic blur; we expand the optimal value to constant order and construct a feasible cut-and-bridge coupling whose error vanishes. The analysis uses a two-sided bound: every positive potential gives a lower bound whose gap to any feasible process is the sum of their path-space errors, and $K$-component mixture potentials make this gap converge to the primal error at rate $O(K^{-1/d}\log^2K)$. Experiments confirm the predicted constants.
\end{abstract}



\section{Introduction}\label{sec:intro}

The Schr\"odinger bridge (SB) problem asks for the path measure closest in relative entropy to a reference diffusion, subject to prescribed marginals at two times \citep{Leonard2014}. It underlies recent methods for generative modeling, image translation, and the recovery of dynamics from snapshot data \citep{debortoli2023diffusion,chen2023likelihood,shi2023diffusion,tong2024}. Except in the Gaussian case \citep{bunne2023schrodingerbridgegaussianmeasures,huang2025closedform,zhang2025nonequilibrium}, the SB is not available in closed form, and it is approximated by iterative or learned solvers.

Gaussian mixtures are the natural next case, and they have received much recent attention. \citet{rapakoulias2024gmmflow,rapakoulias2026discrete}, \citet{ganguly2026lifted} and \citet{delmoral2026bridging} couple the mixture labels, join each pair of components by a Gaussian SB, and in some cases replace the resulting mixture by its Markovian projection. These \emph{lifted} constructions are cheap and feasible, so their divergences bound the optimal value from above. On the other side, \citet{korotin2024light} and \citet{gushchin2024light} parameterize the Schr\"odinger potential by a Gaussian mixture. Neither line of work says how far its solution is from the SB. \citet{ganguly2026lifted} compare with a grid solution in one dimension and list a sharper analysis of the gap as an open problem.

This paper answers the question of when lifted constructions are optimal, and by how much they miss when they are not. In probabilistic terms, the question is how much is lost when an entropic coupling between two multimodal laws is forced to respect their component structure, and how much more when the process is also required to be Markov with a drift that is a posterior average. The answers involve three classical objects: the mixture Wasserstein distance, semi-discrete optimal transport inside the components, and the minimum mean squared error of a Gaussian channel. Write $\mQ^\pi$ for the lifted mixture with label coupling $\pi$, $\mM^\pi$ for its Markovian projection, $V^\star$ for the optimal value, and $s$ for the separation of the components. The main results can be summarized as follows.

\begin{quote}
\textbf{Main results} (Theorems~\ref{thm:tight} and~\ref{thm:smallnoise}--\ref{thm:markov}).
\begin{enumerate}
\item[(i)] \emph{Small noise.} As $\varepsilon\to0$ at fixed marginals, the relative errors $\inf_\pi D(\mQ^\pi\|\bP)/V^\star-1$ and $\inf_\pi D(\mM^\pi\|\bP)/V^\star-1$ converge to explicit constants $\delta_Q\ge\delta_M\ge0$. Both vanish if and only if a single affine map with symmetric positive definite linear part carries every source component to a target component of equal weight.
\item[(ii)] \emph{Large separation, matched weights.} At fixed $\varepsilon$, if the weights match and a cycle condition holds, the error of the diagonal lifted mixture is at most $Ce^{-cs^2}$.
\item[(iii)] \emph{Large separation, mismatched weights.} At fixed $\varepsilon$, if no bijection of the components preserves the weights, then $\inf_\pi D(\mQ^\pi\|\bP)-V^\star=\varkappa s/(2\varepsilon)+O(1)$, where $\varkappa>0$ is an explicit optimal-cut constant. Markovian projection does not remove this error: $\inf_\pi D(\mM^\pi\|\bP)-V^\star=\varkappa_M s/(2\varepsilon)+o(s)$, where $0<\varkappa_M\le\varkappa$ is given by an integrated estimation error of the label in a Gaussian channel. The constant term is also explicit: $V^\star=\frac{s^2M_\star}{2\varepsilon}+\frac{s\,m_\star}{2\varepsilon}+c_0+o(1)$, where $c_0$ is the value of independent SBs between the cut pieces of the components, and a cut-and-bridge coupling built from these pieces has an error that tends to zero.
\item[(iv)] \emph{Detection.} In each regime, mixture potentials give lower bounds whose gap to the lifted upper bound converges to the primal error, so the regime is identified by computable quantities.
\end{enumerate}
\end{quote}

Part (i) rests on a rigidity property of the projected velocity field: its action equals the optimal one only if all the component transport maps coincide with a single affine map. Part (iii) identifies the mechanism behind the error. A label coupling sends a fixed fraction of a source component to each target, and each fraction has the shape of the whole component; the SB instead cuts the component and sends the part nearest each target to that target. The gain from such cuts is the value of a semi-discrete optimal transport problem between a Gaussian and the discrete law of the destinations, and $\varkappa$ adds these gains over the components.

The tool behind (ii) and (iv) is a two-sided bound built from a single target-side potential. By the classical $h$-transform theory \citep{Pavon1989,DaiPra1991,Leonard2014}, any positive measure $R$ on the target space defines a Markov bridge $\mQ_R$ whose drift is $\sigma(t)^2\nabla\log\rho_t$, with $\rho_t$ the reference expectation of $R$; the SB is the case $R=R^\star$. We show that the path-space divergence $D(\mQ^\star\|\mQ_R)$ equals a concave semi-dual gap. This one identity gives a two-sided certificate: every potential yields a lower bound on the optimal value, every feasible process an upper bound, and the width of the interval is exactly the sum of their path-space errors. The two inequalities are weak duality for entropic optimal transport \citep{Leonard2014,nutz2021introduction}, and the representation of the duality gap as a divergence is standard for the static problem. What the identity adds is the split of the gap into the path-space errors of the primal and the dual processes, which makes the gap informative about each solution. We show that the lower bound is asymptotically tight for Gaussian mixtures.

\paragraph{Contributions.}
\begin{enumerate}
\item \emph{When lifted constructions are optimal (Section~\ref{sec:whenlifted}).} The small-noise limits of lifted mixtures and of their Markovian projections are $\mathrm{MW}_2^2/W_2^2-1$ and $2\min_\pi A(\pi)/W_2^2-1$, uniformly over label couplings, and they vanish exactly under the affine rigidity condition above (Theorem~\ref{thm:smallnoise}). At fixed noise, with matched weights and a cycle condition on the means, the error decays like $e^{-cs^2}$ and a mixture potential certifies this (Theorem~\ref{thm:separation}). With mismatched weights, the error of the best lifted mixture is $\varkappa s/(2\varepsilon)+O(1)$, and the proof also gives the second-order expansion of $V^\star$ in $s$ (Theorem~\ref{thm:mismatch}); the constant term follows from a cut-and-bridge construction (Theorem~\ref{thm:expansion}), and the error of Markovian projections grows like $\varkappa_M s/(2\varepsilon)$ with $0<\varkappa_M\le\varkappa$ (Theorem~\ref{thm:markov}).
\item \emph{Two-sided bounds and their tightness (Section~\ref{sec:certificate}).} For any feasible process $\mQ$ and any potential $\rho$, the values $J(\rho)$ and $D(\mQ\|\bP)$ bracket the optimal value, and the width equals $D(\mQ\|\mQ^\star)+D(\mQ^\star\|\mQ_R)$. For Gaussian-mixture marginals both ends are computable, with lifted constructions at the upper end and mixture potentials at the lower end. The log of the Schr\"odinger potential grows at most quadratically and its gradient at most linearly, the dual error of any potential is bounded by a log-variance, and together these give $V^\star-J_K\le CK^{-1/d}(\log K)^2$ for the best $K$-component mixture potential (Theorem~\ref{thm:tight}).
\item \emph{Supplementary results.} The supplement shows that any positive potential generates a Markov bridge with an exact mixture-of-bridges transition kernel, which is the SB between its own marginals, and that its divergence from the SB is the semi-dual gap and a time-weighted drift error. It also gives an explicit family of non-Gaussian SBs under affine references, and, for potentials fitted on $n$ samples, a finite-sample bound, a rate $n^{-1/(d+6)}$ up to logarithms, and a weighted chi-square limit law for $n$ times the error whose mean exceeds the paired-data value $p/2$ by the cost of unpaired marginals.
\end{enumerate}

\paragraph{Organization.} Section~\ref{sec:background} sets out notation and the bridges generated by a potential. Section~\ref{sec:certificate} develops the two-sided bounds, the lifted constructions and mixture potentials that make them computable, and the tightness of the lower bound. Section~\ref{sec:whenlifted} contains the main results on the optimality of lifted constructions. Section~\ref{sec:numerics} reports experiments, Section~\ref{sec:discussion} discusses limitations, and Appendix~\ref{app:proofs} contains the proofs for Section~\ref{sec:whenlifted}; those for Section~\ref{sec:certificate} are in the supplement. The supplement contains the general theory of bridges generated by a potential (Sections~\ref{sec:exact} and~\ref{sec:stability}), the explicit family (Section~\ref{sec:family}), potentials fitted on samples (Section~\ref{sec:stat}), and further experiments.

\paragraph{Relation to prior work.}
The drift in terms of $\rho_t$ alone is classical in the $h$-transform theory of SBs \citep{Pavon1989,DaiPra1991,Leonard2014}. Its empirical version for a Brownian reference is the \emph{Sinkhorn bridge} of \citet{pooladian2024plugin}, who also give statistical rates. The relation of the supplementary results to \citet{korotin2024light} and \citet{gushchin2023building} is discussed in the supplement.

For prescribed mixture marginals, the feasible constructions used in Section~\ref{sec:certificate} are those of \citet{rapakoulias2024gmmflow,rapakoulias2026discrete}, \citet{ganguly2026lifted} and \citet{delmoral2026bridging}: a label coupling, component Gaussian bridges, and in some cases a Markovian projection with posterior-averaged drift. They provide upper bounds, a projection-gap identity, and optimality within the class of component-respecting bridges, but no lower bound on the unconstrained SB value. \citet{ganguly2026lifted} compare against a grid solution in one dimension and list a sharper analysis of the gap as future work. The mixture potentials of \citet{korotin2024light} and \citet{gushchin2024light} provide the dual side. The sandwich itself is weak duality and is classical. To our knowledge, its use with these two families of solutions as a computable bound, the decomposition of its width into path-space errors, and the resulting analysis of the suboptimality of lifted constructions are new.

Our asymptotic results belong to the study of small-noise limits of entropic optimal transport. For fixed marginals, $\varepsilon V^\star_\varepsilon\to\frac12W_2^2$ \citep{mikami2004monge,leonard2012schrodinger,carlier2017convergence}, and the next terms of the expansion of the entropic cost are known under regularity assumptions \citep{conforti2021formula,pal2024difference,chizat2020faster}. For semi-discrete marginals, the correction comes from boundary layers at the faces of the Laguerre cells \citep{altschuler2022asymptotics,delalande2022nearly}. These results concern the optimal value. Theorem~\ref{thm:smallnoise} concerns, in the same limit, the value of a constrained class, and its content is a rigidity statement. The large-separation results are also small-noise results, but in a regime that fixed-marginal expansions do not cover. Rescaling space by $1/s$ turns the separated family into mixtures whose components shrink toward point masses at rate $1/s$, under the noise $\varepsilon/s^2$, so that the widths of the components and the entropic blur are of the same order (Remark~\ref{rem:scaling}). In this critical regime the first correction to the transport cost is of order $s^{-1}$, which is the square root of the rescaled noise, and it is given by semi-discrete transport \citep{aurenhammer1998minkowski,kitagawa2019convergence} within each component (Theorems~\ref{thm:mismatch} and~\ref{thm:expansion}).

Two further connections are used below. The Markovian projection $\mM^\pi$ is the mimicking process of \citet{gyongy1986mimicking} and \citet{brunick2013mimicking}, which also underlies the bridge-matching methods of \citet{peluchetti2023diffusion} and \citet{shi2023diffusion}. The slope $\varkappa_M$ of its error is an integral of the minimum mean squared error of a Gaussian channel with a finitely supported input, the object of the I-MMSE relation of \citet{guo2005mutual}; see also \citet{wu2012functional}. For the Gaussian building blocks we use the closed forms of \citet{dowson1982frechet}, \citet{olkin1982distance} and \citet{givens1984class} for transport, and of \citet{janati2020entropic}, \citet{mallasto2022entropy} and \citet{bunne2023schrodingerbridgegaussianmeasures} for entropic transport; general background on SBs and entropic transport is in \citet{Leonard2014}, \citet{chen2021stochastic} and \citet{nutz2021introduction}.

\section{Background and notation}\label{sec:background}

Let $\bP$ be the law on $C([0,1],\bR^d)$ of
\begin{equation}\label{eq:ref}
d\bx_t=\bb(\bx_t,t)\,dt+\sigma(t)\,d\bw_t,\qquad \bx_0\sim\mu_0,
\end{equation}
with $\sigma(t)>0$ continuously differentiable and $\bb$ continuous and globally Lipschitz in $\bx$ uniformly in $t$. We assume a transition density $q(s,\bx,t,\by)$ that is positive for $s<t$ and continuously differentiable in $\bx$, and we write $\bs_{\by}(t,\bx)=\nabla_{\bx}\log q(t,\bx,1,\by)$. The reference bridge from $(s,\bx)$ to $(u,\by)$, written $\bP^{s,\bx;u,\by}$, has time-$t$ density
\begin{equation}\label{eq:bridge}
\frac{q(s,\bx,t,\bz)\,q(t,\bz,u,\by)}{q(s,\bx,u,\by)},\qquad s<t<u,
\end{equation}
and $g_t(\bz,\bx_0,\bx_1)$ denotes this density for $(s,u)=(0,1)$.

The SB problem minimizes $D(\mQ\|\bP)$ over path measures with marginals $\mu_0,\mu_1$. By the chain rule for relative entropy, the solution is $\mQ^\star=\int\bP^{0,\bx_0;1,\bx_1}\mu^\star(d\bx_0,d\bx_1)$, where the coupling $\mu^\star$ solves the static problem \citep{Leonard2014}. Under standard finiteness conditions \citep{csiszar1975divergence,ruschendorf1993note}, $\mu^\star$ has the form
\begin{equation}\label{eq:factor}
\mu^\star(d\bx_0,d\bx_1)=\rhoh_0(\bx_0)\,q(0,\bx_0,1,\bx_1)\,\lambda_0(d\bx_0)\,R^\star(d\bx_1).
\end{equation}
When $\lambda_0$ is Lebesgue measure and $R^\star$ has a density $\rho_1$, \eqref{eq:factor} is the familiar factorization $\mu^\star(\bx_0,\bx_1)=\rhoh_0(\bx_0)\,q(0,\bx_0,1,\bx_1)\,\rho_1(\bx_1)$; by \eqref{eq:rhot} below, $\rho_1$ is the value at $t=1$ of $\rho_t$ for $R=R^\star$. We allow $\lambda_0$ and $R^\star$ to be general positive measures. Lebesgue densities and finitely supported measures are then treated together, and the latter is the case of empirical marginals.

For a positive measure $R$ on $\bR^d$ we define the two space--time functions
\begin{equation}\label{eq:rhot}
\rho_t(\bx)=\int q(t,\bx,1,\by)\,R(d\by),\qquad \rhoh_t(\bx)=\int q(0,\bx_0,t,\bx)\,\rhoh_0(\bx_0)\,\lambda_0(d\bx_0),
\end{equation}
assuming throughout that $\rho_t$ is finite and that differentiation under the integral sign is valid (both hold, for instance, when $R$ is finitely supported or is a finite Gaussian mixture and $q$ is Gaussian). We associate with $R$ the terminal posterior
\begin{equation}\label{eq:post}
w_t(d\by\mid\bx)=\frac{q(t,\bx,1,\by)\,R(d\by)}{\rho_t(\bx)}.
\end{equation}

\paragraph{Bridges generated by a potential.} For a positive measure $R$ and an initial law $\mu_0$, with $\rho_0$ positive and finite, define
\begin{equation}\label{eq:mur}
\mu_R(d\bx_0,d\by)=\mu_0(d\bx_0)\,w_0(d\by\mid\bx_0),\qquad
\mQ_R=\int\bP^{0,\bx_0;1,\by}\,\mu_R(d\bx_0,d\by),
\end{equation}
and let $\nu_R$ be the second marginal of $\mu_R$. The process $\mQ_R$ is Markov, its transitions are mixtures of reference bridges, and it is the SB between $\mu_0$ and $\nu_R$ (Theorem~\ref{thm:exact} of the supplement). It is the Doob $h$-transform of $\bP$ with $h=\rho_t$ \citep{Pavon1989,DaiPra1991,jamison1975markov}, and it solves \eqref{eq:ref} with the added drift
\begin{equation}\label{eq:reduced}
\bu(\bx,t)=\sigma(t)^2\nabla\log\rho_t(\bx)=\sigma(t)^2\int\bs_{\by}(t,\bx)\,w_t(d\by\mid\bx).
\end{equation}
The SB is $\mQ^\star=\mQ_{R^\star}$. For a reference measure $\lambda$ on the target space and $\rho=dR/d\lambda$, define the semi-dual functional
\begin{equation}\label{eq:semidual}
J(\rho)=\int\log\rho\,d\mu_1-\int\log\rho_0\,d\mu_0,\qquad\rho_0(\bx)=\int q(0,\bx,1,\by)\,\rho(\by)\,\lambda(d\by).
\end{equation}
It is invariant under $\rho\mapsto c\rho$, and it is concave in $\log\rho$ because $\log\rho\mapsto\log\rho_0$ is a log-integral of exponentials. Its gap measures the error of $\mQ_R$ on path space: $D(\mQ^\star\|\mQ_R)=J(\rho^\star)-J(\rho)$, and under an entropy condition this equals the drift error $\frac12\int_0^1\mE_{\mQ^\star}\|\bu^\star(\bx_t,t)-\bu_\rho(\bx_t,t)\|^2\sigma(t)^{-2}\,dt$ (Theorem~\ref{thm:stability} of the supplement).

\section{Two-sided bounds for prescribed Gaussian mixtures}\label{sec:certificate}

We now take the marginals as given,
\begin{equation}\label{eq:gmmmarg}
\mu_0=\sum_{i=1}^{I_0}\alpha_i\,\Nor(\bm^0_i,\bS^0_i),\qquad \mu_1=\sum_{j=1}^{I_1}\beta_j\,\Nor(\bm^1_j,\bS^1_j),
\end{equation}
with positive weights and positive definite covariances, and we ask how close a computable process can be shown to be to the SB between them. The SB between two such mixtures is not known in closed form \citep{ganguly2026lifted}. Two lines of work give computable approximations. On the primal side, \citet{rapakoulias2024gmmflow}, \citet{rapakoulias2026discrete}, \citet{ganguly2026lifted} and \citet{delmoral2026bridging} couple the mixture labels, join each pair of components by a Gaussian SB, and in some cases replace the resulting mixture by its Markovian projection; \citet{chen2019gmmot} use the same idea for unregularized transport. These processes have the prescribed marginals, so their divergences bound the optimal value from above. \citet{delmoral2026bridging} show that the label construction is optimal among bridges that respect the components, a class that need not contain the SB. On the dual side, \citet{korotin2024light} and \citet{gushchin2024light} parameterize the potential by a Gaussian mixture and maximize the semi-dual from samples. Neither line gives a lower bound on the optimal value, and so neither can say how far its solution is from the SB. Theorem~\ref{thm:certificate} below supplies the missing piece: every potential gives a lower bound, and together the two sides give a computable interval for the optimal value whose width bounds the error of both solutions.

Let $\bP^{\mu_0}$ denote the reference \eqref{eq:ref} started from $\mu_0$, and let
\begin{equation}\label{eq:vstar}
V^\star=\inf\big\{D(\mQ\|\bP^{\mu_0}):\ \mQ_0=\mu_0,\ \mQ_1=\mu_1\big\}.
\end{equation}
By the chain rule, $V^\star$ equals the static value $\inf_\gamma D(\gamma\|\mu_0\otimes q)$ over couplings $\gamma$ of $(\mu_0,\mu_1)$, where $(\mu_0\otimes q)(d\bx,d\by)=\mu_0(d\bx)\,q(0,\bx,1,\by)\,d\by$. It differs from the objective of Section~\ref{sec:background} by the constant $D(\mu_0\|\bP_0)$.

\begin{theorem}[Two-sided certificate]\label{thm:certificate}
Let $\mu_0,\mu_1$ be probability measures with $V^\star<\infty$. Let $\mQ$ be a path measure with marginals $\mu_0$ and $\mu_1$ and $D(\mQ\|\bP^{\mu_0})<\infty$. Let $\rho$ be a positive function with $\log\rho\in L^1(\mu_1)$ and $\log\rho_0\in L^1(\mu_0)$, where $\rho_0$ is defined in \eqref{eq:semidual} with $\lambda$ the Lebesgue measure, and let $R=\rho\,d\by$. Then
\begin{equation}\label{eq:certid}
D(\mQ\|\bP^{\mu_0})-J(\rho)=D(\mQ\|\mQ_R).
\end{equation}
Consequently,
\begin{equation}\label{eq:sandwich}
J(\rho)\le V^\star\le D(\mQ\|\bP^{\mu_0}).
\end{equation}
If, in addition, the SB $\mQ^\star=\mQ_{R^\star}$ exists and its potential $\rho^\star$ satisfies the same integrability conditions, then $V^\star=J(\rho^\star)=\sup_\rho J(\rho)$ and
\begin{equation}\label{eq:gapsplit}
D(\mQ\|\bP^{\mu_0})-J(\rho)=D(\mQ\|\mQ^\star)+D(\mQ^\star\|\mQ_R).
\end{equation}
\end{theorem}

The proof (Section~\ref{app:certificate} of the supplement) rests on the density $d\mQ_R/d\bP^{\mu_0}=\rho(\bx_1)/\rho_0(\bx_0)$: its logarithm is separable, so its expectation is $J(\rho)$ under every process with marginals $\mu_0$ and $\mu_1$. The sandwich \eqref{eq:sandwich} is weak duality between the static entropic problem and its semi-dual \citep{Leonard2014,nutz2021introduction}, and \eqref{eq:certid} is the corresponding duality-gap identity, lifted to path space. We state it in this form because the decomposition \eqref{eq:gapsplit} is what the rest of the section uses.

The theorem holds for any reference of Section~\ref{sec:background} and any marginals; Gaussian mixtures are what make both sides computable. We call the width $D(\mQ\|\bP^{\mu_0})-J(\rho)$ of the interval the \emph{gap}. By \eqref{eq:gapsplit} it is the sum of the path-space errors of the primal process $\mQ$ and the dual process $\mQ_R$, so a small gap certifies both. A large gap does not say which side is responsible; in Section~\ref{sec:numerics} we locate it with an independent ground truth. By \eqref{eq:certid}, the gap is also the divergence $D(\mQ\|\mQ_R)$ between the two solutions. The dual process is not feasible, but it is the exact SB between $\mu_0$ and $\nu_R$ (Theorem~\ref{thm:exact}(c)), and $D(\mu_1\|\nu_R)\le D(\mQ^\star\|\mQ_R)\le$ gap by Theorem~\ref{thm:stability}.

\paragraph{Exact and computed values.} Theorem~\ref{thm:certificate} relates exact integrals. For Gaussian mixtures, $J(\rho)$ and $D(\mQ\|\bP^{\mu_0})$ are expectations of smooth functions with Gaussian tails. We evaluate them by Gauss--Hermite and Gauss--Legendre quadrature in low dimension, and by Monte Carlo on independent samples, with a standard error, in higher dimension. The numbers reported in Section~\ref{sec:numerics} are therefore approximations of the bounds. Their accuracy is checked by re-evaluating with finer rules, but it is not bounded rigorously. We use ``certificate'' for the identity \eqref{eq:certid} and ``bound'' for its two sides; neither term refers to a computer-assisted proof.

\paragraph{Reduction to a Brownian reference.} For the affine reference \eqref{eq:affine}, let $T(\by)=(\by-\bzeta_{0,1})/\tau_{0,1}$ and $\varepsilon'=v_{0,1}/\tau_{0,1}^2$. Then $q(0,\bx,1,\by)\,d\by=\Nor(T(\by);\bx,\varepsilon'\bI)\,d T(\by)$. The bijection $(\bx,\by)\mapsto(\bx,T(\by))$ therefore maps $\mu_0\otimes q$ to the corresponding measure for a Brownian motion with variance $\varepsilon'$ per unit time, and it maps couplings of $(\mu_0,\mu_1)$ to couplings of $(\mu_0,T_\#\mu_1)$. Relative entropy is invariant under bijections, so the two static problems have the same value and corresponding solutions. Since $T$ is affine, $T_\#\mu_1$ is again a Gaussian mixture. A lower bound for the Brownian problem is thus a lower bound for the affine one. An upper bound transfers as well: map the endpoint coupling of a feasible Brownian process by the inverse bijection and join its endpoints by bridges of \eqref{eq:affine}; by the chain rule the result is feasible and its divergence is the static divergence, which is at most that of the original process. In the rest of the paper we therefore take the reference to be $d\bx_t=\sqrt{\varepsilon}\,d\bw_t$, with $q(0,\bx,1,\by)=\Nor(\by;\bx,\varepsilon\bI)$.

\subsection{Lower bounds from mixture potentials}\label{sec:lower}

Take
\begin{equation}\label{eq:mixpot}
\rho_\theta(\by)=\sum_{k=1}^K\exp\big(c_k+\bfeta_k^\top\by-\tfrac12\by^\top\bLambda_k\by\big),\qquad \bI+\varepsilon\bLambda_k\succ0,
\end{equation}
with symmetric matrices $\bLambda_k$ that need not be positive definite. This precision form contains the cases of Remark~\ref{rem:gaussian}. Gaussian integration gives
\begin{equation}\label{eq:mixpot0}
\rho_{\theta,0}(\bx)=\sum_{k=1}^K\det(\bI+\varepsilon\bLambda_k)^{-1/2}\exp\Big(c_k+\tfrac{\varepsilon}{2}\bxi_k^\top(\bI+\varepsilon\bLambda_k)^{-1}\bxi_k-\tfrac{\|\bx\|^2}{2\varepsilon}\Big),\qquad \bxi_k=\bx/\varepsilon+\bfeta_k,
\end{equation}
which is finite exactly under the condition in \eqref{eq:mixpot}. The value $J(\rho_\theta)$ is then a sum of Gaussian expectations of log-sum-exp functions of quadratics. We evaluate it by tensor Gauss--Hermite quadrature for $d\le2$, and by Monte Carlo on independent samples, with a standard error, in higher dimension.

Every $\theta$ gives a valid lower bound, so the optimizer need not find a global maximum: a poor optimum only widens the gap. The only error in the bound is that of the numerical integration, and we therefore re-evaluate $J$ at the final $\theta$ with a finer rule than the one used for optimization. For $K=1$, $\log\rho_\theta$ is linear in $\theta=(c,\bfeta,\bLambda)$ and $J$ is concave, as noted in Section~\ref{sec:stability}. For $K>1$, $J$ is not concave in $\theta$, and we use L-BFGS with several initializations. Maximizing $J$ is the objective of \citet{korotin2024light}, with the known marginals in place of samples.

The maximizer defines $\mQ_{R_\theta}$. Its drift and its exact transitions depend only on $\rho_\theta$, and are given by \eqref{eq:gmmdrift} and \eqref{eq:terminal} written in precision form. Its intermediate marginals are not Gaussian mixtures in general, because $\rhoh_0=d\mu_0/(\rho_{\theta,0}\,d\bx)$ is not one.

\subsection{Upper bounds from lifted mixtures}\label{sec:upper}

For each pair $(i,j)$, let $\mQ^{ij}$ be the SB between $\Nor(\bm^0_i,\bS^0_i)$ and $\Nor(\bm^1_j,\bS^1_j)$. Its endpoint coupling $\gamma^{ij}$ is Gaussian with cross-covariance \citep{janati2020entropic,mallasto2022entropy,bunne2023schrodingerbridgegaussianmeasures}
\begin{equation}\label{eq:gausscross}
\bC^{ij}=\tfrac12\big((\bS^0_i)^{1/2}\bD_{ij}(\bS^0_i)^{-1/2}-\varepsilon\bI\big),\qquad \bD_{ij}=\big(4(\bS^0_i)^{1/2}\bS^1_j(\bS^0_i)^{1/2}+\varepsilon^2\bI\big)^{1/2}.
\end{equation}
Its time marginals are $\Nor(\bm^{ij}_t,\bSigma^{ij}_t)$ with $\bm^{ij}_t=(1-t)\bm^0_i+t\bm^1_j$ and
\[\bSigma^{ij}_t=(1-t)^2\bS^0_i+t^2\bS^1_j+t(1-t)\big(\bC^{ij}+\bC^{ij\top}+\varepsilon\bI\big).\]
Its drift is $\bu^{ij}(\bx,t)=\bm^1_j-\bm^0_i+\bF^{ij}_t(\bx-\bm^{ij}_t)$, where $\bF^{ij}_t$ is the symmetric solution of $\bF\bSigma^{ij}_t+\bSigma^{ij}_t\bF=\dot\bSigma^{ij}_t-\varepsilon\bI$. Let $c_{ij}=D(\gamma^{ij}\|\Nor(\bm^0_i,\bS^0_i)\otimes q)$, a divergence between Gaussians in closed form. For a label coupling $\pi$ in the set $\Pi(\alpha,\beta)$ of couplings of the weight vectors, define the lifted mixture and its endpoint law,
\[\mQ^\pi=\sum_{i,j}\pi_{ij}\mQ^{ij},\qquad \gamma^\pi=\sum_{i,j}\pi_{ij}\gamma^{ij},\]
and its Markovian projection, the mimicking process \citep{gyongy1986mimicking,brunick2013mimicking} $\mM^\pi$ that solves $d\bx_t=\bu^\pi(\bx_t,t)\,dt+\sqrt\varepsilon\,d\bw_t$ with $\bx_0\sim\mu_0$, where
\begin{equation}\label{eq:projdrift}
\bu^\pi(\bx,t)=\frac{\sum_{i,j}\pi_{ij}\Nor(\bx;\bm^{ij}_t,\bSigma^{ij}_t)\,\bu^{ij}(\bx,t)}{p^\pi_t(\bx)},\qquad p^\pi_t(\bx)=\sum_{i,j}\pi_{ij}\Nor(\bx;\bm^{ij}_t,\bSigma^{ij}_t).
\end{equation}

\begin{proposition}[Feasible upper bounds]\label{prop:upper}
For every $\pi\in\Pi(\alpha,\beta)$, the processes $\mQ^\pi$ and $\mM^\pi$ both have marginals $\mu_0$ and $\mu_1$, and
\begin{equation}\label{eq:upper}
D(\mM^\pi\|\bP^{\mu_0})=\frac{1}{2\varepsilon}\int_0^1\!\!\int p^\pi_t(\bx)\,\|\bu^\pi(\bx,t)\|^2\,d\bx\,dt\ \le\ D(\mQ^\pi\|\bP^{\mu_0})=D(\gamma^\pi\|\mu_0\otimes q)\ \le\ \sum_{i,j}\pi_{ij}c_{ij}.
\end{equation}
\end{proposition}

The proof (Section~\ref{app:upper} of the supplement) combines the chain rule for relative entropy, linearity of the Fokker--Planck equation, and the conditional Jensen inequality.

The last inequality in \eqref{eq:upper} is the bound used by \citet{rapakoulias2024gmmflow}, who choose $\pi$ by the linear program that minimizes $\sum\pi_{ij}c_{ij}$. The first inequality is the projection gap of \citet{ganguly2026lifted}, who choose the entropic coupling that minimizes $\sum\pi_{ij}c_{ij}+D(\pi\|\alpha\otimes\beta)$. We evaluate both choices of $\pi$, each with and without projection, and report the smallest of the four values as the upper bound $U$. Two computational points affect validity. First, $D(\gamma^\pi\|\mu_0\otimes q)$ contains the logarithm of a mixture, and the projected bound is a double integral; both are computed by quadrature (Gauss--Hermite in space and Gauss--Legendre in time), and the bounds are only as accurate as these rules. Second, $\pi$ must have exact marginals. A Sinkhorn solution of the entropic problem that has not converged yields a process with the wrong initial law, whose divergence need not bound $V^\star$. We observed this when entries of the kernel $e^{-c_{ij}}$ were of order $10^{-40}$, and we now round $\pi$ onto $\Pi(\alpha,\beta)$ by the procedure of \citet{altschuler2017near} before use.

\subsection{Tightness of the lower bound}\label{sec:tight}

Theorem~\ref{thm:certificate} shows that every potential gives a lower bound. We now show that mixture potentials of the form \eqref{eq:mixpot} give bounds arbitrarily close to $V^\star$ as the number of components grows, with an explicit rate. Then the gap of the certificate converges to the primal error $D(\mQ\|\bP^{\mu_0})-V^\star$ alone. We use the Brownian reference $\sqrt\varepsilon\,d\bw_t$; by the reduction above, this covers scalar affine references.

\begin{proposition}[Regularity of the potential]\label{prop:regularity}
Let $\mu_0,\mu_1$ be Gaussian mixtures on $\bR^d$. The SB exists and has the form $\mQ^\star=\mQ_{R^\star}$ with $R^\star=\rho^\star d\by$. The potential $\rho^\star$ is smooth and positive, and, after multiplication by a constant, there are $A,L<\infty$ such that for all $\bx,\by$,
\begin{equation}\label{eq:regularity}
|\log\rho^\star(\by)|\le A(1+\|\by\|^2),\qquad \|\nabla\log\rho^\star(\by)\|\le L(1+\|\by\|),\qquad |\log\rho^\star_0(\bx)|\le A(1+\|\bx\|^2).
\end{equation}
In particular $\rho^\star$ satisfies the integrability conditions of Theorem~\ref{thm:certificate}, and $V^\star=J(\rho^\star)=\sup_\rho J(\rho)$.
\end{proposition}

\begin{proposition}[Drift-error identity for Gaussian mixtures]\label{prop:drifterror}
Let $\mu_0,\mu_1$ be Gaussian mixtures, and let $\rho$ be either $\rho^\star$ or a potential of the form \eqref{eq:mixpot}. Then the identity \eqref{eq:drifterror} holds, with $\sigma(t)^2=\varepsilon$, $\bu^\star=\varepsilon\nabla\log\rho^\star_t$ and $\bu_\rho=\varepsilon\nabla\log\rho_t$.
\end{proposition}

The bounds in Proposition~\ref{prop:regularity} rest on two facts. Jensen's inequality applied to the Schr\"odinger equations gives quadratic bounds on the entropic potentials. In addition, $\frac12\|\by\|^2$ minus the target potential is a log-Laplace transform, hence convex, and a convex function with quadratic bounds has a gradient of linear growth. The error of a potential is then controlled by how far its ratio to $\rho^\star$ is from a constant:

\begin{lemma}[Dual error by log-variance]\label{lem:logvar}
For any reference and marginals for which the SB exists with a potential $\rho^\star$ satisfying the conditions of Theorem~\ref{thm:certificate}, and any positive $\rho$ satisfying them as well, let $f=\rho/\rho^\star$. Then
\begin{equation}\label{eq:logvar}
V^\star-J(\rho)\ \le\ \log\int f\,d\mu_1-\int\log f\,d\mu_1.
\end{equation}
If $|\log f-c|\le\delta$ on a set $B$, for a constant $c$, then the right side is at most $\frac12e^\delta\delta^2+\int_{B^c}e^{-c}f\,d\mu_1+\int_{B^c}|\log f-c|\,d\mu_1$.
\end{lemma}

The bound \eqref{eq:logvar} is the log-variance of $f$ under $\mu_1$. It vanishes when $f$ is constant, and it is of second order in the deviation of $\log f$ from a constant.

\begin{theorem}[Tightness]\label{thm:tight}
Let $\mu_0,\mu_1$ be Gaussian mixtures on $\bR^d$, and let $J_K$ be the supremum of $J(\rho)$ over potentials of the form \eqref{eq:mixpot} with $K$ components. Then $J_K$ is nondecreasing in $K$, $J_K\le V^\star$, and there is a constant $C$, depending on $d$, $\varepsilon$, $\mu_0$ and $\mu_1$, such that
\begin{equation}\label{eq:tightrate}
V^\star-J_K\ \le\ C\,K^{-1/d}(\log K)^2,\qquad K\ge2.
\end{equation}
The bound is attained by isotropic components with a common precision, $\bLambda_k=h^{-2}\bI$, and centers on a regular grid. Consequently, for every feasible $\mQ$,
\[
0\ \le\ \inf_{\rho}\big\{D(\mQ\|\bP^{\mu_0})-J(\rho)\big\}-\big\{D(\mQ\|\bP^{\mu_0})-V^\star\big\}\ \le\ C\,K^{-1/d}(\log K)^2,
\]
the infimum being over $K$-component potentials \eqref{eq:mixpot}: the gap of the certificate converges to the primal error of $\mQ$.
\end{theorem}

The proofs are in Section~\ref{app:tight} of the supplement. The potential in the proof is a discretized Gaussian smoothing of $\rho^\star$,
\[
\rho_K(\by)=\sum_{\bz\in\eta\mathbb Z^d,\ \|\bz\|\le R}\eta^d\rho^\star(\bz)\,\Nor(\by;\bz,h^2\bI),
\]
with $R\asymp\sqrt{\log K}$, grid spacing $\eta\asymp RK^{-1/d}$, and bandwidth $h\asymp\sqrt{\eta/R}$. The gradient bound makes $\log(\rho_K/\rho^\star)$ of order $Rh\sqrt{\log(1/h)}$ on the bulk of $\mu_1$. The quadratic bounds and the Gaussian tails of $\mu_1$ control the rest, and Lemma~\ref{lem:logvar} squares the bulk error.

Three remarks place Theorem~\ref{thm:tight} in context. First, \citet{korotin2024light} prove that Gaussian-mixture potentials can approximate the SB arbitrarily well when the marginals are compactly supported, through the duality theory of weak transport, but give no rate. Theorem~\ref{thm:tight} covers Gaussian-mixture marginals, which have unbounded support, and gives a rate. It uses only the regularity in Proposition~\ref{prop:regularity}, so it extends to other marginals with Gaussian tails and that regularity. Second, the rate $K^{-1/d}$ comes from a generic grid construction and does not use the structure of the problem. It is pessimistic in structured cases: $J_K=V^\star$ for finite $K$ on the explicit family of Theorem~\ref{thm:family}, and $K$ components give an error of order $e^{-cs^2}$ under the conditions of Theorem~\ref{thm:separation}. Third, the theorem concerns the supremum $J_K$, not the value an optimizer reaches; $J$ is not concave in the parameters of a mixture for $K>1$. The construction in the proof is itself a usable initialization when an approximation of $\rho^\star$ is available, for instance from a coarse grid in low dimension, and every potential obtained this way is a valid lower bound (Section~\ref{sec:numerics}).

\section{When are lifted constructions optimal?}\label{sec:whenlifted}

Lifted constructions are close to optimal in some of the experiments of Section~\ref{sec:numerics} and far from it in others. This section explains when and why, in the two natural asymptotic regimes: vanishing noise at fixed marginals (Section~\ref{sec:smallnoise}), and growing separation of the components at fixed noise, with matched weights (Section~\ref{sec:sepmatched}) and with mismatched weights (Section~\ref{sec:mismatch}). In each regime we identify the exact order of the error and the property of the marginals that decides whether it vanishes. Together with Theorem~\ref{thm:tight}, which shows that the two-sided bound detects the error without a reference solution, these results form the main contribution of the paper; they are summarized after Theorem~\ref{thm:mismatch}. Throughout, the mixtures \eqref{eq:gmmmarg} are \emph{reduced}: the pairs $(\bm^0_i,\bS^0_i)$ are distinct, and so are the pairs $(\bm^1_j,\bS^1_j)$. We write $\Nor^0_i=\Nor(\bm^0_i,\bS^0_i)$ and $\Nor^1_j=\Nor(\bm^1_j,\bS^1_j)$, and we add a subscript $\varepsilon$ to $V^\star$, $\mQ^\pi$, $\mM^\pi$ and $\bP^{\mu_0}$ when the noise level varies.

\subsection{The small-noise limit}\label{sec:smallnoise}

The optimal transport map from $\Nor^0_i$ to $\Nor^1_j$ is $T_{ij}(\bx)=\bm^1_j+\bA_{ij}(\bx-\bm^0_i)$, with the symmetric positive definite matrix
\[
\bA_{ij}=(\bS^0_i)^{-1/2}\big((\bS^0_i)^{1/2}\bS^1_j(\bS^0_i)^{1/2}\big)^{1/2}(\bS^0_i)^{-1/2},
\]
and $W_{ij}=W_2^2(\Nor^0_i,\Nor^1_j)=\mE_{\Nor^0_i}\|T_{ij}(\bx)-\bx\|^2$ \citep{dowson1982frechet,olkin1982distance,givens1984class}. For $\pi\in\Pi(\alpha,\beta)$ set
\begin{equation}\label{eq:CA}
C(\pi)=\sum_{i,j}\pi_{ij}W_{ij},\qquad A(\pi)=\frac12\int_0^1\!\!\int p^\pi_t(\bx)\,\|\bu^\pi(\bx,t)\|^2\,d\bx\,dt\quad\text{at }\varepsilon=0,
\end{equation}
where $p^\pi_t$ and $\bu^\pi$ are given by \eqref{eq:projdrift} with $\varepsilon=0$. At $\varepsilon=0$, the cross-covariance \eqref{eq:gausscross} is $\bS^0_i\bA_{ij}$, the $(i,j)$ component of $p^\pi_t$ is the displacement interpolation $((1-t)\mathrm{id}+tT_{ij})_\#\Nor^0_i$, and $\bu^{ij}$ is its velocity. The minimum of $C$ over $\Pi(\alpha,\beta)$ is the squared mixture Wasserstein distance $\mathrm{MW}_2^2(\mu_0,\mu_1)$ of \citet{chen2019gmmot} and \citet{delon2020wasserstein}, which is at least $W_2^2(\mu_0,\mu_1)$. The following condition singles out the case in which the two coincide.

\begin{enumerate}
\item[(R)] $I_0=I_1$, and there are a bijection $\sigma$ with $\alpha_i=\beta_{\sigma(i)}$ for all $i$ and an affine map $T(\bx)=\bH\bx+\bh$, with $\bH$ symmetric positive definite, such that $T_\#\Nor^0_i=\Nor^1_{\sigma(i)}$ for all $i$.
\end{enumerate}

\begin{theorem}[Small-noise limit]\label{thm:smallnoise}
Let $\mu_0\ne\mu_1$ be reduced Gaussian mixtures, and let $\varepsilon\to0$. Then:
\begin{enumerate}
\item[(a)] $\varepsilon V^\star_\varepsilon\to\frac12W_2^2(\mu_0,\mu_1)$.
\item[(b)] $\varepsilon D(\mQ^\pi_\varepsilon\|\bP^{\mu_0}_\varepsilon)\to\frac12C(\pi)$ and $\varepsilon D(\mM^\pi_\varepsilon\|\bP^{\mu_0}_\varepsilon)\to A(\pi)$, uniformly in $\pi\in\Pi(\alpha,\beta)$.
\item[(c)] $\frac12W_2^2(\mu_0,\mu_1)\le A(\pi)\le\frac12C(\pi)$ for every $\pi$, and $A$ is convex on $\Pi(\alpha,\beta)$.
\item[(d)] The following are equivalent: (i) $A(\pi)=\frac12W_2^2(\mu_0,\mu_1)$ for some $\pi$; (ii) $\mathrm{MW}_2(\mu_0,\mu_1)=W_2(\mu_0,\mu_1)$; (iii) condition (R).
\end{enumerate}
Consequently, if (R) fails, the constants
\[
\delta_M=\frac{2\min_\pi A(\pi)}{W_2^2(\mu_0,\mu_1)}-1,\qquad \delta_Q=\frac{\mathrm{MW}_2^2(\mu_0,\mu_1)}{W_2^2(\mu_0,\mu_1)}-1
\]
satisfy $0<\delta_M\le\delta_Q$, and for every choice of label couplings $\pi_\varepsilon$, which may depend on $\varepsilon$,
\begin{equation}\label{eq:smallnoiselb}
\liminf_{\varepsilon\to0}\frac{D(\mM^{\pi_\varepsilon}_\varepsilon\|\bP^{\mu_0}_\varepsilon)-V^\star_\varepsilon}{V^\star_\varepsilon}\ge\delta_M,\qquad
\liminf_{\varepsilon\to0}\frac{D(\mQ^{\pi_\varepsilon}_\varepsilon\|\bP^{\mu_0}_\varepsilon)-V^\star_\varepsilon}{V^\star_\varepsilon}\ge\delta_Q.
\end{equation}
If $\pi_\varepsilon\to\pi$, the first limit exists and equals $2A(\pi)/W_2^2-1$.
\end{theorem}

The proof is in Appendix~\ref{app:smallnoise}. Part (a) is the classical convergence of the entropic cost to the transport cost \citep{leonard2012schrodinger,carlier2017convergence}, and (b) follows from explicit formulas for the component bridges. The substance is in (d). At $\varepsilon=0$, $\bu^\pi$ is a velocity field that transports $\mu_0$ to $\mu_1$, and its action equals $\frac12W_2^2$ only if every trajectory is a straight line traversed at constant speed. Comparing second moments then shows that all the maps $T_{ij}$ with $\pi_{ij}>0$ coincide, and the mixtures are reduced, so this forces (R).

Condition (R) requires a bijection that preserves the weights, so it fails whenever the two marginals have different numbers of components or different multisets of weights. In that case, no label coupling and no Markov projection makes a lifted construction asymptotically optimal, and since $J(\rho)\le V^\star_\varepsilon$, the relative gap of Theorem~\ref{thm:certificate} is bounded below by the same constants. Condition (R) is, however, much stronger than equality of the weights: a single affine map must carry every component to its partner. In dimension one, it requires the ratio of standard deviations to be the same for all matched pairs and the means to be related by the same increasing affine map. When the weights match but (R) fails, $\delta_M$ is still positive, but it is small when the components are well separated, as the next result and Table~\ref{tab:limits} show. The Markov projection always helps in the limit, and often by a large factor ($\delta_M\le\delta_Q$; Table~\ref{tab:limits}). Because $A$ is convex, finding the best projected construction in the limit is a convex problem.

\subsection{Large separation with matched weights}\label{sec:sepmatched}

Fix $\varepsilon>0$, $K$ positive weights $\alpha_k$, covariances $\bS^0_k$ and $\bS^1_k$, and vectors $\bm^0_k$, $\bm^1_k$, $\bn^0_k$ and $\bn^1_k$, and for $s>0$ consider the matched-weight mixtures
\begin{equation}\label{eq:sepfamily}
\mu_0^{s}=\sum_{k=1}^K\alpha_k\Nor\big(s\bm^0_k+\bn^0_k,\bS^0_k\big),\qquad\mu_1^{s}=\sum_{k=1}^K\alpha_k\Nor\big(s\bm^1_k+\bn^1_k,\bS^1_k\big).
\end{equation}
Let $\bG_k=(\bS^0_k)^{1/2}\bS^1_k(\bS^0_k)^{1/2}$ and
\begin{equation}\label{eq:Bk}
\bB_k=\frac{\varepsilon}{2}(\bS^0_k)^{-1/2}\Big(\big(4\bG_k+\varepsilon^2\bI\big)^{1/2}-\varepsilon\bI\Big)(\bS^0_k)^{-1/2},
\end{equation}
which is the conditional covariance of $\by$ given $\bx$ under the Gaussian SB coupling of the $k$-th pair (Lemma~\ref{lem:Bk}) and does not depend on $s$. We assume:
\begin{enumerate}
\item[(S$_\varepsilon$)] For every cycle $(i_1,\dots,i_r)$ of $r\ge2$ distinct indices, with $i_{r+1}=i_1$,
\[
\sum_{a=1}^r\Big(\|\bm^0_{i_a}-\bm^1_{i_{a+1}}\|^2-\|\bm^0_{i_a}-\bm^1_{i_a}\|^2\Big)>\frac1\varepsilon\sum_{a=1}^r\big(\bm^0_{i_a}-\bm^0_{i_{a+1}}\big)^{\!\top}\bB_{i_{a+1}}\big(\bm^0_{i_a}-\bm^0_{i_{a+1}}\big).
\]
\end{enumerate}

\begin{theorem}[Large separation]\label{thm:separation}
Under (S$_\varepsilon$), let $\pi^{\rm id}$ be the diagonal label coupling, $\pi^{\rm id}_{kk}=\alpha_k$, and let $c_{kk}$ be the divergence of the $k$-th component SB, as in Proposition~\ref{prop:upper}. There are constants $c,C>0$, $s_0$, and potentials $\rho_s$ of the form \eqref{eq:mixpot} with $K$ components, such that for all $s\ge s_0$,
\begin{equation}\label{eq:sepbound}
D(\mM^{\pi^{\rm id}}\|\bP^{\mu_0})-V^\star_s\ \le\ D(\mQ^{\pi^{\rm id}}\|\bP^{\mu_0})-V^\star_s\ \le\ \sum_k\alpha_kc_{kk}-J(\rho_s)\ \le\ Ce^{-cs^2}.
\end{equation}
In particular, the gap of Theorem~\ref{thm:certificate} for the pair $(\mQ^{\pi^{\rm id}},\rho_s)$ is at most $Ce^{-cs^2}$.
\end{theorem}

The proof is in Appendix~\ref{app:separation}. The potential $\rho_s=\sum_k\lambda_k\rho_k$ is a weighted sum of the potentials of the component SBs. A lower bound on $J(\rho_s)$ by log-sum-exp leaves an error equal to the expected logarithm of $1+\sum_{k\ne i}(\text{ratio of the }k\text{-th to the }i\text{-th term of }\rho_{s,0})$ under the $i$-th source component. Condition (S$_\varepsilon$) is exactly what allows the weights $\lambda_k$ to make all these ratios of order $e^{-cs^2}$ near the $i$-th component.

\emph{Interpretation of (S$_\varepsilon$).} The condition involves only the directions $\bm^0_k,\bm^1_k$ of the means and the covariances. It does not involve the weights, the offsets $\bn^0_k,\bn^1_k$, or $s$. Since a permutation splits into disjoint cycles, (S$_\varepsilon$) holds if and only if the identity is the unique optimal permutation for the $K\times K$ assignment problem with cost
\begin{equation}\label{eq:corrcost}
\tilde c_\varepsilon(i,k)=\tfrac12\|\bm^0_i-\bm^1_k\|^2-\tfrac1{2\varepsilon}(\bm^0_i-\bm^0_k)^\top\bB_k(\bm^0_i-\bm^0_k).
\end{equation}
In practice it can therefore be checked by solving one small assignment problem. The first term in \eqref{eq:corrcost} is the cost of sending the $i$-th source cluster to the $k$-th target cluster. The second is a discount, and it has the following meaning. Up to the factor $e^{-\|\bx\|^2/(2\varepsilon)}$, which is common to all components, the source potential $\rho_{k,0}$ of the $k$-th component SB grows in $\bx$ like $\exp\big((\bx-\mathbf a_k)^\top\bB_k(\bx-\mathbf a_k)/(2\varepsilon^2)\big)$, where $\mathbf a_k$ is the $k$-th source mean (see Appendix~\ref{app:separation}). So the larger the conditional spread $\bB_k$ of the $k$-th bridge, the further its potential reaches beyond its own cluster, and at the $i$-th source mean the reach is of order $s^2(\bm^0_i-\bm^0_k)^\top\bB_k(\bm^0_i-\bm^0_k)/\varepsilon^2$ in the exponent. Condition (S$_\varepsilon$) asks that the label-preserving assignment beat every relabelling by a margin large enough to absorb this reach. Then, near each source cluster, its own term dominates the mixture potential $\rho_{s,0}$, which is what the proof uses. Condition (S$_\varepsilon$) is thus a strict, noise-corrected form of the cyclical monotonicity of the label-preserving matching of the means \citep[Chapter~5]{villani2009optimal}; compare the cyclical invariance that characterizes entropic optimal couplings \citep{bernton2022entropic}.

As $\varepsilon\to\infty$, $\bB_k\to\bS^1_k$, so the discount vanishes and (S$_\varepsilon$) says that the identity is the unique optimal assignment of the means for squared distance: clusters are matched as optimal transport of the mean configuration would match them. By \eqref{eq:Bk}, $\bB_k/\varepsilon$ increases as $\varepsilon$ decreases and tends to $\bA_{kk}$, and $\bB_k/\varepsilon\prec\bA_{kk}$ for every $\varepsilon>0$. So the condition becomes more demanding as the noise decreases, and it holds for every $\varepsilon>0$ if it holds with $\bB_k/\varepsilon$ replaced by $\bA_{kk}$. That limiting condition has a transport meaning: with $\varphi_k$ the Brenier potential of the $k$-th pair, it is the condition for the convex function $\max_k(\varphi_k+c_k)$ to admit constants $c_k$ for which the $k$-th piece is active at the $k$-th source mean.

A simple sufficient condition follows when the target means are an affine image of the source means, $\bm^1_k=\bM\bm^0_k+\mathbf v$ with $\bM$ symmetric and the $\bm^0_k$ distinct. Then the left side of (S$_\varepsilon$) equals $\sum_a\mathbf d_a^\top\bM\mathbf d_a$ with $\mathbf d_a=\bm^0_{i_a}-\bm^0_{i_{a+1}}$, so (S$_\varepsilon$) holds for every $\varepsilon>0$ as soon as $\bA_{kk}\preceq\bM$ for all $k$. In words, the map that moves the clusters relative to one another must be at least as expansive, in every direction, as the map that transports each cluster internally. For example, a common translation of all clusters ($\bM=\bI$) with unchanged covariances ($\bA_{kk}=\bI$) satisfies (S$_\varepsilon$) for every $\varepsilon$. In contrast, if $\bM=\bI$ but every component is stretched internally, $\bS^1_k=\lambda^2\bS^0_k$ with $\lambda>1$, so that $\bA_{kk}=\lambda\bI$, then (S$_\varepsilon$) fails for small $\varepsilon$: each bridge spreads its cluster more than the clusters move apart, and its potential overtakes those of its neighbours. In dimension one with $K=2$, $\bM$ is the slope $(\bm^1_1-\bm^1_2)/(\bm^0_1-\bm^0_2)$, and (S$_\varepsilon$) says exactly that this slope exceeds the average of $\bB_1/\varepsilon$ and $\bB_2/\varepsilon$. It therefore holds for every $\varepsilon>0$ when the slope exceeds the average of the two component slopes $\bA_{kk}=(\bS^1_k/\bS^0_k)^{1/2}$. Condition (S$_\varepsilon$) is sufficient, not necessary: in this one-dimensional example the monotone rearrangement only needs the order of the means to be preserved.

The two theorems answer different questions. For matched weights that violate (R), the lifted construction is suboptimal in the small-noise limit at a fixed separation, but exponentially close to optimal at fixed noise and large separation. Its error comes from the regions where components overlap: reducing the noise does not remove the overlap, but separating the components does. With mismatched weights, separating the components does not help, as we now show.

\subsection{Large separation with mismatched weights}\label{sec:mismatch}

Fix $\varepsilon>0$ and consider, for $s>0$,
\begin{equation}\label{eq:mismatchfamily}
\mu_0^{s}=\sum_{i=1}^{I_0}\alpha_i\Nor\big(s\bm^0_i+\bn^0_i,\bS^0_i\big),\qquad\mu_1^{s}=\sum_{j=1}^{I_1}\beta_j\Nor\big(s\bm^1_j+\bn^1_j,\bS^1_j\big),
\end{equation}
with arbitrary positive weights, distinct slopes $\bm^0_1,\dots,\bm^0_{I_0}$, and distinct slopes $\bm^1_1,\dots,\bm^1_{I_1}$. For $\pi\in\Pi(\alpha,\beta)$ let
\[
M(\pi)=\sum_{i,j}\pi_{ij}\|\bm^1_j-\bm^0_i\|^2,\qquad \mathcal L(\pi)=2\sum_{i,j}\pi_{ij}(\bm^1_j-\bm^0_i)^\top(\bn^1_j-\bn^0_i),
\]
let $M_\star=\min M$, and let $\Pi_\bm\subset\Pi(\alpha,\beta)$ be the set of minimizers of $M$, that is, the optimal couplings of the slopes. For a centered Gaussian law $\nu$ and a finitely supported law $\lambda$ on $\bR^d$, the \emph{maximal covariance}
\[
\mathrm{mc}(\nu,\lambda)=\sup\big\{\mE[\bxi^\top\bv]:\ \bxi\sim\nu,\ \bv\sim\lambda\big\}
\]
is the value of a semi-discrete optimal transport problem; it equals $\frac12\big(\mE\|\bxi\|^2+\mE\|\bv\|^2-W_2^2(\nu,\lambda)\big)$. Define the \emph{cut gain}
\begin{equation}\label{eq:cutgain}
\mathcal G(\pi)=\sum_i\alpha_i\,\mathrm{mc}\Big(\Nor(\mathbf0,\bS^0_i),\sum_j\frac{\pi_{ij}}{\alpha_i}\delta_{\bm^1_j}\Big)+\sum_j\beta_j\,\mathrm{mc}\Big(\Nor(\mathbf0,\bS^1_j),\sum_i\frac{\pi_{ij}}{\beta_j}\delta_{\bm^0_i}\Big),
\end{equation}
and
\begin{equation}\label{eq:varkappa}
\varkappa=\min_{\Pi_\bm}\mathcal L-\min_{\Pi_\bm}\big(\mathcal L-2\mathcal G\big).
\end{equation}

\begin{theorem}[Large separation, mismatched weights]\label{thm:mismatch}
For the family \eqref{eq:mismatchfamily}:
\begin{enumerate}
\item[(a)] $\varkappa\ge2\min_{\Pi_\bm}\mathcal G\ge0$, and $\mathcal G(\pi)=0$ if and only if every row and every column of $\pi$ has exactly one positive entry. In particular, $\varkappa>0$ unless there is a bijection $\sigma$ with $\alpha_i=\beta_{\sigma(i)}$ for all $i$; this holds whenever $I_0\ne I_1$.
\item[(b)] There is a constant $C$ such that for all $s\ge1$,
\begin{align*}
\Big|V^\star_s-\frac{s^2M_\star}{2\varepsilon}-\frac{s}{2\varepsilon}\min_{\Pi_\bm}(\mathcal L-2\mathcal G)\Big|&\le C,\\
\Big|\inf_{\pi\in\Pi(\alpha,\beta)}D(\mQ^\pi\|\bP^{\mu_0})-\frac{s^2M_\star}{2\varepsilon}-\frac{s}{2\varepsilon}\min_{\Pi_\bm}\mathcal L\Big|&\le C.
\end{align*}
Consequently,
\begin{equation}\label{eq:mismatchrate}
\Big|\inf_{\pi\in\Pi(\alpha,\beta)}D(\mQ^\pi\|\bP^{\mu_0})-V^\star_s-\frac{\varkappa s}{2\varepsilon}\Big|\le 2C.
\end{equation}
\item[(c)] For every $\pi$ and every potential $\rho$ satisfying the conditions of Theorem~\ref{thm:certificate}, the gap of Theorem~\ref{thm:certificate} for the pair $(\mQ^\pi,\rho)$ is at least $\varkappa s/(2\varepsilon)-2C$, and $D(\mM^\pi\|\bP^{\mu_0})-V^\star_s\le D(\mQ^\pi\|\bP^{\mu_0})-V^\star_s$.
\end{enumerate}
\end{theorem}

The proof is in Appendix~\ref{app:mismatch}. It rests on the identity $D(\gamma\|\mu_0\otimes q)=\mE_\gamma\|\by-\bx\|^2/(2\varepsilon)-h_\gamma(\by\,|\,\bx)+\mathrm{const}$, in which the conditional entropy stays bounded as $s$ grows, so that up to $O(1)$ both $V^\star_s$ and the lifted divergences are transport costs. These costs agree at order $s^2$ and differ at order $s$. A lifted mixture splits a source component among its targets independently of position, so each fraction has the shape of the whole component. A transport plan may instead cut the component, sending the part that lies in the direction of a target to that target, and likewise assemble a target component from the nearby parts of its sources. The maximal covariance is the largest reduction in $\mE\|\by-\bx\|^2$, per unit of $s$, that such cuts achieve, and $\mathcal G$ adds it over the components that are split or assembled.

For example, let $\mu_0=\Nor(0,1)$ and $\mu_1=\frac12\Nor(-s,1)+\frac12\Nor(s,1)$ in one dimension. The only label coupling is $\pi=(\frac12,\frac12)$, $\mathcal L=0$, and the best cut sends the positive half-line to the right component, so $\mathcal G=\mE|\xi|=\sqrt{2/\pi}$ and $D(\mQ^\pi\|\bP^{\mu_0})-V^\star_s=s\sqrt{2/\pi}/\varepsilon+O(1)$. In one dimension $\mathrm{mc}$ is explicit, since the optimal coupling is comonotone: it assigns consecutive quantile intervals of $\Nor(0,\sigma^2)$ to the atoms in increasing order.

Three features of Theorem~\ref{thm:mismatch} are worth noting. First, the absolute error grows linearly in $s$, while $V^\star_s$ grows quadratically, so the relative error decays like $1/s$. At fixed noise the relative error is therefore largest at moderate separation: for the mismatched family of Table~\ref{tab:cert} at $\varepsilon=0.5$, the relative error of the best lifted mixture is $0.08$, $0.21$, $0.21$, $0.15$ and $0.08$ at $s=1,2,4,8,16$. Second, $\varkappa$ depends only on the slopes, offsets, covariances and weights, not on $\varepsilon$, and the error is of order $s/\varepsilon$. Third, part (b) also gives the second-order expansion of $V^\star_s$, so that $\varepsilon V^\star_s=\frac12W_2^2(\mu_0^s,\mu_1^s)+O(1)$, with the order-$s$ term of $W_2^2$ given by the optimal cuts.

\begin{remark}[Large separation as a joint small-noise limit]\label{rem:scaling}
The map $(\bx,\by)\mapsto(\bx/s,\by/s)$ preserves relative entropy and sends the kernel $q$ to the Brownian kernel with variance $\varepsilon'=\varepsilon/s^2$. Hence $V^\star_s$ is the SB value at noise $\varepsilon'$ between the mixtures with components $\Nor(\bm^0_i+\bn^0_i/s,(\varepsilon'/\varepsilon)\bS^0_i)$ and $\Nor(\bm^1_j+\bn^1_j/s,(\varepsilon'/\varepsilon)\bS^1_j)$. As $s\to\infty$ these mixtures converge to the discrete laws $\bar\mu_0=\sum_i\alpha_i\delta_{\bm^0_i}$ and $\bar\mu_1=\sum_j\beta_j\delta_{\bm^1_j}$, while the widths of the components remain of the same order $\sqrt{\varepsilon'}$ as the entropic blur. Since $M_\star=W_2^2(\bar\mu_0,\bar\mu_1)$, Theorems~\ref{thm:mismatch} and~\ref{thm:expansion} read
\[
\varepsilon'V^\star_s=\tfrac12W_2^2(\bar\mu_0,\bar\mu_1)+\tfrac{m_\star}{2}\Big(\frac{\varepsilon'}{\varepsilon}\Big)^{1/2}+c_0\,\varepsilon'+o(\varepsilon'),\qquad
\varepsilon'\Big(\inf_\pi D(\mQ^\pi\|\bP^{\mu_0})-V^\star_s\Big)=\tfrac{\varkappa}{2}\Big(\frac{\varepsilon'}{\varepsilon}\Big)^{1/2}+O(\varepsilon').
\]
For fixed marginals with smooth densities, the correction $\varepsilon V^\star_\varepsilon-\frac12W_2^2$ is instead of order $\varepsilon$ in the normalization used here, as the Gaussian formulas of Lemma~\ref{lem:Bk} show in the Gaussian case. For fixed semi-discrete marginals, the correction comes from boundary layers at the faces of the Laguerre cells \citep{altschuler2022asymptotics,delalande2022nearly}. In the joint limit the leading correction is of the larger order $\sqrt{\varepsilon'}$. It is produced by cutting each shrinking component along Laguerre cells, and its coefficient is a sum of semi-discrete transport values, one for each component. The boundary layers reappear at order $(\varepsilon')^{3/2}$, in Remark~\ref{rem:boundarylayer}. Gaussian mixtures thus give a family of marginals in which three orders of this joint expansion, and the loss of the lifted class at each order, are explicit.
\end{remark}

Part~(c) bounds the Markov projection only from above. Theorem~\ref{thm:markov} below shows that its error also grows linearly in $s$, with an explicit slope that is positive whenever $\varkappa$ is.

\subsection{The constant term and a cut-and-bridge construction}\label{sec:constant}

Theorem~\ref{thm:mismatch} determines $V^\star_s$ and the best lifted divergence up to $O(1)$. We now identify both constant terms. This gives the error of lifted mixtures up to $o(1)$, and it yields a feasible process whose error tends to zero.

The cuts of Theorem~\ref{thm:mismatch} are explicit. For $\pi\in\Pi(\alpha,\beta)$ and each $i$, the coupling that attains $\mathrm{mc}\big(\Nor(\mathbf0,\bS^0_i),\sum_j(\pi_{ij}/\alpha_i)\delta_{\bm^1_j}\big)$ is unique, because $\Nor(\mathbf0,\bS^0_i)$ is absolutely continuous \citep{brenier1991polar}. It is induced by a partition of $\bR^d$ into convex Laguerre cells $A^\pi_{ij}$, $\pi_{ij}>0$, with $\Nor(\mathbf0,\bS^0_i)(A^\pi_{ij})=\pi_{ij}/\alpha_i$: a point $\bxi$ is sent to the slope $\bm^1_j$ that maximizes $\bxi^\top\bm^1_j-\psi_j$, for suitable constants $\psi_j$. Likewise $\Nor(\mathbf0,\bS^1_j)$ is partitioned into cells $B^\pi_{ij}$ of masses $\pi_{ij}/\beta_j$, one for each source slope $\bm^0_i$ with $\pi_{ij}>0$. Let $P^\pi_{ij}$ be the law of $\bn^0_i+\bxi$, where $\bxi\sim\Nor(\mathbf0,\bS^0_i)$ is conditioned on $A^\pi_{ij}$, and let $Q^\pi_{ij}$ be the law of $\bn^1_j+\bzeta$, where $\bzeta\sim\Nor(\mathbf0,\bS^1_j)$ is conditioned on $B^\pi_{ij}$. These are pieces of the components, cut out by the cells and placed at their offsets. For laws $P,Q$ on $\bR^d$ write $V_\varepsilon(P,Q)=\inf\{D(\gamma\|P\otimes q):\gamma\text{ a coupling of }P\text{ and }Q\}$ for the static SB value, and set
\[
\Phi(\pi)=\sum_{\pi_{ij}>0}\pi_{ij}\,V_\varepsilon\big(P^\pi_{ij},Q^\pi_{ij}\big).
\]
Let $m_\star=\min_{\Pi_\bm}(\mathcal L-2\mathcal G)$, let $\Pi_\star\subset\Pi_\bm$ be the set of its minimizers, and let $c_0=\min_{\Pi_\star}\Phi$, which is attained (Appendix~\ref{app:expansion}). For the lifted mixtures, let $c^0_{ij}$ be the divergence $c_{ij}$ of Proposition~\ref{prop:upper} for the components $\Nor(\bn^0_i,\bS^0_i)$ and $\Nor(\bn^1_j,\bS^1_j)$, that is, at $s=0$. Let $H_\pi(J\,|\,I)=-\sum_{i,j}\pi_{ij}\log(\pi_{ij}/\alpha_i)$, let $\Pi_{\mathcal L}$ be the set of minimizers of $\mathcal L$ over $\Pi_\bm$, and let
\[
c_{\rm lift}=\min_{\pi\in\Pi_{\mathcal L}}\Big(\sum_{i,j}\pi_{ij}c^0_{ij}-H_\pi(J\,|\,I)\Big).
\]

\begin{theorem}[Constant term]\label{thm:expansion}
For the family \eqref{eq:mismatchfamily}, let $E_s=\frac{s^2M_\star}{2\varepsilon}+\frac{s\,m_\star}{2\varepsilon}+c_0$.
\begin{enumerate}
\item[(a)] For every $s>0$ and $\pi\in\Pi_\star$ there is a coupling $\gamma^{\rm cut}$ of $(\mu_0^s,\mu_1^s)$ with $D(\gamma^{\rm cut}\|\mu_0^s\otimes q)\le\frac{s^2M_\star}{2\varepsilon}+\frac{s\,m_\star}{2\varepsilon}+\Phi(\pi)$. In particular, $V^\star_s\le E_s$ for every $s>0$.
\item[(b)] $V^\star_s=E_s+o(1)$ as $s\to\infty$.
\item[(c)] There are $c,C>0$ such that for all $s\ge1$ and $\pi\in\Pi(\alpha,\beta)$,
\[
\Big|D(\mQ^\pi\|\bP^{\mu_0})-\sum_{i,j}\pi_{ij}c_{ij}+H_\pi(J\,|\,I)\Big|\le Ce^{-cs^2}.
\]
Hence the entropic label coupling, which minimizes $\sum_{i,j}\pi_{ij}c_{ij}+D(\pi\|\alpha\otimes\beta)$, is optimal among lifted mixtures up to $Ce^{-cs^2}$, and
\[
\inf_{\pi\in\Pi(\alpha,\beta)}D(\mQ^\pi\|\bP^{\mu_0})=\frac{s^2M_\star}{2\varepsilon}+\frac{s}{2\varepsilon}\min_{\Pi_\bm}\mathcal L+c_{\rm lift}+o(1).
\]
Consequently, $\inf_\pi D(\mQ^\pi\|\bP^{\mu_0})-V^\star_s=\frac{\varkappa s}{2\varepsilon}+c_{\rm lift}-c_0+o(1)$.
\end{enumerate}
\end{theorem}

The proof is in Appendix~\ref{app:expansion}. It rests on an exact decomposition of $D(\gamma\|\mu_0\otimes q)$ for any coupling whose points carry component labels: an order-$s^2$ term from the label coupling, an order-$s$ term from the correlation between the position within a component and the label of its partner, and the divergences of the conditional couplings given the labels. For the lower bound, the Gibbs variational principle shows that labels that are not determined by the position cost at most $O(\varepsilon/s)$, and lower semicontinuity identifies the limits of the conditional couplings as the cell bridges.

The expansion has three orders, and each is set by a different mechanism. The order-$s^2$ term is the transport of the component means, a linear program over $\Pi(\alpha,\beta)$. The order-$s$ term is the cutting of components, a semi-discrete transport problem for each component; $\mathcal L-2\mathcal G$ is convex on $\Pi_\bm$, because $\mathrm{mc}(\nu,\lambda)$ is concave in $\lambda$, so $m_\star$ is a convex program. The constant term is a set of independent SBs between the cut pieces, one for each pair $(i,j)$ with $\pi_{ij}>0$. Each of these problems is low-dimensional or small, and none involves the separation. The coupling $\gamma^{\rm cut}$ of part~(a) draws the labels from $\pi$, sends each point of a source component to the target whose cell contains it, and joins the pieces by their SBs. Joining its endpoints by Brownian bridges gives a process $\mQ^{\rm cut}$ with marginals $\mu_0$ and $\mu_1$ and $D(\mQ^{\rm cut}\|\bP^{\mu_0})=D(\gamma^{\rm cut}\|\mu_0\otimes q)$, so it is a feasible upper bound for every $s$ whose error tends to zero by (b), whereas the error of every lifted mixture grows linearly by Theorem~\ref{thm:mismatch}. Unlike the component bridges of lifted mixtures, the cell bridges are not available in closed form. Part~(c) shows that, for separated components, the entropic label coupling of \citet{ganguly2026lifted}, computed by Sinkhorn's algorithm on the $I_0\times I_1$ label space, is the optimal lifted mixture up to an exponentially small error.

In the split example after Theorem~\ref{thm:mismatch}, $\Pi_\bm=\{(\frac12,\frac12)\}$, the cells are the two half-lines, and $c_0=V_\varepsilon(\mathrm{Law}|\xi|,\Nor(0,1))$ with $\xi\sim\Nor(0,1)$, while $c_{\rm lift}=c^0_{11}-\log2$, where $c^0_{11}$ is the divergence of the SB from $\Nor(0,1)$ to itself.

\begin{remark}[Boundary layers]\label{rem:boundarylayer}
The proof of (b) gives no rate. A heuristic gives the next term. Near a face between the cells of the targets $j$ and $k$ in source component $i$, the costs of the two targets differ by $s|\bm^1_j-\bm^1_k|\,u/\varepsilon$, up to $O(1)$, at signed distance $u$ from the face. The cut takes the smaller of the two, whereas the SB mixes them with Gibbs weights and gains $\int\log(1+e^{-s|\bm^1_j-\bm^1_k||u|/\varepsilon})\,du=\pi^2\varepsilon/(6s|\bm^1_j-\bm^1_k|)$ per unit area of the face. Adding these gains over all faces of source and target components suggests
\begin{equation}\label{eq:boundarylayer}
V^\star_s=E_s-\frac{\pi^2\varepsilon\,\mathfrak f}{12\,s}+o(1/s),\qquad\mathfrak f=\sum_i\alpha_i\,\mathfrak f^0_i+\sum_j\beta_j\,\mathfrak f^1_j,
\end{equation}
where $\mathfrak f^0_i$ is the density at $0^+$ of the difference between the largest and the second largest of the scores $\bxi^\top\bm^1_j-\psi_j$ under $\bxi\sim\Nor(\mathbf0,\bS^0_i)$, and $\mathfrak f^1_j$ is defined likewise. This omits a second effect of the same order: the faces can move by $O(1/s)$ to lower the cell bridges. That effect vanishes by symmetry in the split example, and Table~\ref{tab:expansion} suggests that it is small in the other families.
\end{remark}

\subsection{Markov projections at large separation}\label{sec:markov}

Lifted constructions are often used through their Markovian projections \citep{ganguly2026lifted}, and Proposition~\ref{prop:upper} shows that projecting never increases the divergence. We now show that, for mismatched weights, the projection lowers the slope of the error but does not remove it. The relevant quantity is an integrated estimation error. For a centered Gaussian law $\nu$ and a finitely supported law $\lambda$ on $\bR^d$, let $\bxi\sim\nu$ and $\bv\sim\lambda$ be independent and define
\begin{equation}\label{eq:mmse}
b(\nu,\lambda)=\int_0^\infty\mE\,\mathrm{tr}\,\mathrm{Cov}\big(\bv\,\big|\,\bxi+\tau\bv\big)\,d\tau.
\end{equation}
The integrand is the minimum mean squared error of estimating $\bv$ from the Gaussian observation $\bxi+\tau\bv$, and it decays like $e^{-c\tau^2}$. Both $b$ and $\mathrm{mc}$ are unchanged when $\lambda$ is translated. With the laws of the cut gain \eqref{eq:cutgain}, set
\[
\mathcal B(\pi)=\sum_i\alpha_i\,b\Big(\Nor(\mathbf0,\bS^0_i),\sum_j\frac{\pi_{ij}}{\alpha_i}\delta_{\bm^1_j}\Big)+\sum_j\beta_j\,b\Big(\Nor(\mathbf0,\bS^1_j),\sum_i\frac{\pi_{ij}}{\beta_j}\delta_{\bm^0_i}\Big),
\]
and $\varkappa_M=\min_{\Pi_\bm}(\mathcal L-\mathcal B)-\min_{\Pi_\bm}(\mathcal L-2\mathcal G)$.

\begin{theorem}[Markov projections]\label{thm:markov}
For the family \eqref{eq:mismatchfamily}:
\begin{enumerate}
\item[(a)] For every $s>0$ and $\pi\in\Pi(\alpha,\beta)$, let $L$ be a label with law $\pi$ and, given $L=(i,j)$, let $\bx$ have law $\mQ^{ij}$. Then
\begin{equation}\label{eq:projgap}
D(\mM^\pi\|\bP^{\mu_0})=\sum_{i,j}\pi_{ij}c_{ij}-\frac{1}{2\varepsilon}\int_0^1\mE\,\mathrm{tr}\,\mathrm{Cov}\big(\bu^L(\bx_t,t)\,\big|\,\bx_t\big)\,dt.
\end{equation}
\item[(b)] $0\le b(\nu,\lambda)\le2\,\mathrm{mc}(\nu,\lambda)$, and both inequalities are strict unless $\lambda$ is a point mass. Hence $0\le\varkappa_M\le\varkappa$, and $\varkappa_M>0$ if and only if $\varkappa>0$.
\item[(c)] For every $\pi\in\Pi_\bm$, $D(\mM^\pi\|\bP^{\mu_0})=\frac{s^2M_\star}{2\varepsilon}+\frac{s}{2\varepsilon}\big(\mathcal L(\pi)-\mathcal B(\pi)\big)+o(s)$.
\item[(d)] $\inf_{\pi\in\Pi(\alpha,\beta)}D(\mM^\pi\|\bP^{\mu_0})-V^\star_s=\varkappa_M s/(2\varepsilon)+o(s)$.
\end{enumerate}
\end{theorem}

The proof is in Appendix~\ref{app:markov}. Identity \eqref{eq:projgap} says that the projection recovers exactly the posterior variance of the component drifts. That variance is of order $s^2$, but only where components that share a source or a target overlap, which is in boundary layers of duration $O(1/s)$ at $t=0$ and $t=1$. Inside the layer at $t=0$, in the time variable $\tau=st$, the components that leave source component $i$ are translates $\bxi+\tau\bv$ of one Gaussian moving with velocities $\bv=\bm^1_j$, and the drift variance is the estimation error in \eqref{eq:mmse}. This makes a simple picture precise. Near $t=0$ the posterior is the prior, so the projected drift does not depend on the position within the component. The components separate after a time of order $1/s$, during which the noise moves a particle only by $O(s^{-1/2})$. In this layer the projection sorts particles by position, as the SB does, but only partially. The inequality $b<2\,\mathrm{mc}$ comes from comparing the flow of the layer with the Wasserstein geodesic, and that geodesic is the optimal cut. So the projection recovers the fraction $\mathcal B/(2\mathcal G)$ of the cut gain, and lifted processes remain suboptimal by an amount linear in $s$. They are suboptimal both as path measures and as Markov processes.

In the split example, $\mathcal B=b(\Nor(0,1),\frac12\delta_{-1}+\frac12\delta_1)=\int_0^\infty\mE[\cosh^{-2}(\tau(\xi+\tau v))]\,d\tau=1.018$. Hence $\varkappa_M=2\sqrt{2/\pi}-1.018=0.578=0.362\,\varkappa$. Table~\ref{tab:markov} confirms the slopes $\varkappa_M/(2\varepsilon)$ to three or four digits in one and two dimensions. The ratio $\varkappa_M/\varkappa$ is $0.36$ to $0.39$ in our examples. The function $b$ integrates the MMSE curve of the channel $\bxi+\tau\bv$ against the amplitude $\tau$. The I-MMSE relation of \citet{guo2005mutual} integrates the same curve, for white noise, against the signal-to-noise ratio $\tau^2$ and yields the mutual information between $\bv$ and the observation. The amplitude appears here because the boundary layer is traversed at unit speed in $\tau=st$. The theorem gives no rate in (c) and (d), but the computed excess $D(\mM^\pi\|\bP^{\mu_0})-E_s$ is affine in $s$ up to $O(1/s)$.

\paragraph{Summary.} Combining Theorems~\ref{thm:smallnoise}--\ref{thm:markov} with Theorem~\ref{thm:tight} gives the following picture for lifted constructions between Gaussian mixtures.
\begin{enumerate}
\item[(i)] As $\varepsilon\to0$ at fixed marginals, the best relative error of lifted mixtures and of their Markov projections converges to explicit constants, which vanish if and only if condition (R) holds. In particular they are positive whenever the weights do not match.
\item[(ii)] As the separation $s$ grows at fixed $\varepsilon$ with matched weights, the error of the diagonal lifted mixture is at most $Ce^{-cs^2}$ under (S$_\varepsilon$), and a $K$-component potential certifies this.
\item[(iii)] As $s$ grows at fixed $\varepsilon$ with mismatched weights, the error of the best lifted mixture equals $\varkappa s/(2\varepsilon)+O(1)$ with $\varkappa>0$. It is unbounded, although its relative size decays like $1/s$. The error of the best Markov projection equals $\varkappa_M s/(2\varepsilon)+o(s)$ with $0<\varkappa_M\le\varkappa$ (Theorem~\ref{thm:markov}), so projecting lowers the slope but does not remove it. The constant terms of $V^\star_s$ and of the lifted divergence are explicit (Theorem~\ref{thm:expansion}), and a cut-and-bridge coupling, built from semi-discrete transport within the components and SBs between the cut pieces, has an error that tends to zero.
\item[(iv)] In every case, mixture potentials make the gap of the two-sided bound converge to the primal error, so the regime can be detected from computable quantities.
\end{enumerate}

\section{Numerical experiments}\label{sec:numerics}

%Code for all experiments accompanies this manuscript, and all tables are generated directly from the stored results. 
This section tests the results of Sections~\ref{sec:certificate} and~\ref{sec:whenlifted}. The supplement (Section~\ref{sec:numS}) contains numerical checks of its Sections~\ref{sec:exact}--\ref{sec:stat}, the comparison with sampled-pair estimators, exact sampling, affine references, higher dimension, potentials fitted with the method of \citet{korotin2024light}, and the limit law for fitted potentials.

All experiments here use the Brownian reference with variance $\varepsilon$ per unit time of Section~\ref{sec:certificate}. The ground truth $V^\star$ is computed by log-domain Sinkhorn on a grid covering the component means $\pm7$ standard deviations, with $1200$ points in one dimension and $160^2$ in two, run to an $L^1$ marginal error below $10^{-9}$. In one dimension, refining the grid changed $V^\star$ by about $10^{-7}$ in the case we checked; we did not study grid refinement systematically in two dimensions. For a single pair of Gaussians ($\varepsilon\in\{0.05,1\}$), the grid value, the lower bound and all four upper bounds agree with the closed form of \citet{bunne2023schrodingerbridgegaussianmeasures} to seven significant digits.

For the lower bound we fit \eqref{eq:mixpot}, with diagonal $\bLambda_k$ in two dimensions. We use one initialization at the target components ($K=I_1$) and three random initializations each with $K=6$ and $K=12$, and keep the best. The optimizer uses Gauss--Hermite rules with $60$ nodes per component in one dimension and $20^2$ in two, and the reported $J$ is recomputed with $200$ and $48^2$ nodes. The upper bounds use $30$ nodes per coordinate and component (one dimension) or $12$ (two dimensions) for the static divergence, and $48$ Gauss--Legendre times with $40$ or $24^2$ spatial nodes for the projected one.

\paragraph{Mismatched weights.} The first problem family has different weights on the two sides, so at least one source component must be split among several targets. In one dimension, $\mu_0=0.4\,\Nor(-s,0.25)+0.6\,\Nor(s,0.16)$ and $\mu_1=0.3\,\Nor(1-1.2s,0.16)+0.3\,\Nor(1+0.3s,0.09)+0.4\,\Nor(1+1.5s,0.25)$. In two dimensions, $\mu_0$ has three components with weights $(0.3,0.3,0.4)$ at $s(-1,0)$, $s(1,0.5)$, $s(0,-1)$, and $\mu_1$ has four equally weighted elongated components on a circle of radius $1.5s$. The separation $s$ and the noise $\varepsilon$ vary.

Table~\ref{tab:cert} (and Figure~\ref{fig:cert} in the supplement) show that $J(\rho)\le V^\star\le U$ in all 29 cases. The dual error $(V^\star-J)/V^\star$ is at most $1.2\times10^{-2}$ in one dimension and $1.7\times10^{-2}$ in two, and is below $10^{-5}$ in most one-dimensional cases. The primal error grows with separation and with decreasing noise, and reaches $9.0\%$ in one dimension ($s=4$, $\varepsilon=0.05$) and $20.5\%$ in two ($s=1$, $\varepsilon=0.1$). The gap is therefore mostly primal error: the primal share $(U-V^\star)/\text{gap}$ is at least $0.86$ in one dimension and between $0.60$ and $0.99$ in two. In every case the smallest upper bound was the Markov projection with the entropic coupling.

The primal error is the cutting effect of Section~\ref{sec:whenlifted}, and the limits predicted by Theorems~\ref{thm:smallnoise} and~\ref{thm:mismatch} are compared with these values below. The certificate detects this without access to $V^\star$: in the worst one- and two-dimensional cases the gap is about $9\%$ and $21\%$ of $J(\rho)$, and neither choice of $\pi$ nor the projection removes it.

\begin{table}[t]
\centering\small
\caption{Two-sided bounds for mismatched mixtures. $J(\rho)$: lower bound from the fitted mixture potential. $U$: smallest of the four upper bounds of Proposition~\ref{prop:upper}. $V^\star$: grid Sinkhorn. The last column is the share of the gap due to the primal side.}
\label{tab:cert}
\begin{tabular}{rrrrrrrr}
\toprule
$d$ & $s$ & $\varepsilon$ & $V^\star$ & $J(\rho)$ & $U$ & gap$/V^\star$ & $(U-V^\star)/$gap \\
\midrule
1 & 0.25 & 4 & 1.0801 & 1.0801 & 1.0801 & 4.3e-06 & 1.000 \\
1 & 0.25 & 1 & 0.9484 & 0.9484 & 0.9488 & 3.9e-04 & 1.000 \\
1 & 0.25 & 0.2 & 2.7747 & 2.7747 & 2.7753 & 2.2e-04 & 1.000 \\
1 & 0.25 & 0.05 & 10.7233 & 10.7227 & 10.7284 & 5.3e-04 & 0.896 \\
1 & 0.5 & 4 & 0.8109 & 0.8109 & 0.8110 & 6.3e-05 & 1.000 \\
1 & 0.5 & 1 & 0.7987 & 0.7987 & 0.8009 & 2.8e-03 & 1.000 \\
1 & 0.5 & 0.2 & 2.8776 & 2.8776 & 2.8809 & 1.2e-03 & 1.000 \\
1 & 0.5 & 0.05 & 11.4011 & 11.3989 & 11.4227 & 2.1e-03 & 0.908 \\
1 & 1 & 4 & 0.5945 & 0.5945 & 0.5948 & 4.4e-04 & 1.000 \\
1 & 1 & 1 & 0.8106 & 0.8106 & 0.8136 & 3.6e-03 & 1.000 \\
1 & 1 & 0.2 & 3.2969 & 3.2969 & 3.3338 & 1.1e-02 & 1.000 \\
1 & 1 & 0.05 & 13.2420 & 13.2390 & 13.4279 & 1.4e-02 & 0.984 \\
1 & 2 & 4 & 0.8600 & 0.8600 & 0.8607 & 9.0e-04 & 1.000 \\
1 & 2 & 1 & 1.3402 & 1.3402 & 1.3586 & 1.4e-02 & 1.000 \\
1 & 2 & 0.2 & 5.5231 & 5.5231 & 5.8643 & 6.2e-02 & 1.000 \\
1 & 2 & 0.05 & 21.9277 & 21.6586 & 23.6331 & 9.0e-02 & 0.864 \\
1 & 4 & 4 & 1.5124 & 1.5124 & 1.5163 & 2.6e-03 & 1.000 \\
1 & 4 & 1 & 3.5109 & 3.5109 & 3.6269 & 3.3e-02 & 1.000 \\
1 & 4 & 0.2 & 15.6261 & 15.6157 & 16.8753 & 8.1e-02 & 0.992 \\
1 & 4 & 0.05 & 62.0192 & 61.7284 & 67.5773 & 9.4e-02 & 0.950 \\
2 & 0.5 & 2 & 1.0712 & 1.0709 & 1.0717 & 8.2e-04 & 0.600 \\
2 & 0.5 & 0.5 & 0.6106 & 0.6090 & 0.6245 & 2.6e-02 & 0.893 \\
2 & 0.5 & 0.1 & 1.6458 & 1.6445 & 1.7424 & 5.9e-02 & 0.987 \\
2 & 1 & 2 & 1.0827 & 1.0822 & 1.0854 & 2.9e-03 & 0.841 \\
2 & 1 & 0.5 & 1.1311 & 1.1305 & 1.1837 & 4.7e-02 & 0.989 \\
2 & 1 & 0.1 & 3.9241 & 3.8965 & 4.7297 & 2.1e-01 & 0.967 \\
2 & 2 & 2 & 2.1563 & 2.1496 & 2.1730 & 1.1e-02 & 0.713 \\
2 & 2 & 0.5 & 4.0796 & 4.0663 & 4.3987 & 8.1e-02 & 0.960 \\
2 & 2 & 0.1 & 17.3850 & 17.0851 & 19.6959 & 1.5e-01 & 0.885 \\
\bottomrule
\end{tabular}

\end{table}

\paragraph{Matched weights.} As a control, we give both marginals the same weights and pair the components almost one to one: in one dimension $\mu_1=0.4\,\Nor(1-1.2s,0.16)+0.6\,\Nor(1+1.3s,0.3)$, and in two dimensions the target means are a rotated and scaled copy of the source means. Table~\ref{tab:matched} shows that the lifted construction is then nearly optimal. Its relative error is at most $3.8\times10^{-3}$ in one dimension, where it vanishes to grid accuracy for well-separated components, and at most $3.5\times10^{-2}$ in two. Here the gap is less informative. In two dimensions with $s=2$, the dual error exceeds the primal error, and the gap overstates the primal error by a factor of $3$ to $7$. In one dimension with $s=0.25$ and $\varepsilon=0.05$, the lower-bound optimizer stalled, with a dual error of $5.6\times10^{-3}$ against a primal error of $8\times10^{-5}$.

\begin{table}[t]
\centering\small
\caption{Matched-weight control. Columns as in Table~\ref{tab:cert}, with errors relative to $V^\star$. Entries below $10^{-6}$ are at the accuracy of the grid ground truth, and the primal share is omitted when the gap is below $10^{-5}$.}
\label{tab:matched}
\begin{tabular}{rrrrrrrr}
\toprule
$d$ & $s$ & $\varepsilon$ & $V^\star$ & $(U-V^\star)/V^\star$ & $(V^\star-J)/V^\star$ & gap$/V^\star$ & $(U-V^\star)/$gap \\
\midrule
1 & 0.25 & 4 & 0.9476 & 7.3e-06 & $<10^{-6}$ & 7.3e-06 & -- \\
1 & 0.25 & 1 & 0.8325 & 6.0e-04 & $<10^{-6}$ & 6.0e-04 & 1.00 \\
1 & 0.25 & 0.2 & 2.6727 & 8.6e-05 & $<10^{-6}$ & 8.6e-05 & 1.00 \\
1 & 0.25 & 0.05 & 10.5743 & 8.1e-05 & 5.6e-03 & 5.7e-03 & 0.01 \\
1 & 0.5 & 4 & 0.7338 & 1.0e-04 & $<10^{-6}$ & 1.0e-04 & 1.00 \\
1 & 0.5 & 1 & 0.7368 & 3.8e-03 & $<10^{-6}$ & 3.8e-03 & 1.00 \\
1 & 0.5 & 0.2 & 2.8012 & 2.2e-04 & $<10^{-6}$ & 2.2e-04 & 1.00 \\
1 & 0.5 & 0.05 & 11.2282 & 2.3e-05 & 6.0e-05 & 8.3e-05 & 0.28 \\
1 & 1 & 4 & 0.7124 & 6.1e-04 & $<10^{-6}$ & 6.1e-04 & 1.00 \\
1 & 1 & 1 & 0.9157 & 2.8e-03 & $<10^{-6}$ & 2.8e-03 & 1.00 \\
1 & 1 & 0.2 & 3.2535 & 2.4e-04 & $<10^{-6}$ & 2.4e-04 & 1.00 \\
1 & 1 & 0.05 & 12.8267 & 1.6e-05 & $<10^{-6}$ & 1.6e-05 & 0.98 \\
1 & 2 & 4 & 1.0878 & 8.6e-04 & $<10^{-6}$ & 8.6e-04 & 1.00 \\
1 & 2 & 1 & 1.2644 & 2.4e-04 & $<10^{-6}$ & 2.4e-04 & 1.00 \\
1 & 2 & 0.2 & 4.3094 & $<10^{-6}$ & $<10^{-6}$ & $<10^{-6}$ & -- \\
1 & 2 & 0.05 & 16.9508 & $<10^{-6}$ & $<10^{-6}$ & $<10^{-6}$ & -- \\
1 & 4 & 4 & 1.3393 & 8.4e-06 & $<10^{-6}$ & 8.4e-06 & -- \\
1 & 4 & 1 & 1.8858 & $<10^{-6}$ & $<10^{-6}$ & $<10^{-6}$ & -- \\
1 & 4 & 0.2 & 7.4094 & $<10^{-6}$ & $<10^{-6}$ & $<10^{-6}$ & -- \\
1 & 4 & 0.05 & 29.3509 & $<10^{-6}$ & $<10^{-6}$ & $<10^{-6}$ & -- \\
2 & 0.5 & 2 & 1.2953 & 3.1e-04 & 1.6e-04 & 4.7e-04 & 0.66 \\
2 & 0.5 & 0.5 & 0.8321 & 1.1e-02 & 2.2e-04 & 1.2e-02 & 0.98 \\
2 & 0.5 & 0.1 & 2.0899 & 2.2e-02 & 2.7e-03 & 2.5e-02 & 0.89 \\
2 & 1 & 2 & 1.3134 & 1.4e-03 & 6.2e-04 & 2.0e-03 & 0.69 \\
2 & 1 & 0.5 & 1.2401 & 1.7e-02 & 1.6e-03 & 1.9e-02 & 0.92 \\
2 & 1 & 0.1 & 3.6893 & 3.5e-02 & 3.6e-03 & 3.9e-02 & 0.91 \\
2 & 2 & 2 & 2.0406 & 3.1e-03 & 6.8e-03 & 9.9e-03 & 0.31 \\
2 & 2 & 0.5 & 2.5503 & 3.0e-03 & 5.7e-03 & 8.7e-03 & 0.34 \\
2 & 2 & 0.1 & 9.3095 & 2.1e-03 & 1.2e-02 & 1.5e-02 & 0.14 \\
\bottomrule
\end{tabular}

\end{table}

\paragraph{Small-noise limits and large separation.} Theorems~\ref{thm:smallnoise} and~\ref{thm:separation} account for Tables~\ref{tab:cert} and~\ref{tab:matched}. In one dimension, all the quantities in Theorem~\ref{thm:smallnoise} can be computed accurately. We compute $W_2^2$ as $\int_0^1(F_0^{-1}-F_1^{-1})^2\,du$, by adaptive quadrature split at the cumulative component weights; the result changed by less than $10^{-12}$ when the tolerance was tightened. We compute $\mathrm{MW}_2^2$ by the linear program over the Gaussian costs $W_{ij}$, and $A(\pi)$ by the quadrature of Section~\ref{sec:upper} at $\varepsilon=0$. We minimize the convex function $A$ over $\Pi(\alpha,\beta)$ by sequential quadratic programming. Condition (R) fails for both one-dimensional families. In the matched family, for instance, the ratios of standard deviations are $0.8$ and $1.37$.

Table~\ref{tab:limits} shows that, for mismatched weights, $\delta_M$ ranges from $5\times10^{-4}$ to $0.091$ and agrees with the relative error of the best upper bound at $\varepsilon=0.05$ in Table~\ref{tab:cert} to within $1.3\times10^{-3}$. The $9\%$ error at $s=4$ is therefore the small-noise limit, not an effect of the noise level. Along $\varepsilon\in\{0.05,0.01,0.002\}$ with the entropic coupling, $2\varepsilon D(\mM^\pi_\varepsilon\|\bP^{\mu_0}_\varepsilon)$ equals $6.758$, $6.768$ and $6.771$ at $s=4$, approaching $2A(\pi)=6.771$. Without projection the limiting error $\delta_Q$ is $0.03$--$0.38$, three to sixty times $\delta_M$. Minimizing $A$ over $\pi$ instead of using the linear-programming coupling changes $2A$ only at $s=2$, from $2.3775$ to $2.3756$. For matched weights $\delta_M$ is positive, as (R) fails, but it is at most $8.3\times10^{-5}$ and decreases with $s$. It agrees with the matched rows of Table~\ref{tab:matched}.

For Theorem~\ref{thm:separation}, Table~\ref{tab:sep} reports the relative bound $(\sum_k\alpha_kc_{kk}-J(\rho_s))/\sum_k\alpha_kc_{kk}$ for the matched families, with $\rho_s=\sum_k\lambda_k\rho_k$ and the $K$ weights $\lambda_k$ chosen by maximizing $J$; any choice gives a valid bound. The margin $\min_{\rm cycles}(\text{left side}-\text{right side})/r$ of (S$_\varepsilon$), evaluated for the coefficients of $s$ in the means, is positive in all cases, so the theorem applies. The bound decreases faster than exponentially in $s$. It is below $10^{-8}$ by $s=4$ in one dimension and by $s=6$ in two. It is also never smaller than the primal error measured against the grid solution in Table~\ref{tab:matched}, as it must be. For instance, it is $5.0\times10^{-3}$ against $3.0\times10^{-3}$ at $d=2$, $s=2$, $\varepsilon=0.5$.

\paragraph{Mismatched weights at large separation.} To test Theorem~\ref{thm:mismatch}, we compute $V^\star_s$ on grids with spacing at most a tenth of the smallest component standard deviation and of $\sqrt\varepsilon$, and the lifted upper bounds with $60$ Hermite nodes per component for the static divergence and $96$ Legendre times with $80$ nodes per component for the projection. We take the best of three label couplings: the two of Section~\ref{sec:upper} and the optimal coupling of the slopes. We use three one-dimensional families: the split example $\mu_0=\Nor(0,1)$, $\mu_1=\frac12\Nor(-s,1)+\frac12\Nor(s,1)$; the mismatched family of Table~\ref{tab:cert}; and the matched family of Table~\ref{tab:matched}. In each case $\Pi_\bm$ is a single coupling, so $\varkappa=2\mathcal G(\pi)$, which we compute from the quantile formula for $\mathrm{mc}$: $\varkappa=1.596$ for the split example and $0.531$ for the mismatched family. Table~\ref{tab:mismatch} reports the excess $D-V^\star_s$ for $s$ up to $16$. For the lifted mixtures, the slope between $s=12$ and $s=16$ agrees with $\varkappa/(2\varepsilon)$ to within $0.3\%$ for the split example and $3\%$ for the mismatched family, and in the split example the excess minus $\varkappa s/(2\varepsilon)$ changes by less than $0.01$ between $s=12$ and $s=16$ (it is $-1.27$ at $\varepsilon=0.5$), as \eqref{eq:mismatchrate} predicts. For the matched family the excess vanishes to grid accuracy by $s=4$. The Markov projection also grows linearly. Its slope between $s=12$ and $s=16$ is $0.58$ and $0.29$ for the split example and $0.19$ and $0.09$ for the mismatched family, about $0.36\,\varkappa/(2\varepsilon)$ in each case.

\paragraph{Markov projections.} Table~\ref{tab:markov} tests Theorem~\ref{thm:markov}. We compute $\mathcal B$ by Gauss--Hermite quadrature in space and the midpoint rule in $\tau$, and $D(\mM^\pi\|\bP^{\mu_0})$ for the optimal coupling of the slopes with $400$ Legendre times, for $s$ up to $64$ and including the two-dimensional family of Table~\ref{tab:expansion}. We subtract $E_s$ from Theorem~\ref{thm:expansion} and report the slopes of the remainder. They converge to the predicted $\varkappa_M/(2\varepsilon)$, and between $s=32$ and $s=64$ they agree with it to within $5\times10^{-4}$ in every case. The ratio $\varkappa_M/\varkappa$ is $0.362$ for the split example, $0.366$ for the mismatched family and $0.390$ in two dimensions, so the empirical rule $\varkappa_M\approx0.36\,\varkappa$ is a coincidence of the one-dimensional examples. The slopes of Table~\ref{tab:mismatch} are slightly lower for the mismatched family because there the best of three couplings is used, at moderate $s$.

\begin{table}[t]
\centering\small
\begin{tabular}{lrrrrrrrr}
\toprule
family & $\varkappa$ & $\varkappa_M$ & $\varkappa_M/\varkappa$ & $\varepsilon$ & $8\to16$ & $16\to32$ & $32\to64$ & $\varkappa_M/(2\varepsilon)$ \\
\midrule
split (1D) & 1.596 & 0.578 & 0.362 & 0.5 & 0.5787 & 0.5783 & 0.5782 & 0.5782 \\
 & & & & 1 & 0.2902 & 0.2894 & 0.2892 & 0.2891 \\
\midrule
mismatched (1D) & 0.531 & 0.194 & 0.366 & 0.5 & 0.1967 & 0.1950 & 0.1946 & 0.1941 \\
 & & & & 1 & 0.1014 & 0.0983 & 0.0975 & 0.0971 \\
\midrule
mismatched (2D) & 0.797 & 0.311 & 0.390 & 0.5 & 0.3127 & 0.3114 & 0.3110 & 0.3110 \\
 & & & & 1 & 0.1588 & 0.1564 & 0.1557 & 0.1555 \\
\bottomrule
\end{tabular}

\caption{Markov projections at large separation (Theorem~\ref{thm:markov}). Columns $8\to16$, $16\to32$, $32\to64$: slopes of $D(\mM^{\pi}\|\bP^{\mu_0})-E_s$ between the given separations, for the optimal coupling $\pi$ of the slopes; last column: the predicted slope. $\varkappa_M=2\mathcal G-\mathcal B$ here, because $\Pi_\bm$ is a single coupling.}
\label{tab:markov}
\end{table}

\begin{table}[t]
\centering\small
\caption{Excess $D-V^\star_s$ at fixed noise and growing separation $s$ (Theorem~\ref{thm:mismatch}). Rows $\mQ^\pi$: best lifted mixture; rows $\mM^\pi$: best Markov projection. ``Slope'': $(\text{excess at }s=16-\text{excess at }s=12)/4$. Last column: the slope $\varkappa/(2\varepsilon)$ predicted for $\mQ^\pi$. ``Split'': $\mu_0=\Nor(0,1)$, $\mu_1=\frac12\Nor(-s,1)+\frac12\Nor(s,1)$; ``mismatched'' and ``matched'': the one-dimensional families of Tables~\ref{tab:cert} and~\ref{tab:matched}.}
\label{tab:mismatch}
\setlength{\tabcolsep}{4pt}\footnotesize
\begin{tabular}{llrrrrrrrr}
\toprule
family & & $\varepsilon$ & $s=2$ & $s=4$ & $s=8$ & $s=12$ & $s=16$ & slope & $\varkappa/(2\varepsilon)$ \\
\midrule
split & $\mQ^\pi$ & 0.5 & 1.988 & 5.153 & 11.507 & 17.882 & 24.261 & 1.595 & 1.596 \\
split & $\mM^\pi$ & 0.5 & 0.351 & 1.412 & 3.703 & 6.011 & 8.322 & 0.578 &  \\
split & $\mQ^\pi$ & 1 & 0.842 & 2.373 & 5.514 & 8.690 & 11.874 & 0.796 & 0.798 \\
split & $\mM^\pi$ & 1 & 0.156 & 0.649 & 1.773 & 2.919 & 4.071 & 0.288 &  \\
\midrule
mismatched & $\mQ^\pi$ & 0.5 & 0.479 & 1.393 & 3.431 & 5.526 & 7.636 & 0.527 & 0.531 \\
mismatched & $\mM^\pi$ & 0.5 & 0.080 & 0.375 & 1.101 & 1.862 & 2.631 & 0.192 &  \\
mismatched & $\mQ^\pi$ & 1 & 0.156 & 0.517 & 1.445 & 2.454 & 3.489 & 0.259 & 0.265 \\
mismatched & $\mM^\pi$ & 1 & 0.018 & 0.116 & 0.427 & 0.786 & 1.159 & 0.093 &  \\
\midrule
matched & $\mQ^\pi$ & 0.5 & $<10^{-3}$ & $<10^{-3}$ & $<10^{-3}$ & $<10^{-3}$ & $<10^{-3}$ & $<10^{-3}$ & 0 \\
matched & $\mM^\pi$ & 0.5 & $<10^{-3}$ & $<10^{-3}$ & $<10^{-3}$ & $<10^{-3}$ & $<10^{-3}$ & $<10^{-3}$ &  \\
matched & $\mQ^\pi$ & 1 & 0.001 & $<10^{-3}$ & $<10^{-3}$ & $<10^{-3}$ & $<10^{-3}$ & $<10^{-3}$ & 0 \\
matched & $\mM^\pi$ & 1 & $<10^{-3}$ & $<10^{-3}$ & $<10^{-3}$ & $<10^{-3}$ & $<10^{-3}$ & $<10^{-3}$ &  \\
\bottomrule
\end{tabular}

\end{table}

\paragraph{The constant term.} To test Theorem~\ref{thm:expansion} and Remark~\ref{rem:boundarylayer}, we compare $V^\star_s$ with the truncations $E_1=\frac{s^2M_\star}{2\varepsilon}$, $E_2=E_1+\frac{s\,m_\star}{2\varepsilon}$, $E_3=E_s=E_2+c_0$ and $E_4=E_3-\frac{\pi^2\varepsilon\mathfrak f}{12s}$. We use the three one-dimensional families of Table~\ref{tab:mismatch} and the two-dimensional mismatched family of Table~\ref{tab:cert}, which is of the form \eqref{eq:mismatchfamily} with $\bn^0_i=\mathbf0$ and $\bn^1_j=(0.5,0)$. For the latter we extend the grid computation of $V^\star_s$ to $s=6$. In every case $\Pi_\bm$ is a single coupling. We solve the semi-discrete problems by minimizing the dual with a softmax smoothing whose temperature decreases to $10^{-3}$, on a uniform grid of $8\cdot10^4$ points in one dimension and $801^2$ points in two. The cell bridges are computed by grid Sinkhorn on the cut pieces. Their densities are discontinuous, so the grid error is of first order in the spacing; we therefore extrapolate from grids with $3000$ and $1500$ nodes in one dimension, and $240^2$ and $120^2$ in two. The extrapolation changes $c_0$ by less than $2\cdot10^{-3}$ in one dimension and by about $0.01$ in two. All of these steps take $1.5$ to $5$ seconds in one dimension and about $30$ seconds in two, independently of $s$, whereas the grid computation of $V^\star_s$ at $s=6$ in two dimensions takes $1$ to $2$ minutes. For the lifted mixtures we report $\min_\pi(\sum\pi_{ij}c_{ij}-H_\pi(J\,|\,I))$, computed by Sinkhorn on the label space. By Theorem~\ref{thm:expansion}(c), it agrees with the best lifted divergence of Table~\ref{tab:mismatch} to within $1.5\cdot10^{-2}$ at $s=2$ and $10^{-6}$ at $s\ge4$.

Table~\ref{tab:expansion} shows the result. The second-order truncation $E_2$ leaves an error of order one, as expected. The constant $c_0$ removes it: $E_3-V^\star_s$ is nonnegative in every case, as part (a) requires, and decreases like $1/s$. Its product with $s$ at the two largest separations is $0.18$ to $0.19$ and $0.34$ to $0.35$ for the split example, $0.69$ and $1.31$ to $1.34$ for the mismatched family, and $0.59$ to $0.60$ and $1.06$ to $1.10$ in two dimensions, at $\varepsilon=0.5$ and $1$ respectively. The boundary-layer term of Remark~\ref{rem:boundarylayer} accounts for most of this decay. At the largest separation, $E_4$ reduces the error by factors of $9.5$ to $120$ in one dimension and $22$ to $77$ in two, to at most $4.4\times10^{-3}$. For the matched family, $c_0=\sum_k\alpha_kc^0_{kk}$, the cells are trivial, and $E_3$ agrees with $V^\star_s$ to grid accuracy for $s\ge4$, consistent with Theorem~\ref{thm:separation}. The lifted error grows linearly, whereas the error of the cut-and-bridge bound $E_3$ tends to zero. At $s=6$ in two dimensions, for instance, it is $0.10$ against $3.9$ at $\varepsilon=0.5$, and $0.18$ against $1.6$ at $\varepsilon=1$.

\begin{table}[t]
\centering\small
\caption{Truncations of the large-separation expansion (Theorem~\ref{thm:expansion}, Remark~\ref{rem:boundarylayer}). $E_1$: transport of the means; $E_2$: with the cuts; $E_3=E_s$: with the cell bridges; $E_4$: with the boundary layers. ``Lifted'': $\min_\pi(\sum\pi_{ij}c_{ij}-H_\pi(J\,|\,I))$, the best lifted divergence up to $Ce^{-cs^2}$. The one-dimensional families are those of Table~\ref{tab:mismatch}; ``2D'' is the mismatched family of Table~\ref{tab:cert}.}
\label{tab:expansion}
\setlength{\tabcolsep}{4pt}\footnotesize
\begin{tabular}{lrrrrrrrrr}
\toprule
family & $\varepsilon$ & $s$ & $V^\star_s$ & lifted$-V^\star_s$ & $E_1-V^\star_s$ & $E_2-V^\star_s$ & $E_3-V^\star_s$ & $E_4-V^\star_s$ & $c_0$ \\
\midrule
split & 0.5 & 2 & 1.383 & 1.987 & 2.62 & -0.574 & +0.0776 & -0.0046 & 0.6517 \\
 & & 4 & 10.216 & 5.153 & 5.78 & -0.599 & +0.0530 & +0.0119 &  \\
 & & 8 & 51.862 & 11.507 & 12.14 & -0.628 & +0.0232 & +0.0026 &  \\
 & & 16 & 231.108 & 24.261 & 24.89 & -0.640 & +0.0114 & +0.0012 &  \\
split & 1 & 2 & 0.603 & 0.827 & 1.40 & -0.199 & +0.1438 & -0.0208 & 0.3424 \\
 & & 4 & 5.056 & 2.373 & 2.94 & -0.248 & +0.0945 & +0.0123 &  \\
 & & 8 & 25.915 & 5.514 & 6.08 & -0.298 & +0.0443 & +0.0031 &  \\
 & & 16 & 115.555 & 11.874 & 12.44 & -0.321 & +0.0212 & +0.0006 &  \\
\midrule
mismatched & 0.5 & 2 & 2.327 & 0.478 & -0.81 & -1.353 & +0.3185 & -0.0139 & 1.6715 \\
 & & 4 & 6.480 & 1.393 & -0.42 & -1.500 & +0.1718 & +0.0055 &  \\
 & & 8 & 23.674 & 3.431 & 0.58 & -1.585 & +0.0860 & +0.0029 &  \\
 & & 16 & 94.317 & 7.636 & 2.71 & -1.629 & +0.0429 & +0.0013 &  \\
mismatched & 1 & 2 & 1.340 & 0.153 & -0.58 & -0.853 & +0.4649 & -0.1999 & 1.3181 \\
 & & 4 & 3.511 & 0.517 & -0.48 & -1.021 & +0.2973 & -0.0351 &  \\
 & & 8 & 12.199 & 1.445 & -0.07 & -1.155 & +0.1634 & -0.0028 &  \\
 & & 16 & 47.579 & 3.489 & 0.93 & -1.234 & +0.0838 & +0.0007 &  \\
\midrule
matched & 0.5 & 2 & 1.918 & 0.000 & -1.64 & -1.238 & +0.0001 & +0.0001 & 1.2381 \\
 & & 4 & 3.158 & 0.000 & -2.04 & -1.238 & +0.0000 & +0.0000 &  \\
 & & 8 & 7.318 & -0.000 & -2.84 & -1.238 & +0.0000 & +0.0000 &  \\
 & & 16 & 22.358 & -0.000 & -4.44 & -1.238 & +0.0000 & +0.0000 &  \\
matched & 1 & 2 & 1.264 & 0.001 & -1.12 & -0.924 & +0.0014 & +0.0014 & 0.9258 \\
 & & 4 & 1.886 & 0.000 & -1.33 & -0.926 & +0.0000 & +0.0000 &  \\
 & & 8 & 3.966 & -0.000 & -1.73 & -0.926 & +0.0000 & +0.0000 &  \\
 & & 16 & 11.486 & -0.000 & -2.53 & -0.926 & +0.0000 & +0.0000 &  \\
\midrule
2D & 0.5 & 2 & 4.080 & 0.987 & 0.55 & -1.046 & +0.3799 & +0.1006 & 1.4255 \\
 & & 3 & 9.224 & 1.628 & 1.19 & -1.202 & +0.2235 & +0.0373 &  \\
 & & 4 & 16.599 & 2.351 & 1.91 & -1.275 & +0.1501 & +0.0104 &  \\
 & & 6 & 38.197 & 3.892 & 3.45 & -1.328 & +0.0976 & +0.0044 &  \\
2D & 1 & 2 & 2.657 & 0.376 & -0.34 & -1.140 & +0.5198 & -0.0389 & 1.6598 \\
 & & 3 & 5.320 & 0.620 & -0.11 & -1.309 & +0.3504 & -0.0221 &  \\
 & & 4 & 9.057 & 0.932 & 0.20 & -1.396 & +0.2642 & -0.0151 &  \\
 & & 6 & 19.910 & 1.649 & 0.91 & -1.476 & +0.1838 & -0.0024 &  \\
\bottomrule
\end{tabular}

\end{table}

\begin{table}[t]
\centering\small
\caption{Small-noise limits in one dimension (Theorem~\ref{thm:smallnoise}). $\delta_Q=\mathrm{MW}_2^2/W_2^2-1$ and $\delta_M=2\min_\pi A(\pi)/W_2^2-1$ are the limiting relative errors of the best lifted mixture and of the best Markov projection. The last column is the relative error $(U-V^\star)/V^\star$ observed at $\varepsilon=0.05$ (Tables~\ref{tab:cert} and~\ref{tab:matched}).}
\label{tab:limits}
\begin{tabular}{lrrrrrrr}
\toprule
weights & $s$ & $W_2^2$ & $\mathrm{MW}_2^2$ & $2\min_\pi A(\pi)$ & $\delta_Q$ & $\delta_M$ & $\varepsilon=0.05$ \\
\midrule
mismatched & 0.25 & 1.0697 & 1.1017 & 1.0702 & 0.0299 & 5.0e-04 & 4.7e-04 \\
mismatched & 0.5 & 1.1426 & 1.2378 & 1.1449 & 0.0832 & 0.0020 & 0.0019 \\
mismatched & 1 & 1.3329 & 1.6520 & 1.3522 & 0.2394 & 0.0144 & 0.0140 \\
mismatched & 2 & 2.2017 & 3.0490 & 2.3756 & 0.3848 & 0.0790 & 0.0778 \\
mismatched & 4 & 6.2077 & 8.1170 & 6.7713 & 0.3076 & 0.0908 & 0.0896 \\
\midrule
matched & 0.25 & 1.0621 & 1.0715 & 1.0622 & 0.0088 & 8.3e-05 & 8.1e-05 \\
matched & 0.5 & 1.1298 & 1.1346 & 1.1298 & 0.0043 & 2.5e-05 & 2.3e-05 \\
matched & 1 & 1.2862 & 1.2871 & 1.2862 & 7.1e-04 & 1.3e-05 & 1.6e-05 \\
matched & 2 & 1.6971 & 1.6971 & 1.6971 & $<10^{-6}$ & $<10^{-6}$ & $<10^{-6}$ \\
\bottomrule
\end{tabular}

\end{table}

\begin{table}[t]
\centering\small
\caption{Explicit certificate of Theorem~\ref{thm:separation} for the matched families: relative bound $(\sum_k\alpha_kc_{kk}-J(\rho_s))/\sum_k\alpha_kc_{kk}$ on the primal error of the lifted construction with diagonal label coupling, for separation $s$. Last column: margin of condition (S$_\varepsilon$).}
\label{tab:sep}
\begin{tabular}{lrrrrrrrr}
\toprule
problem & $\varepsilon$ & $s=0.5$ & $s=1$ & $s=2$ & $s=3$ & $s=4$ & $s=6$ & margin \\
\midrule
$d=1$ & 0.2 & 3.6e-02 & 9.7e-03 & 4.6e-06 & 7.4e-09 & $<10^{-12}$ & $<10^{-12}$ & 2.25 \\
$d=1$ & 0.05 & 1.3e-02 & 2.2e-03 & 7.7e-07 & 1.9e-09 & $<10^{-12}$ & $<10^{-12}$ & 1.14 \\
$d=2$ & 0.5 & 3.1e-01 & 1.8e-01 & 5.0e-03 & 1.7e-05 & 1.1e-08 & 2.9e-10 & 1.66 \\
$d=2$ & 0.1 & 1.7e-01 & 9.3e-02 & 8.3e-03 & 3.4e-04 & 6.9e-06 & 4.2e-09 & 0.75 \\
\bottomrule
\end{tabular}

\end{table}

\paragraph{Tightness.} To test Theorem~\ref{thm:tight}, we return to the five cases of Table~\ref{tab:cert} with the largest dual errors. We take the grid potential $\rho^\star$ and build the $K$-component mixture of the proof, with centers on a regular grid covering $\mu_1$ and with $h$ chosen from a short list. We use one modification that keeps the potential in the class \eqref{eq:mixpot}: we fit a diagonal quadratic $Q$ to $\log\rho^\star$ under $\mu_1$, and smooth and discretize $\rho^\star e^{-Q}$ in place of $\rho^\star$. Every component $e^{Q}\varphi_h(\cdot-\bz)$ is then an admissible exponential quadratic, since its precision is that of $Q$ plus $h^{-2}\bI$, and the proof applies unchanged to the flatter function $\log\rho^\star-Q$. For small $K$ we also run L-BFGS on $J$ from this initialization. Every value of $J$ is recomputed on the finer quadrature and is a valid lower bound, however $\rho$ was obtained.

Table~\ref{tab:tight} reports the dual error $V^\star-J$. The construction converges in every case. In one dimension its error falls from order one at $K=16$ to about $10^{-2}$ at $K=128$, much faster than the guaranteed $K^{-1}$, and then levels off at the accuracy of the grid potential. In two dimensions it converges more slowly, as the rate $K^{-1/2}$ suggests, and is still $1.75$ at $K=576$ in the hardest case. Started from the construction with $K\le32$ in one dimension, the optimizer reduces the dual error to $4.6\times10^{-3}$ and $6.4\times10^{-2}$ in the two cases with $\varepsilon=0.05$, against $0.27$ and $0.29$ in Table~\ref{tab:cert}, and matches the $1.0\times10^{-2}$ of that table in the third. With $K=36$ in two dimensions at $s=1$, it reduces the dual error to $4.8\times10^{-3}$, against $2.8\times10^{-2}$. In these four cases the gap is now within $1.2\%$ of the primal error, as the corollary of Theorem~\ref{thm:tight} predicts. In the fifth case ($d=2$, $s=2$) the optimizer reaches $0.59$ with $K=64$, worse than the $0.30$ of Table~\ref{tab:cert}. The theorem bounds $J_K$, not what a local optimizer finds. The construction requires an approximation of $\rho^\star$, which a grid provides only in low dimension.

\begin{table}[t]
\centering\small
\caption{Dual error $V^\star-J(\rho)$ of $K$-component mixture potentials. ``Construction'': the potential of the proof of Theorem~\ref{thm:tight}, built from the grid potential after factoring out a fitted Gaussian. ``Optimized'': L-BFGS on $J$ started from the construction, best value with at most $K$ components. The last two columns repeat the dual and primal errors of Table~\ref{tab:cert}.}
\label{tab:tight}
\begin{tabular}{rrrrrrrr}
\toprule
$d$ & $s$ & $\varepsilon$ & $K$ & construction & optimized & Table~\ref{tab:cert} & $U-V^\star$ \\
\midrule
1 & 2 & 0.05 & 16 & 3.63 & 3.6e-02 & 0.27 & 1.71 \\
 & &  & 32 & 0.95 & 4.6e-03 &  &  \\
 & &  & 64 & 0.15 & -- &  &  \\
 & &  & 128 & 1.0e-02 & -- &  &  \\
 & &  & 256 & 9.6e-03 & -- &  &  \\
\midrule
1 & 4 & 0.05 & 16 & 61.28 & 1.60 & 0.29 & 5.56 \\
 & &  & 32 & 26.22 & 6.4e-02 &  &  \\
 & &  & 64 & 5.68 & -- &  &  \\
 & &  & 128 & 0.71 & -- &  &  \\
 & &  & 256 & 0.22 & -- &  &  \\
\midrule
1 & 4 & 0.2 & 16 & 5.00 & 1.0e-02 & 1.0e-02 & 1.25 \\
 & &  & 32 & 1.61 & 1.0e-02 &  &  \\
 & &  & 64 & 0.23 & -- &  &  \\
 & &  & 128 & 1.6e-02 & -- &  &  \\
 & &  & 256 & 4.8e-03 & -- &  &  \\
\midrule
2 & 1 & 0.1 & 16 & 1.69 & 0.11 & 2.8e-02 & 0.81 \\
 & &  & 36 & 1.60 & 4.8e-03 &  &  \\
 & &  & 64 & 1.19 & 4.8e-03 &  &  \\
 & &  & 144 & 0.56 & -- &  &  \\
 & &  & 576 & 8.7e-02 & -- &  &  \\
\midrule
2 & 2 & 0.1 & 16 & 13.48 & 4.33 & 0.30 & 2.31 \\
 & &  & 36 & 14.24 & 0.84 &  &  \\
 & &  & 64 & 11.96 & 0.59 &  &  \\
 & &  & 144 & 6.76 & -- &  &  \\
 & &  & 576 & 1.75 & -- &  &  \\
\bottomrule
\end{tabular}

\end{table}

\section{Discussion}\label{sec:discussion}

The common thread of this paper is that an SB, or an approximation to one, is determined by a single target-side potential, and that the divergence between two such bridges is a semi-dual gap. For Gaussian-mixture marginals this gives a practical recommendation: a lifted construction should be reported together with the lower bound from a mixture potential. Lifted constructions are cheap. Theorems~\ref{thm:smallnoise}, \ref{thm:separation} and~\ref{thm:mismatch} say when they are close to optimal: when the components are well separated and their weights match. When the weights differ, their error has a positive relative limit as the noise vanishes and grows linearly with the separation at fixed noise, and Markovian projection lowers the slope of this growth but does not remove it (Theorem~\ref{thm:markov}). A mixture potential costs one optimization, and by Theorem~\ref{thm:tight} it can certify the primal error to any accuracy as the number of components grows. The gap between the two tells a user, without a reference solution, whether the lifted answer can be trusted. When it cannot, the potential gives a process that is the exact SB to a target within the gap of the prescribed one.

\paragraph{Limitations.} The bridge generated by a potential is exact for that potential; it does not remove the error of the potential itself, which the supplement quantifies for fitted mixtures. The drift and the transition kernel require a tractable transition density, which is available for affine references and a few other cases.

The bounds of Section~\ref{sec:certificate} bracket the optimal value for prescribed mixtures rather than solving the problem, and they have limitations of their own. As computed here they are numerical approximations of exact bounds: they rest on quadrature without a rigorous error bound and on exact marginals of the label coupling, and the Monte Carlo versions carry a standard error. Rigorous enclosures, for instance by interval arithmetic or explicit quadrature error bounds for log-sum-exp integrands, would make them certificates in the computational sense. The gap does not say which side is responsible for it, and when the primal side is nearly optimal the gap mostly reflects the dual side (Table~\ref{tab:matched}). The lower-bound optimizer stalls in some hard cases (Table~\ref{tab:lightsb} of the supplement). Theorem~\ref{thm:tight} guarantees that the gap converges to the primal error as $K$ grows, but its rate degrades with dimension, and it concerns the best $K$-component potential rather than the one an optimizer finds (Table~\ref{tab:tight}). The results of Section~\ref{sec:whenlifted} are asymptotic. Theorem~\ref{thm:smallnoise} gives no rate in $\varepsilon$. The leading constants $\varkappa$, $c_0$ and $\varkappa_M$ are explicit, but the constants $c$ and $C$ in the remainders of Theorems~\ref{thm:separation} and~\ref{thm:mismatch} are not. Theorem~\ref{thm:expansion}(b) and Theorem~\ref{thm:markov}(c),(d) give no rate for their remainders, although Remark~\ref{rem:boundarylayer} suggests that the remainder in Theorem~\ref{thm:expansion}(b) is of order $1/s$. Condition (S$_\varepsilon$) is sufficient but not necessary. Our test in higher dimension (Table~\ref{tab:highd} of the supplement) adds only Gaussian coordinates. Finally, all our experiments use synthetic data.

\paragraph{Future work.} Several extensions are natural. A better optimizer for the lower bound, with full precision matrices, warm starts across noise levels and more components, would narrow the gap where it is now dominated by the dual side. The dual solution could also be used as a primal one: a mixture potential fitted to $(\mu_0,\mu_1)$ defines the exact SB to a nearby target, and correcting its terminal marginal would give a feasible process that can improve on lifted constructions. On the theoretical side, a rate in Theorem~\ref{thm:expansion}(b) and a proof of the boundary-layer term \eqref{eq:boundarylayer} would connect the joint limit of Remark~\ref{rem:scaling} with the semi-discrete expansions of \citet{altschuler2022asymptotics}, and a necessary and sufficient form of (S$_\varepsilon$) would complete the matched-weight case. Fast rates for misspecified or growing mixture classes, confidence intervals for the error based on Theorem~\ref{thm:asymp}, the multivariate Ornstein--Uhlenbeck references of Remark~\ref{rem:gaussian}, which are not covered by the reduction to a Brownian reference, and evaluation on real snapshot data remain open.

\appendix
\section{Proofs}\label{app:proofs}

This appendix contains the proofs for Section~\ref{sec:whenlifted}. The proofs for Section~\ref{sec:certificate} are in Section~\ref{app:proofsS} of the supplement.

\subsection{Gaussian component bridges}

\begin{lemma}\label{lem:Bk}
Let $\gamma$ be the static SB between $\Nor(\mathbf a,\bS_0)$ and $\Nor(\bb,\bS_1)$ for the reference $\sqrt\varepsilon\,d\bw_t$, with cross-covariance $\bC$ given by \eqref{eq:gausscross}. Let $\bG=\bS_0^{1/2}\bS_1\bS_0^{1/2}$ and let $\bB$ be defined by \eqref{eq:Bk} with $(\bS_0,\bG)$ in place of $(\bS^0_k,\bG_k)$. Then:
\begin{enumerate}
\item[(a)] $\bC^\top\bS_0^{-1}=\bB/\varepsilon$, and $\bB=\bS_1-\bC^\top\bS_0^{-1}\bC$ is the conditional covariance of $\by$ given $\bx$ under $\gamma$.
\item[(b)] $\bB/\varepsilon$ increases, in the Loewner order, as $\varepsilon$ decreases, and converges to $\bA=\bS_0^{-1/2}\bG^{1/2}\bS_0^{-1/2}$ as $\varepsilon\to0$.
\item[(c)] $\gamma(d\bx,d\by)=\Nor(\bx;\mathbf a,\bS_0)\,q(0,\bx,1,\by)\,\rho(\by)/\rho_0(\bx)\,d\bx\,d\by$ with $\rho(\by)=\exp(\bfeta^\top\by-\frac12\by^\top\bLambda\by)$, $\bLambda=\bB^{-1}-\bI/\varepsilon$, $\bfeta=\bB^{-1}\bb-\mathbf a/\varepsilon$, and $\bI+\varepsilon\bLambda=\varepsilon\bB^{-1}\succ0$.
\end{enumerate}
\end{lemma}

\begin{proof}
Let $\bD=(4\bG+\varepsilon^2\bI)^{1/2}$, so that $\bC=\frac12\bS_0^{1/2}(\bD-\varepsilon\bI)\bS_0^{-1/2}$ and $\bC^\top\bS_0^{-1}=\frac12\bS_0^{-1/2}(\bD-\varepsilon\bI)\bS_0^{-1/2}=\bB/\varepsilon$. Since $(\bD-\varepsilon\bI)^2=4\bG-2\varepsilon(\bD-\varepsilon\bI)$,
\[\bC^\top\bS_0^{-1}\bC=\tfrac14\bS_0^{-1/2}(\bD-\varepsilon\bI)^2\bS_0^{-1/2}=\bS_1-\tfrac\varepsilon2\bS_0^{-1/2}(\bD-\varepsilon\bI)\bS_0^{-1/2}=\bS_1-\bB,\]
which proves (a). For (b), $\bB/\varepsilon=\bS_0^{-1/2}f_\varepsilon(\bG)\bS_0^{-1/2}$ with $f_\varepsilon(g)=\frac12(\sqrt{4g+\varepsilon^2}-\varepsilon)$, which decreases in $\varepsilon$ and tends to $\sqrt g$. For (c), by (a) the conditional law of $\by$ given $\bx$ is $\Nor(\bb+\bB(\bx-\mathbf a)/\varepsilon,\bB)$, whose log-density is, up to a function of $\bx$,
\[-\tfrac12\by^\top\bB^{-1}\by+\by^\top\bB^{-1}\bb+\by^\top(\bx-\mathbf a)/\varepsilon=-\frac{\|\by-\bx\|^2}{2\varepsilon}+\bfeta^\top\by-\tfrac12\by^\top\bLambda\by+(\text{function of }\bx).\]
Normalizing in $\by$ identifies the function of $\bx$ as $-\log\rho_0(\bx)$. \end{proof}

\subsection{Proof of Theorem~\ref{thm:smallnoise}}\label{app:smallnoise}

Write $\mathcal H(\nu)=-\int\nu\log\nu$ for the differential entropy. Gaussian mixtures have finite entropy and finite moments of all orders. For a coupling $\gamma$ of $(\mu_0,\mu_1)$ with finite entropy,
\begin{equation}\label{eq:Dentropy}
D(\gamma\|\mu_0\otimes q)=\frac{1}{2\varepsilon}\mE_\gamma\|\by-\bx\|^2-\mathcal H(\gamma)+\mathcal H(\mu_0)+\frac d2\log(2\pi\varepsilon),\qquad \mathcal H(\gamma)\le\mathcal H(\mu_0)+\mathcal H(\mu_1).
\end{equation}

\emph{(a).} By \eqref{eq:Dentropy}, $\varepsilon D(\gamma\|\mu_0\otimes q)\ge\frac12W_2^2-\varepsilon\mathcal H(\mu_1)+\frac{\varepsilon d}2\log(2\pi\varepsilon)$ for every coupling, so $\liminf\varepsilon V^\star_\varepsilon\ge\frac12W_2^2$. For the upper bound we use the block approximation of \citet{carlier2017convergence}. Fix $h\in(0,1]$, let $\mathcal Q_h=\{h(\mathbf k+[0,1)^d):\mathbf k\in\mathbb Z^d\}$ be the partition of $\bR^d$ into half-open cubes of side $h$, and let $\gamma^\circ$ be an optimal coupling for $W_2$. For $Q\in\mathcal Q_h$ let $\mu_0^Q=\mu_0(\cdot\cap Q)/\mu_0(Q)$ be $\mu_0$ conditioned on $Q$, which is well defined because $\mu_0$ has a positive density, and define $\mu_1^Q$ likewise. Set
\[\gamma_h=\sum_{Q,Q'\in\mathcal Q_h}\gamma^\circ(Q\times Q')\,\mu_0^Q\otimes\mu_1^{Q'},\]
so $\gamma_h$ moves the same mass as $\gamma^\circ$ from each cube $Q$ to each cube $Q'$ but spreads it independently within $Q\times Q'$. Since $\sum_{Q'}\gamma^\circ(Q\times Q')=\mu_0(Q)$, the first marginal of $\gamma_h$ is $\sum_Q\mu_0(Q)\mu_0^Q=\mu_0$, and likewise the second is $\mu_1$.

To bound the cost, draw $(\bx',\by')\sim\gamma^\circ$, let $K,K'\in\mathcal Q_h$ be the cubes containing $\bx'$ and $\by'$, and given $(K,K')$ draw $\bx\sim\mu_0^K$ and $\by\sim\mu_1^{K'}$ independently. Then $(\bx,\by)\sim\gamma_h$, and $\|\bx-\bx'\|,\|\by-\by'\|\le\sqrt d\,h$ because a cube of side $h$ has diameter $\sqrt d\,h$. By Minkowski's inequality, $(\mE_{\gamma_h}\|\by-\bx\|^2)^{1/2}\le W_2+2\sqrt d\,h$.

To bound the entropy, write $a_Q=\mu_0(Q)$, $b_{Q'}=\mu_1(Q')$ and $p_{QQ'}=\gamma^\circ(Q\times Q')$. On $Q\times Q'$, $\gamma_h$ has density $p_{QQ'}\mu_0(\bx)\mu_1(\by)/(a_Qb_{Q'})$, hence
\[-\mathcal H(\gamma_h)=-\mathcal H(\mu_0)-\mathcal H(\mu_1)+I_h,\qquad I_h=\sum_{Q,Q'}p_{QQ'}\log\frac{p_{QQ'}}{a_Qb_{Q'}}.\]
Here $I_h$ is the mutual information of the cube indices $(K,K')$, whose joint law is $(p_{QQ'})$. These are discrete, so their conditional entropy $-\sum_{Q,Q'}p_{QQ'}\log(p_{QQ'}/b_{Q'})$ is nonnegative, and $I_h\le H_h:=-\sum_Qa_Q\log a_Q$ provided $H_h<\infty$. To bound $H_h$, let $\varphi=\Nor(\cdot;\mathbf0,\bI)$, let $\bx_Q$ be the center of $Q$, and apply Gibbs' inequality $-\sum_Qa_Q\log a_Q\le-\sum_Qa_Q\log w_Q$ (that is, $D(a\|w)\ge0$) with the probability vector $w_Q=h^d\varphi(\bx_Q)/Z_h$, where $Z_h=\sum_Qh^d\varphi(\bx_Q)$. This gives
\[H_h\le d\log(1/h)+\tfrac d2\log(2\pi)+\tfrac12\sum_Qa_Q\|\bx_Q\|^2+\log Z_h.\]
For $\bx\in Q$ we have $\|\bx-\bx_Q\|\le\sqrt d\,h/2\le\sqrt d/2$, so $\|\bx_Q\|^2\le2\|\bx\|^2+d/2$ and $\|\bx_Q\|^2\ge\frac12\|\bx\|^2-d/4$. The first inequality gives $\sum_Qa_Q\|\bx_Q\|^2\le2\mE_{\mu_0}\|\bx\|^2+d/2$. The second gives $\varphi(\bx_Q)\le(2\pi)^{-d/2}e^{d/8}e^{-\|\bx\|^2/4}$ on $Q$, so $Z_h\le(2\pi)^{-d/2}e^{d/8}\int e^{-\|\bx\|^2/4}\,d\bx=2^{d/2}e^{d/8}$. Hence $I_h\le H_h\le d\log(1/h)+C$ with $C=\frac d2\log(4\pi)+\mE_{\mu_0}\|\bx\|^2+\frac{3d}8$.

Inserting these bounds in \eqref{eq:Dentropy}, for $\varepsilon\le1$,
\[\varepsilon V^\star_\varepsilon\le\varepsilon D(\gamma_h\|\mu_0\otimes q)\le\tfrac12(W_2+2\sqrt d\,h)^2+\varepsilon\big(d\log(1/h)+C-\mathcal H(\mu_1)\big)+\tfrac{\varepsilon d}2\log(2\pi\varepsilon).\]
Taking $h=\varepsilon$, every term except $\frac12(W_2+2\sqrt d\,\varepsilon)^2$ tends to $0$, so $\limsup\varepsilon V^\star_\varepsilon\le\frac12W_2^2$. (One can also check that $W_\infty(\gamma_h,\gamma^\circ)\le\sqrt{2d}\,h$, so $\gamma_h\to\gamma^\circ$ weakly, but the argument only uses the cost and entropy bounds.)

\emph{(b), lifted mixtures.} Let $\gamma^{ij}_\varepsilon$ be the endpoint law of $\mQ^{ij}$ and $\bB_{ij}(\varepsilon)$ its conditional covariance. By Lemma~\ref{lem:Bk}, $\mathcal H(\gamma^{ij}_\varepsilon)=\mathcal H(\Nor^0_i)+\frac12\log\det(2\pi e\,\bB_{ij}(\varepsilon))$, so by \eqref{eq:Dentropy}
\[\varepsilon c_{ij}=\tfrac12\mE_{\gamma^{ij}_\varepsilon}\|\by-\bx\|^2-\tfrac\varepsilon2\log\det\!\big(e\,\bB_{ij}(\varepsilon)/\varepsilon\big).\]
As $\varepsilon\to0$, the cross-covariance \eqref{eq:gausscross} tends to $\bS^0_i\bA_{ij}$, so $\mE_{\gamma^{ij}_\varepsilon}\|\by-\bx\|^2\to W_{ij}$, and $\bB_{ij}(\varepsilon)/\varepsilon\to\bA_{ij}\succ0$ by Lemma~\ref{lem:Bk}(b). Hence $\varepsilon c_{ij}\to\frac12W_{ij}$. Proposition~\ref{prop:upper} gives $\varepsilon D(\mQ^\pi_\varepsilon\|\bP^{\mu_0}_\varepsilon)\le\sum\pi_{ij}\varepsilon c_{ij}$, and \eqref{eq:Dentropy} gives $\varepsilon D(\mQ^\pi_\varepsilon\|\bP^{\mu_0}_\varepsilon)\ge\frac12\sum\pi_{ij}\mE_{\gamma^{ij}_\varepsilon}\|\by-\bx\|^2-\varepsilon\mathcal H(\mu_1)+\frac{\varepsilon d}2\log(2\pi\varepsilon)$. Both bounds are affine in $\pi$, and their coefficients converge, so both converge to $\frac12C(\pi)$ uniformly in $\pi$.

\emph{(b), projections.} For $\varepsilon\in[0,1]$ and $\pi\in\Pi(\alpha,\beta)$, let $F(\varepsilon,\pi)=\frac12\int_0^1\!\int p^\pi_t\|\bu^\pi\|^2\,d\bx\,dt$, computed with the parameters of Section~\ref{sec:upper} at noise level $\varepsilon$. By Proposition~\ref{prop:upper}, $F(\varepsilon,\pi)=\varepsilon D(\mM^\pi_\varepsilon\|\bP^{\mu_0}_\varepsilon)$ for $\varepsilon>0$, and $F(0,\pi)=A(\pi)$. We show that $F$ is continuous on the compact set $[0,1]\times\Pi(\alpha,\beta)$, which gives uniform convergence. The component covariances $\bSigma^{ij}_t(\varepsilon)$ are continuous in $(\varepsilon,t)$ and positive definite on $[0,1]^2$: for $\varepsilon>0$ they are the marginal covariances of a Gaussian SB, and for $\varepsilon=0$ they equal $((1-t)\bI+t\bA_{ij})\bS^0_i((1-t)\bI+t\bA_{ij})$. Their eigenvalues therefore lie in a fixed interval $[\lambda_-,\lambda_+]\subset(0,\infty)$. The Lyapunov equation defining $\bF^{ij}_t$ then has a unique solution, continuous in $(\varepsilon,t)$, so $\bu^{ij}$ is affine in $\bx$ with bounded continuous coefficients. Writing $N_c$ for the $c$-th component density, the integrand $\|\sum_c\pi_cN_c\bu^c\|^2/\sum_c\pi_cN_c$ is continuous in $(\varepsilon,\pi)$, since $\sum_c\pi_c=1$ and $N_c>0$. By Jensen's inequality it is bounded by $\max_cN_c\|\bu^c\|^2\le C(1+\|\bx\|^2)e^{-\|\bx\|^2/(4\lambda_+)}$ for a constant $C$, uniformly in $(\varepsilon,\pi,t)$. Dominated convergence gives the continuity of $F$.

\emph{(c).} At $\varepsilon=0$, write $\bM_t=(1-t)\bI+t\bA_{ij}$, so that $\bSigma^{ij}_t=\bM_t\bS^0_i\bM_t$. The matrix $(\bA_{ij}-\bI)\bM_t^{-1}$ is symmetric, because both factors are functions of $\bA_{ij}$, and it solves the Lyapunov equation: $(\bA_{ij}-\bI)\bM_t^{-1}\bSigma^{ij}_t+\bSigma^{ij}_t\bM_t^{-1}(\bA_{ij}-\bI)=(\bA_{ij}-\bI)\bS^0_i\bM_t+\bM_t\bS^0_i(\bA_{ij}-\bI)=\dot\bSigma^{ij}_t$. Hence $\bF^{ij}_t=(\bA_{ij}-\bI)\bM_t^{-1}$, and $\bu^{ij}$ is the velocity of the displacement interpolation $((1-t)\mathrm{id}+tT_{ij})_\#\Nor^0_i$; in particular $\bu^{ij}(\bx,0)=T_{ij}(\bx)-\bx$. By Jensen's inequality, $p^\pi_t\|\bu^\pi\|^2\le\sum_c\pi_cN_c\|\bu^c\|^2$. At $\varepsilon=0$, the $c=(i,j)$ term integrates to the action $\frac12W_{ij}$ of the displacement interpolation, so $A(\pi)\le\frac12C(\pi)$. The map $(\mathbf v,b)\mapsto\|\mathbf v\|^2/b$ is jointly convex on $\bR^d\times(0,\infty)$, and $\sum_c\pi_cN_c\bu^c$ and $\sum_c\pi_cN_c$ are linear in $\pi$, so $A$ is convex. For the lower bound, note that at $\varepsilon=0$, $\bu^\pi$ is locally Lipschitz in $\bx$, continuous in $t$, and of linear growth, being a convex combination of affine fields with bounded coefficients. The equation $\dot X_t=\bu^\pi(X_t,t)$ therefore has a unique global flow. Each component solves the continuity equation with its own velocity, so by linearity $p^\pi_t$ solves $\partial_tp+\nabla\cdot(p\,\bu^\pi)=0$. Uniqueness for locally Lipschitz fields \citep[Section~8.1]{ambrosio2008gradient} gives $p^\pi_t=(X_t)_\#\mu_0$. Hence
\begin{equation}\label{eq:flowaction}
A(\pi)=\tfrac12\int_0^1\mE_{\mu_0}\|\dot X_t\|^2\,dt\ \ge\ \tfrac12\mE_{\mu_0}\|X_1-X_0\|^2\ \ge\ \tfrac12W_2^2(\mu_0,\mu_1),
\end{equation}
because $(X_0,X_1)$ under $\mu_0$ is a coupling of $\mu_0$ and $\mu_1$.

\emph{(d).} (iii)$\Rightarrow$(ii): Let $\pi_{i\sigma(i)}=\alpha_i$. The map $T$ is the gradient of a convex quadratic and pushes $\Nor^0_i$ to $\Nor^1_{\sigma(i)}$, so by uniqueness of the Brenier map it equals $T_{i\sigma(i)}$. Hence $\sum_{i,j}\pi_{ij}(\mathrm{id},T_{ij})_\#\Nor^0_i=(\mathrm{id},T)_\#\mu_0$. This coupling is optimal because $T$ is the gradient of a convex function \citep{brenier1991polar}, and its cost is $C(\pi)$. Thus $C(\pi)=W_2^2\le\mathrm{MW}_2^2\le C(\pi)$.
(ii)$\Rightarrow$(i): If $C(\pi)=W_2^2$, part (c) gives $A(\pi)=\frac12W_2^2$.
(i)$\Rightarrow$(iii): Both inequalities in \eqref{eq:flowaction} are equalities. Equality in the first means that for $\mu_0$-a.e.\ $\bx$, $\dot X_t(\bx)$ is constant in $t$, so $X_t(\bx)=\bx+t\,\bu^\pi(\bx,0)$. At $t=0$ the $(i,j)$ component is $\Nor^0_i$ with velocity $T_{ij}-\mathrm{id}$, by (c), so $\bu^\pi(\bx,0)=\bb(\bx)-\bx$ with $\bb=\sum_{i,j}w_{ij}T_{ij}$ and $w_{ij}=\pi_{ij}\Nor^0_i/\mu_0$. We compute the second moment of $p^\pi_t$ in two ways:
\[\textstyle\sum_{i,j}\pi_{ij}\mE_{\Nor^0_i}\|\bx+t(T_{ij}(\bx)-\bx)\|^2=\mE_{\mu_0}\|\bx+t(\bb(\bx)-\bx)\|^2,\qquad t\in[0,1].\]
Both sides are quadratic in $t$. Comparing the coefficients of $t^2$, and using that $\bb-\bx$ is the $w$-average of $T_{ij}-\mathrm{id}$, gives $\sum_{i,j}\pi_{ij}\mE_{\Nor^0_i}\|T_{ij}(\bx)-\bb(\bx)\|^2=0$. Hence $T_{ij}=\bb$ almost everywhere whenever $\pi_{ij}>0$, since $\Nor^0_i$ has a positive density. Any two such maps therefore agree almost everywhere, and hence everywhere, since they are affine. So $T_{ij}=T$ for every $(i,j)$ with $\pi_{ij}>0$, for a single affine map $T$. If $\pi_{ij}>0$ and $\pi_{ij'}>0$ with $j\ne j'$, then $\Nor^1_j=T_\#\Nor^0_i=\Nor^1_{j'}$, contradicting reducedness. If $\pi_{ij}>0$ and $\pi_{i'j}>0$ with $i\ne i'$, then $T_\#\Nor^0_i=\Nor^1_j=T_\#\Nor^0_{i'}$, and $T$ is invertible because its linear part $\bA_{ij}$ is positive definite, so $\Nor^0_i=\Nor^0_{i'}$, again contradicting reducedness. Since $\pi$ has positive marginals, its support is the graph of a bijection $\sigma$ with $\alpha_i=\pi_{i\sigma(i)}=\beta_{\sigma(i)}$, and the linear part of $T$ is the symmetric positive definite matrix $\bA_{i\sigma(i)}$. This is (R).

\emph{Consequences.} Since $\mu_0\ne\mu_1$, $W_2>0$. By (a) and (b), uniformly in $\pi$,
\[\frac{D(\mM^\pi_\varepsilon\|\bP^{\mu_0}_\varepsilon)-V^\star_\varepsilon}{V^\star_\varepsilon}=\frac{F(\varepsilon,\pi)-\varepsilon V^\star_\varepsilon}{\varepsilon V^\star_\varepsilon}\longrightarrow\frac{2A(\pi)}{W_2^2}-1\ \ge\ \delta_M,\]
and the same argument applies to $\mQ^\pi$ with $C(\pi)/W_2^2-1\ge\delta_Q$. The function $A$ is continuous on the compact set $\Pi(\alpha,\beta)$, so its minimum is attained. That minimum exceeds $\frac12W_2^2$ when (R) fails, by (d), and is at most $\frac12\mathrm{MW}_2^2$, by (c). If $\pi_\varepsilon\to\pi$, joint continuity of $F$ gives the stated limit. \qed

\subsection{Proof of Theorem~\ref{thm:separation}}\label{app:separation}

\begin{lemma}\label{lem:cycles}
Let $(a_{ik})_{i\ne k}$ be real numbers. There exist $\ell_1,\dots,\ell_K$ with $\ell_i-\ell_k>a_{ik}$ for all $i\ne k$ if and only if $\sum_{a=1}^ra_{i_ai_{a+1}}<0$ for every cycle $(i_1,\dots,i_r)$ of $r\ge2$ distinct indices, with $i_{r+1}=i_1$.
\end{lemma}

\begin{proof}
Summing the inequalities along a cycle gives necessity. Conversely, there are finitely many cycles, so some $\theta>0$ satisfies $\sum_a(a_{i_ai_{a+1}}+\theta)\le0$ on every cycle. Every closed walk splits into cycles, so on the complete directed graph with weight $a_{ik}+\theta$ on the edge $i\to k$ no closed walk has positive weight. Let $L_k$ be the largest weight of a path ending at $k$, the empty path included. It is finite, and $L_k\ge L_i+a_{ik}+\theta$. Then $\ell=-L$ works. \end{proof}

Write $\mathbf a_k=s\bm^0_k+\bn^0_k$ and $\bb_k=s\bm^1_k+\bn^1_k$ for the component means, and set
\[\Delta_{ik}=(\bm^0_i-\bm^0_k)^\top\bm^1_k+\frac1{2\varepsilon}(\bm^0_i-\bm^0_k)^\top\bB_k(\bm^0_i-\bm^0_k),\qquad i\ne k.\]
Along a cycle, $\sum_a(\bm^0_{i_a}-\bm^0_{i_{a+1}})^\top\bm^1_{i_{a+1}}=-\frac12\sum_a(\|\bm^0_{i_a}-\bm^1_{i_{a+1}}\|^2-\|\bm^0_{i_a}-\bm^1_{i_a}\|^2)$, so (S$_\varepsilon$) says exactly that $\sum_a\Delta_{i_ai_{a+1}}<0$ on every cycle. Lemma~\ref{lem:cycles} gives $\ell$ with $\vartheta=\min_{i\ne k}(\ell_i-\ell_k-\Delta_{ik})>0$.

By Lemma~\ref{lem:Bk}(c), the $k$-th component SB has the potential $\rho_k(\by)=\exp(\bfeta_k^\top\by-\frac12\by^\top\bLambda_k\by)$ with $\bLambda_k=\bB_k^{-1}-\bI/\varepsilon$ and $\bfeta_k=\bB_k^{-1}\bb_k-\mathbf a_k/\varepsilon$. Hence $c_{kk}=\mE_{\Nor^1_k}\log\rho_k-\mE_{\Nor^0_k}\log\rho_{k,0}$, since $\log\rho_k(\by)-\log\rho_{k,0}(\bx)$ is the log-density of the coupling with respect to $\Nor^0_k\otimes q$. Gaussian integration gives
\begin{align*}
\log\rho_{k,0}(\bx)&=-\frac{\|\bx\|^2}{2\varepsilon}+\tfrac12\log\det(\bB_k/\varepsilon)+\tfrac12\bb_k^\top\bB_k^{-1}\bb_k+g_k(\bx),\\
g_k(\bx)&=\frac{(\bx-\mathbf a_k)^\top\bB_k(\bx-\mathbf a_k)}{2\varepsilon^2}+\frac{(\bx-\mathbf a_k)^\top\bb_k}{\varepsilon}.
\end{align*}
Let $\log\lambda_k=s^2\ell_k/\varepsilon-\frac12\bb_k^\top\bB_k^{-1}\bb_k-\frac12\log\det(\bB_k/\varepsilon)$ and $\rho_s=\sum_k\lambda_k\rho_k$. This potential has the form \eqref{eq:mixpot}, with $\bI+\varepsilon\bLambda_k=\varepsilon\bB_k^{-1}\succ0$, and $\log\rho_s$ and $\log\rho_{s,0}$ lie between quadratic functions, so the integrability conditions of Theorem~\ref{thm:certificate} hold. Because $\log\sum_k\lambda_k\rho_k\ge\log\lambda_i+\log\rho_i$, and because the weights of the two marginals coincide, so that the terms $\log\lambda_i$ cancel,
\[J(\rho_s)\ \ge\ \sum_i\alpha_ic_{ii}-\sum_i\alpha_i\,\mE_{\Nor^0_i}\log\Big(1+\sum_{k\ne i}r_{ki}\Big),\qquad r_{ki}=\frac{\lambda_k\rho_{k,0}}{\lambda_i\rho_{i,0}}.\]
Together with Proposition~\ref{prop:upper} and $V^\star_s\ge J(\rho_s)$, this reduces \eqref{eq:sepbound} to showing that each expectation on the right is at most $Ce^{-cs^2}$. By construction $\log r_{ki}=s^2(\ell_k-\ell_i)/\varepsilon+g_k-g_i$. To expand $g_k(\mathbf a_i+\bz)$ and $g_i(\mathbf a_i+\bz)$ in $s$, write $\mathbf d=\bm^0_i-\bm^0_k$ and $\mathbf e=\bn^0_i-\bn^0_k+\bz$, so that $\mathbf a_i+\bz-\mathbf a_k=s\mathbf d+\mathbf e$. Then $g_k(\mathbf a_i+\bz)-g_i(\mathbf a_i+\bz)=s^2\Delta_{ik}/\varepsilon+R_{ik}(\bz)$, where
\[R_{ik}(\bz)=\frac{2s\,\mathbf d^\top\bB_k\mathbf e+\mathbf e^\top\bB_k\mathbf e-\bz^\top\bB_i\bz}{2\varepsilon^2}+\frac{s\,\mathbf d^\top\bn^1_k+s\,\mathbf e^\top\bm^1_k+\mathbf e^\top\bn^1_k-s\,\bz^\top\bm^1_i-\bz^\top\bn^1_i}{\varepsilon}.\]
Every term is $O(s\|\bz\|)$, $O(s)$, $O(\|\bz\|^2)$, $O(\|\bz\|)$ or $O(1)$, so $|R_{ik}(\bz)|\le C_1(1+s+s\|\bz\|+\|\bz\|^2)$, where $C_1$ does not depend on $s$ or $\bz$. Hence
\[\log r_{ki}(\mathbf a_i+\bz)\le-\vartheta s^2/\varepsilon+C_1(1+s+s\|\bz\|+\|\bz\|^2).\]
Choose $\delta>0$ with $C_1(\delta+\delta^2)\le\vartheta/(4\varepsilon)$, and $s_0\ge1$ with $C_1(1+s)\le\vartheta s^2/(4\varepsilon)$ for $s\ge s_0$. On the event $\{\|\bz\|\le\delta s\}$ we then have $\log r_{ki}\le-\vartheta s^2/(2\varepsilon)$, so $\log(1+\sum_kr_{ki})\le Ke^{-\vartheta s^2/(2\varepsilon)}$. On the complementary event, $\log(1+\sum_kr_{ki})\le\log K+C_2(s^2+\|\bz\|^2)$. Under $\Nor^0_i$, $\bz=\bx-\mathbf a_i\sim\Nor(\mathbf0,\bS^0_i)$, so the complementary event has probability at most $C_3e^{-c_3s^2}$, and the Cauchy--Schwarz inequality bounds the contribution of that event by $C_4s^2e^{-c_3s^2/2}$. \qed

\subsection{Proof of Theorem~\ref{thm:mismatch}}\label{app:mismatch}

Write $\mathbf a_i=s\bm^0_i+\bn^0_i$ and $\bb_j=s\bm^1_j+\bn^1_j$ for the component means, and let $C$ denote constants that do not depend on $s\ge1$ or on $\pi$, and may change from line to line. For a coupling $\gamma$ of $(\mu_0^s,\mu_1^s)$ with a Lebesgue density, $\log\frac{d\gamma}{d(\mu_0\otimes q)}(\bx,\by)=\log\gamma(\by\,|\,\bx)+\frac{\|\by-\bx\|^2}{2\varepsilon}+\frac d2\log(2\pi\varepsilon)$, so
\begin{equation}\label{eq:entropysplit}
D(\gamma\|\mu_0\otimes q)=\frac{\mE_\gamma\|\by-\bx\|^2}{2\varepsilon}-h_\gamma(\by\,|\,\bx)+\frac d2\log(2\pi\varepsilon),
\end{equation}
with $h_\gamma(\by\,|\,\bx)=-\mE_\gamma\log\gamma(\by\,|\,\bx)$ the conditional differential entropy.

\emph{Step 1: entropy bounds.} Conditioning does not increase entropy, and the entropy of a mixture is at most the entropy of the label plus the average entropy of the components, so $h_\gamma(\by\,|\,\bx)\le h(\mu_1^s)\le\log I_1+\max_j\frac12\log\det(2\pi e\bS^1_j)\le C$. A coupling without a density has infinite divergence. Hence $V^\star_s\ge W_2^2(\mu_0^s,\mu_1^s)/(2\varepsilon)-C$. For the lifted coupling $\gamma^\pi$, let $L=(I,J)$ be the label. Then $h(\by\,|\,\bx,L)\le h(\by\,|\,\bx)\le h(\by\,|\,\bx,L)+H(L)$, and $H(L)\le\log(I_0I_1)$. Given $L=(i,j)$, the pair $(\bx,\by)$ has the Gaussian law $\gamma^{ij}$, whose covariance does not depend on $s$, so $h(\by\,|\,\bx,L)=\sum\pi_{ij}h_{ij}$ with $|h_{ij}|\le C$. Since $D(\mQ^\pi\|\bP^{\mu_0})=D(\gamma^\pi\|\mu_0\otimes q)$ (Proposition~\ref{prop:upper}),
\begin{equation}\label{eq:liftedcost}
D(\mQ^\pi\|\bP^{\mu_0})=\frac{1}{2\varepsilon}\sum_{i,j}\pi_{ij}\Big(\|\bb_j-\mathbf a_i\|^2+\mathrm{tr}(\bS^0_i+\bS^1_j-\bC^{ij}-\bC^{ij\top})\Big)+O(1)=\frac{s^2M(\pi)+s\mathcal L(\pi)}{2\varepsilon}+O(1),
\end{equation}
uniformly in $\pi$.

\emph{Step 2: continuity of the cut gain.} Let $\nu=\Nor(\mathbf0,\bS)$ and let $\lambda,\lambda'$ be laws on a fixed finite set $\{\bv_1,\dots,\bv_m\}$, with total variation distance $\delta\in(0,1]$. Take an optimal coupling $(\bxi,\bv)$ for $\lambda$, which exists by tightness and uniform integrability, and, drawing $\bv'$ given $\bv$ alone, couple $\bv$ with $\bv'\sim\lambda'$ so that $P(\bv\ne\bv')=\delta$; then $(\bxi,\bv')$ is a coupling of $\nu$ and $\lambda'$. Then $\mathrm{mc}(\nu,\lambda')\ge\mE\bxi^\top\bv-2\max_k\|\bv_k\|\sup_{P(A)\le\delta}\mE\|\bxi\|\mathbf 1_A$, and the Gaussian tail gives $\sup_{P(A)\le\delta}\mE\|\bxi\|\mathbf 1_A\le C\delta(1+\log^{1/2}(4/\delta))$. By symmetry, $|\mathrm{mc}(\nu,\lambda)-\mathrm{mc}(\nu,\lambda')|\le\omega(\delta):=C_0\delta(1+\log^{1/2}(4/\delta))$, and we extend $\omega$ to $(0,2]$ by the same formula. The derivative of $\omega$ is $C_0(1+\sqrt{l}-1/(2\sqrt{l}))$ with $l=\log(4/\delta)\ge\log2$, which is positive, so $\omega$ is increasing on $(0,2]$; moreover $\omega(c\delta)\le c\,\omega(\delta)$ for $c\ge1$ and $c\delta\le2$. For $\pi,\pi'\in\Pi(\alpha,\beta)$, the conditional laws $(\pi_{ij}/\alpha_i)_j$ and $(\pi'_{ij}/\alpha_i)_j$ are at total variation distance at most $\min\{1,\|\pi-\pi'\|_1/(2\min_i\alpha_i)\}$, and similarly for the columns. Since $\omega(1)\le C\omega(\delta)$ for $\delta\ge2\min_i\alpha_i$, $\mathcal G$, and $\mathcal L$, which is linear, have modulus of continuity at most $C\omega$ with respect to $\|\pi-\pi'\|_1$, and in particular they are continuous on $\Pi(\alpha,\beta)$.

\emph{Step 3: minimization over $\pi$.} Let $F$ be a function on $\Pi(\alpha,\beta)$ with modulus of continuity $C\omega$. We claim that
\begin{equation}\label{eq:minpi}
\min_{\pi\in\Pi(\alpha,\beta)}\big(s^2(M(\pi)-M_\star)+sF(\pi)\big)=s\min_{\Pi_\bm}F+O(1).
\end{equation}
The upper bound is attained on $\Pi_\bm$. For the lower bound, $M$ is linear on the polytope $\Pi(\alpha,\beta)$, so by the error bound for linear programs there is $a>0$ with $M(\pi)-M_\star\ge a\,\delta(\pi)$, where $\delta(\pi)$ is the $\ell^1$ distance from $\pi$ to the face $\Pi_\bm$. With $\pi'\in\Pi_\bm$ nearest to $\pi$,
\[
s^2(M(\pi)-M_\star)+sF(\pi)-sF(\pi')\ge s\,\delta\big(sa-C(1+\log^{1/2}(4/\delta))\big).
\]
The right side is at least $-sC\delta(1+\log^{1/2}(4/\delta))$, which is at least $-C'$ for $s\le 2C/a$. For larger $s$ it is negative only if $\log^{1/2}(4/\delta)>sa/C-1\ge sa/(2C)$, that is, only if $\delta<4e^{-(sa/(2C))^2}$, and then it is at least $-C's^2e^{-(sa/(2C))^2}\ge-C''$. This proves \eqref{eq:minpi}. Applied with $F=\mathcal L$ to \eqref{eq:liftedcost}, it gives the second estimate in (b).

\emph{Step 4: lower bound on $W_2^2$.} Let $(\bx,\by)$ have any coupling of $\mu_0^s$ and $\mu_1^s$ as law. Enlarge the probability space by a label $I$ with $P(I=i\,|\,\bx,\by)=\alpha_i\Nor(\bx;\mathbf a_i,\bS^0_i)/\mu_0^s(\bx)$, and a label $J$ with $P(J=j\,|\,\bx,\by,I)=\beta_j\Nor(\by;\bb_j,\bS^1_j)/\mu_1^s(\by)$. By Bayes' formula, $\bxi=\bx-\mathbf a_I$ has law $\Nor(\mathbf0,\bS^0_i)$ given $I=i$, and $\bzeta=\by-\bb_J$ has law $\Nor(\mathbf0,\bS^1_j)$ given $J=j$. The law $\pi$ of $(I,J)$ lies in $\Pi(\alpha,\beta)$. Since $\mE[\mathbf a_I^\top\bxi]=\mE[\bb_J^\top\bzeta]=0$,
\[
\mE\|\by-\bx\|^2=\mE\|\bb_J-\mathbf a_I\|^2-2\mE[\bb_J^\top\bxi]-2\mE[\mathbf a_I^\top\bzeta]+\mE\|\bzeta-\bxi\|^2.
\]
The first term equals $s^2M(\pi)+s\mathcal L(\pi)+\sum\pi_{ij}\|\bn^1_j-\bn^0_i\|^2$, and the last is nonnegative. Given $I=i$, $\bxi\sim\Nor(\mathbf0,\bS^0_i)$ and $\bm^1_J$ has law $\sum_j(\pi_{ij}/\alpha_i)\delta_{\bm^1_j}$, so
\[
\mE[(\bm^1_J)^\top\bxi]\le\sum_i\alpha_i\,\mathrm{mc}\Big(\Nor(\mathbf0,\bS^0_i),\sum_j\frac{\pi_{ij}}{\alpha_i}\delta_{\bm^1_j}\Big),
\]
while $|\mE[(\bn^1_J)^\top\bxi]|\le C$. The same holds for $\bzeta$. Therefore $\mE\|\by-\bx\|^2\ge s^2M(\pi)+s(\mathcal L(\pi)-2\mathcal G(\pi))-C$, and by \eqref{eq:minpi} with $F=\mathcal L-2\mathcal G$,
\[
W_2^2(\mu_0^s,\mu_1^s)\ge s^2M_\star+s\min_{\Pi_\bm}(\mathcal L-2\mathcal G)-C.
\]
With Step 1, this is the lower half of the first estimate in (b).

\emph{Step 5: a coupling that cuts.} Let $\tilde\pi$ minimize $\mathcal L-2\mathcal G$ over $\Pi_\bm$; it exists by Step 2. For each $i$, take a coupling of $\bxi^{(i)}\sim\Nor(\mathbf0,\bS^0_i)$ with a label $J^{(i)}$ of law $(\tilde\pi_{ij}/\alpha_i)_j$ that attains $\mathrm{mc}(\Nor(\mathbf0,\bS^0_i),\sum_j(\tilde\pi_{ij}/\alpha_i)\delta_{\bm^1_j})$; the slopes $\bm^1_j$ are distinct, so the label and the atom determine each other. For each $j$, take likewise $(\bzeta^{(j)},I^{(j)})$ attaining the second term of \eqref{eq:cutgain}. Now draw $(I,J)\sim\tilde\pi$ and, given $(I,J)=(i,j)$, draw $\bxi$ from the law of $\bxi^{(i)}$ given $J^{(i)}=j$ and, independently, $\bzeta$ from the law of $\bzeta^{(j)}$ given $I^{(j)}=i$. Set $\bx=\mathbf a_I+\bxi$ and $\by=\bb_J+\bzeta$. Given $I=i$, the pair $(\bxi,J)$ has the law of $(\bxi^{(i)},J^{(i)})$, so $\bx\sim\mu_0^s$, and likewise $\by\sim\mu_1^s$. The expansion of Step 4 now holds with equality in the cut terms: $\mE[(\bm^1_J)^\top\bxi]+\mE[(\bm^0_I)^\top\bzeta]=\mathcal G(\tilde\pi)$. Since $\tilde\pi\in\Pi_\bm$,
\[
\mE\|\by-\bx\|^2=s^2M_\star+s\big(\mathcal L(\tilde\pi)-2\mathcal G(\tilde\pi)\big)+O(1).
\]
For the entropy, $\bx$ is a function of $(I,\bxi)$, $\by=\bb_J+\bzeta$, and $\bzeta$ is conditionally independent of $\bxi$ given $(I,J)$, so $h(\by\,|\,\bx)\ge h(\by\,|\,\bx,I,J)=h(\bzeta\,|\,I,J)$. Given $(I,J)=(i,j)$ with $\tilde\pi_{ij}>0$, $\bzeta$ is $\Nor(\mathbf0,\bS^1_j)$ conditioned on an event of probability $q_{ij}=\tilde\pi_{ij}/\beta_j$. Its density is therefore at most $\Nor(\cdot;\mathbf0,\bS^1_j)/q_{ij}$, and its entropy is at least $\log q_{ij}+\frac12\log\det(2\pi\bS^1_j)\ge-C$; the constant does not depend on $s$, because $\tilde\pi$, and hence each positive $q_{ij}$, does not. The coupling has a density, so \eqref{eq:entropysplit} gives
\[
V^\star_s\le\frac{s^2M_\star}{2\varepsilon}+\frac{s}{2\varepsilon}\min_{\Pi_\bm}(\mathcal L-2\mathcal G)+C,
\]
which completes the proof of (b). Then \eqref{eq:mismatchrate} follows by subtraction. For (c), the sandwich \eqref{eq:sandwich} gives $J(\rho)\le V^\star_s$, so the gap is at least $D(\mQ^\pi\|\bP^{\mu_0})-V^\star_s\ge\inf_{\pi'}D(\mQ^{\pi'}\|\bP^{\mu_0})-V^\star_s$, which is at least $\varkappa s/(2\varepsilon)-2C$ by \eqref{eq:mismatchrate}; the comparison with $\mM^\pi$ is Proposition~\ref{prop:upper}.

\emph{Step 6: part (a).} Let $\pi_1$ minimize $\mathcal L$ over $\Pi_\bm$. Then $\min_{\Pi_\bm}(\mathcal L-2\mathcal G)\le\mathcal L(\pi_1)-2\mathcal G(\pi_1)$, so $\varkappa\ge2\mathcal G(\pi_1)\ge2\min_{\Pi_\bm}\mathcal G$. Each term of $\mathcal G$ is nonnegative, since the independent coupling gives $\mE\bxi^\top\bv=0$. If $\lambda$ is not a point mass, then $\mathrm{mc}(\nu,\lambda)>0$: $\nu$ is absolutely continuous, so by Brenier's theorem \citep{brenier1991polar} the optimal coupling for $W_2^2(\nu,\lambda)$ is unique and is induced by a map, whereas the independent coupling is not induced by a map. Hence $W_2^2(\nu,\lambda)<\mE\|\bxi\|^2+\mE\|\bv\|^2$, which is the claim by the identity for $\mathrm{mc}$. Since the slopes are distinct, $\mathcal G(\pi)=0$ exactly when every row and every column of $\pi$ has a single positive entry. Such a $\pi$ is carried by the graph of a bijection $\sigma$, with $\alpha_i=\pi_{i\sigma(i)}=\beta_{\sigma(i)}$. If no such bijection exists, $\mathcal G$ is positive on the compact set $\Pi_\bm$ and, being continuous, has a positive minimum. \qed

\subsection{Proof of Theorem~\ref{thm:expansion}}\label{app:expansion}

We keep the notation of Appendix~\ref{app:mismatch}: $\mathbf a_i=s\bm^0_i+\bn^0_i$, $\bb_j=s\bm^1_j+\bn^1_j$, $F=\mathcal L-2\mathcal G$, and $C$ is a constant that does not depend on $s\ge1$ or on $\pi$. All entropies are Shannon entropies of the labels.

\emph{Step 1: a decomposition for labelled couplings.} Let $(I,J,\bx,\by)$ be random variables such that $(\bx,\by)$ has a law $\gamma$ with $D(\gamma\|\mu_0^s\otimes q)<\infty$ and, with $\bxi=\bx-\mathbf a_I$ and $\bzeta=\by-\bb_J$, $\bxi\sim\Nor(\mathbf0,\bS^0_i)$ given $I=i$ and $\bzeta\sim\Nor(\mathbf0,\bS^1_j)$ given $J=j$, and assume moreover that the law $\pi$ of $(I,J)$ lies in $\Pi(\alpha,\beta)$. The labels of Step~4 of Appendix~\ref{app:mismatch} have these properties for every coupling, and so do the labels of the construction in Step~2 below. (The last assumption is not automatic: it follows from identifiability of Gaussian mixtures, which can fail at an isolated $s$ where two components coincide.) For $\pi_{ij}>0$, let $\tilde\gamma_{ij}$ be the conditional law of $(\bn^0_i+\bxi,\bn^1_j+\bzeta)$ given $(I,J)=(i,j)$, and let $\tilde P_{ij}$ be its first marginal. Let $\Gamma=\mE[(\bm^1_J)^\top\bxi]+\mE[(\bm^0_I)^\top\bzeta]$. We claim that
\begin{equation}\label{eq:labelsplit}
D(\gamma\|\mu_0^s\otimes q)+\mathrm I(I,J;\by\,|\,\bx)=\frac{s^2M(\pi)+s\mathcal L(\pi)-2s\Gamma}{2\varepsilon}+\sum_{\pi_{ij}>0}\pi_{ij}\,D(\tilde\gamma_{ij}\|\tilde P_{ij}\otimes q),
\end{equation}
where the conditional mutual information satisfies $0\le\mathrm I(I,J;\by\,|\,\bx)\le H(I,J\,|\,\bx)=H(I\,|\,\bx)+H(J\,|\,I,\bxi)$.

Let $\kappa$ be the law of $(I,J,\bx,\by)$, and let $\kappa'$ be the law of $(I,J,\bx)$ followed by the kernel $q(\bx,d\by)$. By the chain rule, $D(\kappa\|\kappa')=D(\gamma\|\mu_0^s\otimes q)+\mathrm I(I,J;\by\,|\,\bx)$, and also $D(\kappa\|\kappa')=\sum\pi_{ij}D(\gamma_{ij}\|P_{ij}\otimes q)$, where $\gamma_{ij}$ is the conditional law of $(\bx,\by)$ given $(I,J)=(i,j)$ and $P_{ij}$ is its first marginal. The mutual information is at most $H(I,J\,|\,\bx)\le\log(I_0I_1)$, so every term is finite. The translation $(\bx,\by)\mapsto(\bx-s\bm^0_i,\by-s\bm^1_j)$ maps $\gamma_{ij}$ to $\tilde\gamma_{ij}$ and $P_{ij}\otimes q$ to the law with density $\tilde P_{ij}(\tilde\bx)\Nor(\tilde\by;\tilde\bx-s\bdelta_{ij},\varepsilon\bI)$, where $\bdelta_{ij}=\bm^1_j-\bm^0_i$. Relative entropy is invariant under bijections, and all second moments are finite, so
\[
D(\gamma_{ij}\|P_{ij}\otimes q)=D(\tilde\gamma_{ij}\|\tilde P_{ij}\otimes q)+\frac{1}{2\varepsilon}\mE\big[s^2\|\bdelta_{ij}\|^2+2s\,\bdelta_{ij}^\top(\bn^1_j-\bn^0_i+\bzeta-\bxi)\,\big|\,(I,J)=(i,j)\big].
\]
Averaging over $(i,j)$ gives $s^2M(\pi)+s\mathcal L(\pi)+2s\,\mE[(\bm^1_J-\bm^0_I)^\top(\bzeta-\bxi)]$ inside the bracket. The last expectation is $-\Gamma$, because $\mE[\bzeta\,|\,J]=\mE[\bxi\,|\,I]=\mathbf0$. This proves \eqref{eq:labelsplit}. Finally, $(I,\bx)$ and $(I,\bxi)$ determine each other, so $H(J\,|\,I,\bx)=H(J\,|\,I,\bxi)$.

\emph{Step 2: part (a).} Fix $\pi\in\Pi_\star$. The value $V_\varepsilon(P^\pi_{ij},Q^\pi_{ij})$ is finite: $Q^\pi_{ij}$ has a bounded density and finite second moments, so the product coupling has finite divergence. It is attained, by tightness and the lower semicontinuity of relative entropy. Draw $(I,J)\sim\pi$; given $(I,J)=(i,j)$, draw $(\tilde\bx,\tilde\by)$ from an optimal coupling for $V_\varepsilon(P^\pi_{ij},Q^\pi_{ij})$, and set $\bx=s\bm^0_i+\tilde\bx$, $\by=s\bm^1_j+\tilde\by$. Given $I=i$, $\bxi=\tilde\bx-\bn^0_i$ has the law $\sum_j(\pi_{ij}/\alpha_i)\Nor(\mathbf0,\bS^0_i)(\,\cdot\,|\,A^\pi_{ij})=\Nor(\mathbf0,\bS^0_i)$, because the cells partition $\bR^d$ up to a null set and have masses $\pi_{ij}/\alpha_i$; likewise for $\bzeta$. So $(\bx,\by)$ is a coupling of $(\mu_0^s,\mu_1^s)$ and Step~1 applies. Given $I=i$, the label $J$ is the cell of $\bxi$, so $(\bxi,\bm^1_J)$ is the optimal coupling for $\mathrm{mc}$, and likewise for $(\bzeta,\bm^0_I)$ given $J$. Hence $\Gamma=\mathcal G(\pi)$, $\tilde\gamma_{ij}$ is optimal, and \eqref{eq:labelsplit} with $\mathrm I\ge0$ gives
\[
D(\gamma^{\rm cut}\|\mu_0^s\otimes q)\le\frac{s^2M(\pi)+sF(\pi)}{2\varepsilon}+\Phi(\pi)=\frac{s^2M_\star+s\,m_\star}{2\varepsilon}+\Phi(\pi).
\]

\emph{Step 3: the infimum of $\Phi$ is attained.} Let $\pi^n\to\pi$ in $\Pi_\star$, which is compact because $F$ is continuous (Step~2 of Appendix~\ref{app:mismatch}). For each $i$, the optimal couplings $\kappa_n$ of $\Nor(\mathbf0,\bS^0_i)$ with $\lambda^n=\sum_j(\pi^n_{ij}/\alpha_i)\delta_{\bm^1_j}$ are tight. Any weak limit $\kappa$ is a coupling of $\Nor(\mathbf0,\bS^0_i)$ and $\lambda=\lim\lambda^n$. By uniform integrability and the continuity of $\mathrm{mc}$, $\int\bxi^\top\bv\,d\kappa=\lim\mathrm{mc}(\Nor(\mathbf0,\bS^0_i),\lambda^n)=\mathrm{mc}(\Nor(\mathbf0,\bS^0_i),\lambda)$. So $\kappa$ is optimal, and it is the unique optimal coupling. Hence, for $\pi_{ij}>0$, $P^{\pi^n}_{ij}\to P^\pi_{ij}$ weakly, and likewise $Q^{\pi^n}_{ij}\to Q^\pi_{ij}$. The functional $V_\varepsilon$ is jointly lower semicontinuous: if $P_n\to P$ and $Q_n\to Q$ weakly and $\gamma_n$ is optimal for $(P_n,Q_n)$, then $(\gamma_n)$ is tight, every limit $\gamma$ couples $P$ and $Q$, $P_n\otimes q\to P\otimes q$ weakly because $q$ is a continuous Gaussian kernel, and relative entropy is jointly lower semicontinuous. Since $V_\varepsilon\ge0$, terms with $\pi_{ij}=0$ can be dropped, and therefore $\liminf\Phi(\pi^n)\ge\Phi(\pi)$. So $\Phi$ is lower semicontinuous on the compact set $\Pi_\star$ and attains its minimum $c_0$. With Step~2, this proves (a).

\emph{Step 4: a lower bound.} Let $\gamma_s$ be a coupling with $D(\gamma_s\|\mu_0^s\otimes q)\le V^\star_s+1/s$, equip it with the labels of Step~4 of Appendix~\ref{app:mismatch}, and let $\pi^s$, $\Gamma_s$, $P^s_{ij}$ and $Q^s_{ij}$ (the second marginal of $\tilde\gamma_{ij}$) be the resulting quantities. By \eqref{eq:labelsplit}, $D(\tilde\gamma_{ij}\|\tilde P_{ij}\otimes q)\ge V_\varepsilon(P^s_{ij},Q^s_{ij})$ and $\Gamma_s\le\mathcal G(\pi^s)$,
\begin{equation}\label{eq:lowerparts}
V^\star_s+\frac1s-\frac{s^2M_\star+s\,m_\star}{2\varepsilon}\ \ge\ T_1+T_2+T_3-H(I\,|\,\bx),
\end{equation}
with
\[
T_1=\frac{s^2(M(\pi^s)-M_\star)+s(F(\pi^s)-m_\star)}{2\varepsilon},\qquad T_2=\frac s\varepsilon\big(\mathcal G(\pi^s)-\Gamma_s\big)-H(J\,|\,I,\bxi),\]\[T_3=\sum_{\pi^s_{ij}>0}\pi^s_{ij}V_\varepsilon(P^s_{ij},Q^s_{ij}).
\]
By (a), the left side of \eqref{eq:lowerparts} is at most $c_0+1/s$. We bound the four terms on the right.

(i) $H(I\,|\,\bx)\le Ce^{-cs^2}$. Indeed, since $\log(1+r)\le\sqrt r$ for $r\ge0$ and the square root is subadditive,
\[
H(I\,|\,\bx)=\sum_i\alpha_i\mE_{\Nor^s_i}\log\Big(1+\sum_{k\ne i}\frac{\alpha_k\Nor^s_k}{\alpha_i\Nor^s_i}\Big)\le\sum_{i\ne k}\sqrt{\alpha_i\alpha_k}\int\sqrt{\Nor^s_i\Nor^s_k}\,d\bx,
\]
where $\Nor^s_i=\Nor(\mathbf a_i,\bS^0_i)$. The Bhattacharyya coefficient of two Gaussians with fixed covariances whose means are at distance at least $cs$ is at most $Ce^{-cs^2}$, and the slopes are distinct.

(ii) $T_1\ge-o(1)$, and if $T_1\le C$ along a sequence $s\to\infty$, then $\pi^s$ approaches $\Pi_\star$. Let $\pi'$ be a point of $\Pi_\bm$ nearest to $\pi^s$, at $\ell^1$ distance $\delta$. Step~3 of Appendix~\ref{app:mismatch}, applied to $F$, shows that $s^2(M(\pi^s)-M_\star)+sF(\pi^s)-sF(\pi')\ge-C's^2e^{-c's^2}$ for large $s$, and that $\delta\to0$ when the left side stays bounded. Since $F(\pi')\ge m_\star$, the first claim follows, and if $T_1\le C$ then $F(\pi')-m_\star\le C/s$. Every limit point of $\pi^s$ therefore lies in $\Pi_\bm$ and minimizes $F$ there.

(iii) $T_2\ge\frac{s}{2\varepsilon}(\mathcal G(\pi^s)-\Gamma_s)-C\varepsilon/s$. Fix $i$, let $\nu=\Nor(\mathbf0,\bS^0_i)$, and let $S$ be the set of $j$ with $w_j=\pi^s_{ij}/\alpha_i>0$. By semi-discrete duality, $\mathrm{mc}(\nu,\sum_jw_j\delta_{\bm^1_j})=\min_\psi\{\int\max_{j\in S}(\bxi^\top\bm^1_j-\psi_j)\,d\nu+\sum_jw_j\psi_j\}$, and the minimum is attained. With an optimal $\psi$, let $g(\bxi,j)=\max_{k\in S}(\bxi^\top\bm^1_k-\psi_k)-(\bxi^\top\bm^1_j-\psi_j)\ge0$. Every coupling of $\nu$ and the label law $w$ satisfies $\mathrm{mc}-\mE[\bxi^\top\bm^1_J]=\mE\,g(\bxi,J)$. By the Gibbs variational principle, $\sum_jp_jag_j-H(p)\ge-\log\sum_{j\in S}e^{-ag_j}$ for every law $p$ on $S$ and $a>0$. Apply this to the conditional law of $J$ given $I=i$ and $\bxi$, with $a=s/(2\varepsilon)$. At a maximizing index $j^*$, $g(\bxi,j^*)=0$, and for $k\ne j^*$, $g(\bxi,k)=|\ell_{j^*k}(\bxi)|$ with $\ell_{jk}(\bxi)=\bxi^\top(\bm^1_j-\bm^1_k)-\psi_j+\psi_k$. With $\log(1+r)\le r$, this gives
\[
\frac{s}{2\varepsilon}\mE[g(\bxi,J)\,|\,I=i]-H(J\,|\,I=i,\bxi)\ge-\sum_{j\ne k}\mE_\nu e^{-s|\ell_{jk}(\bxi)|/(2\varepsilon)}\ge-\frac{C\varepsilon}{s}.
\]
The last step uses that $\ell_{jk}(\bxi)$ is Gaussian with variance $(\bm^1_j-\bm^1_k)^\top\bS^0_i(\bm^1_j-\bm^1_k)>0$, so its density is bounded independently of $\psi$. Multiply by $\alpha_i$, sum over $i$, and use that the target part of $\mathcal G(\pi^s)-\Gamma_s$ is nonnegative.

(iv) $T_3\ge0$.

By (i)--(iv) and \eqref{eq:lowerparts}, $T_1$, $\frac{s}{\varepsilon}(\mathcal G(\pi^s)-\Gamma_s)$ and $T_3$ are bounded above, and $\liminf_s(V^\star_s-\frac{s^2M_\star+s m_\star}{2\varepsilon})\ge\liminf_sT_3$.

\emph{Step 5: identification of the limit and part (b).} Take a sequence $s_n\to\infty$ along which $T_3$ converges to its $\liminf$. Pass to a subsequence with $\pi^{s_n}\to\bar\pi$, so that $\bar\pi\in\Pi_\star$ by (ii). For each $i$, the conditional law $\kappa_n$ of $(\bxi,\bm^1_J)$ given $I=i$ is a coupling of $\Nor(\mathbf0,\bS^0_i)$ and $\lambda^n=\sum_j(\pi^{s_n}_{ij}/\alpha_i)\delta_{\bm^1_j}$. Its deficit $\mathrm{mc}(\Nor(\mathbf0,\bS^0_i),\lambda^n)-\int\bxi^\top\bv\,d\kappa_n$ is at most $C/s_n$ by Step~4, because $\mathcal G(\pi^s)-\Gamma_s$ is the sum of the source deficits and the target deficits, each of which is nonnegative, and $\frac s\varepsilon(\mathcal G(\pi^s)-\Gamma_s)$ is bounded. As in Step~3, every weak limit of $\kappa_n$ is the optimal coupling for $\bar\lambda=\lim\lambda^n$, so for $\bar\pi_{ij}>0$, $P^{s_n}_{ij}\to P^{\bar\pi}_{ij}$ weakly. The same argument on the target side gives $Q^{s_n}_{ij}\to Q^{\bar\pi}_{ij}$. By the lower semicontinuity of Step~3, $\lim T_3\ge\Phi(\bar\pi)\ge c_0$. Hence $\liminf_s(V^\star_s-E_s)\ge0$, and with (a) this proves (b).

\emph{Step 6: part (c).} Let $L=(I,J)\sim\pi$ and, given $L=(i,j)$, $(\bx,\by)\sim\gamma^{ij}$, so that $(\bx,\by)\sim\gamma^\pi$. Writing the densities of $\gamma^\pi$ and $\mu_0^s$ through Bayes' formula,
\[
\log\frac{d\gamma^\pi}{d(\mu_0^s\otimes q)}(\bx,\by)=\log\frac{\pi_L}{\alpha_I}+\log\frac{d\gamma^L}{d(\Nor^s_I\otimes q)}(\bx,\by)-\log P(L\,|\,\bx,\by)+\log P(I\,|\,\bx),
\]
and taking expectations gives the exact identity
\[
D(\gamma^\pi\|\mu_0^s\otimes q)=\sum_{i,j}\pi_{ij}c_{ij}-H_\pi(J\,|\,I)+H(L\,|\,\bx,\by)-H(I\,|\,\bx).
\]
The laws $\gamma^{ij}$ are Gaussians on $\bR^{2d}$ with means $(\mathbf a_i,\bb_j)$, which are at distance at least $cs-C$ from one another because the slopes are distinct. Their covariances do not depend on $s$, and they are nondegenerate, since the conditional covariance $\bB_{ij}$ of $\by$ given $\bx$ is positive definite (Lemma~\ref{lem:Bk}). The argument of (i) therefore gives $0\le H(L\,|\,\bx,\by)\le Ce^{-cs^2}$ and $0\le H(I\,|\,\bx)\le Ce^{-cs^2}$, uniformly in $\pi$. Since $D(\mQ^\pi\|\bP^{\mu_0})=D(\gamma^\pi\|\mu_0^s\otimes q)$, this is the first claim. Moreover $\sum\pi_{ij}c_{ij}-H_\pi(J\,|\,I)=\sum\pi_{ij}c_{ij}+D(\pi\|\alpha\otimes\beta)-H(\beta)$, which gives the second.

For the expansion, the translation argument of Step~1 applied to $\gamma^{ij}$ gives $c_{ij}=c^0_{ij}+\big(s^2\|\bdelta_{ij}\|^2+2s\,\bdelta_{ij}^\top(\bn^1_j-\bn^0_i)\big)/(2\varepsilon)$. Hence $\sum\pi_{ij}c_{ij}-H_\pi(J\,|\,I)=\big(s^2M(\pi)+s\mathcal L(\pi)\big)/(2\varepsilon)+K(\pi)$, where $K(\pi)=\sum\pi_{ij}c^0_{ij}-H_\pi(J\,|\,I)$ is continuous on $\Pi(\alpha,\beta)$. Let $\mathcal L_\star=\min_{\Pi_\bm}\mathcal L$ and $f_s=s^2(M-M_\star)+s(\mathcal L-\mathcal L_\star)$. The set $\Pi_{\mathcal L}$ is a face of the polytope $\Pi(\alpha,\beta)$, being the set of minimizers of a linear function over the face $\Pi_\bm$. At each vertex $v\notin\Pi_{\mathcal L}$, either $M(v)>M_\star$, or $M(v)=M_\star$ and $\mathcal L(v)>\mathcal L_\star$, so there are $c_1,s_1>0$ with $f_s(v)\ge c_1s$ for all such $v$ and $s\ge s_1$. Writing $\pi$ as a convex combination of vertices, and using that $f_s$ vanishes on $\Pi_{\mathcal L}$, gives $f_s(\pi)\ge c_2s\,\mathrm{dist}(\pi,\Pi_{\mathcal L})$. With $\pi''$ a nearest point of $\Pi_{\mathcal L}$ and $\omega_K$ the modulus of continuity of $K$,
\[
\frac{f_s(\pi)}{2\varepsilon}+K(\pi)\ \ge\ \min_{\Pi_{\mathcal L}}K-\sup_{\delta>0}\Big(\omega_K(\delta)-\frac{c_2s\delta}{2\varepsilon}\Big),
\]
and the supremum tends to $0$ as $s\to\infty$. The upper bound is attained on $\Pi_{\mathcal L}$. This gives the expansion of $\inf_\pi D(\mQ^\pi\|\bP^{\mu_0})$. Subtracting (b), and using $\mathcal L_\star-m_\star=\varkappa$, gives the last claim. \qed

\subsection{Proof of Theorem~\ref{thm:markov}}\label{app:markov}

We use the notation of the proofs of Proposition~\ref{prop:upper} (Section~\ref{app:upper} of the supplement) and Theorem~\ref{thm:expansion}. Index the pairs by $k=(i,j)$, write $w_k=\pi_{ij}$ and $\bdelta_k=\bm^1_j-\bm^0_i$, and let $\varphi_k(\cdot,t)=\Nor(\cdot\,;\bmu_k(t),\bSigma_k(t))$ be the time-$t$ marginal of $\mQ^{ij}$. Here $\bmu_k(t)=s\bell_k(t)+\bn_k(t)$, with $\bell_k(t)=(1-t)\bm^0_i+t\bm^1_j$ and $\bn_k(t)=(1-t)\bn^0_i+t\bn^1_j$. The covariance $\bSigma_k(t)$ is that of the Gaussian SB between $\Nor(\mathbf0,\bS^0_i)$ and $\Nor(\mathbf0,\bS^1_j)$; it does not depend on $s$, and it is continuous and positive definite on $[0,1]$. By Section~\ref{sec:upper}, the drift of $\mQ^{ij}$ is $\bu^k(\bx,t)=s\bdelta_k+\bn^1_j-\bn^0_i+\bF^k_t(\bx-\bmu_k(t))$, where $\bF^k_t$ is bounded on $[0,1]$. Below, $c$ and $C$ are positive constants that depend neither on $s\ge1$ nor on $\pi$.

\emph{Part (a).} By Step~1 of the proof of Proposition~\ref{prop:upper} and the entropy formula of Step~3, $c_{ij}=D(\mQ^{ij}\|\bP^{\Nor^0_i})=(2\varepsilon)^{-1}\int_0^1\!\int\varphi_k\|\bu^k\|^2\,d\bx\,dt$. By Step~2, $\bu^\pi(\bx,t)=\mE[\bu^L(\bx_t,t)\,|\,\bx_t=\bx]$. Hence $\sum_kw_k\int\varphi_k\|\bu^k\|^2\,d\bx=\mE\|\bu^L(\bx_t,t)\|^2=\mE\|\bu^\pi(\bx_t,t)\|^2+\mE\,\mathrm{tr}\,\mathrm{Cov}(\bu^L(\bx_t,t)\,|\,\bx_t)$. Integrating in $t$ and using \eqref{eq:upper} gives \eqref{eq:projgap}.

\emph{Part (b).} Both $b$ and $\mathrm{mc}$ are invariant under translations of $\lambda$, so we may assume that $\mE\bv=\mathbf0$. Let $\sigma^2=\mE\|\bv\|^2$, let $\nu_\tau$ be the law of $\by_\tau=\bxi+\tau\bv$, and let $e(\tau)=\mE\,\mathrm{tr}\,\mathrm{Cov}(\bv\,|\,\by_\tau)$. Then $b\ge0$, and $b=0$ only if $e\equiv0$, which forces $\bv$ to be constant. For a smooth test function $f$, $\frac{d}{d\tau}\mE f(\by_\tau)=\mE[\nabla f(\by_\tau)^\top\bv]=\mE[\nabla f(\by_\tau)^\top\mathbf g_\tau(\by_\tau)]$, where $\mathbf g_\tau(\by)=\mE[\bv\,|\,\by_\tau=\by]$. So $\mathbf g_\tau$ is a velocity field for the curve $(\nu_\tau)$, with $\mE\|\mathbf g_\tau(\by_\tau)\|^2=\sigma^2-e(\tau)$. For $0<\delta<T$, the Benamou--Brenier inequality \citep[Theorem~8.3.1]{ambrosio2008gradient} on $[\delta,T]$ gives
\begin{equation}\label{eq:bbineq}
T\sigma^2-\int_0^Te(\tau)\,d\tau\ \ge\ \int_\delta^T\mE\|\mathbf g_\tau(\by_\tau)\|^2\,d\tau\ \ge\ \frac{W_2^2(\nu_\delta,\nu_T)}{T-\delta}.
\end{equation}
We bound the right side from below. Since $\mE\bv=\mathbf0$, $\mE\|\by_\delta\|^2=\mathrm{tr}\,\bS+\delta^2\sigma^2$ and $\mE\|\by_T\|^2=\mathrm{tr}\,\bS+T^2\sigma^2$, where $\nu=\Nor(\mathbf0,\bS)$. Take any coupling of $\by_\delta$ with $\by'\sim\nu_T$. The law of $\by'/T$ is within $W_2$-distance $(\mathrm{tr}\,\bS)^{1/2}/T$ of $\lambda$, so by gluing there is $\bv'\sim\lambda$ on the same space with $\mE\|\by'/T-\bv'\|^2\le\mathrm{tr}\,\bS/T^2$. With $\mathrm{mc}_\delta=\sup\{\mE[\by^\top\bv']:\by\sim\nu_\delta,\ \bv'\sim\lambda\}$, it follows that
\[
\mE[\by_\delta^\top\by']=T\,\mE[\by_\delta^\top\bv']+T\,\mE[\by_\delta^\top(\by'/T-\bv')]\le T\,\mathrm{mc}_\delta+C,
\]
by the Cauchy--Schwarz inequality, with $C=(\mathrm{tr}\,\bS+\delta^2\sigma^2)^{1/2}(\mathrm{tr}\,\bS)^{1/2}$, which depends on $\delta$ but not on $T$.
Hence $W_2^2(\nu_\delta,\nu_T)\ge T^2\sigma^2-2T\,\mathrm{mc}_\delta-C$. Inserting this in \eqref{eq:bbineq} and letting $T\to\infty$ gives
\begin{equation}\label{eq:bmc}
b\le2\,\mathrm{mc}_\delta-\delta\sigma^2.
\end{equation}
To bound $\mathrm{mc}_\delta$, let $\lambda=\sum_kp_k\delta_{\bv_k}$, and let $\psi$ be the constants that define the Laguerre cells of the optimal coupling for $\mathrm{mc}(\nu,\lambda)$ (Section~\ref{sec:constant}). Let $h(\by)=\max_k(\by^\top\bv_k-\psi_k)$. Since $\by^\top\bv_k\le h(\by)+\psi_k$ for every $k$, every coupling of $\nu_\delta$ and $\lambda$ satisfies $\mE[\by^\top\bv']\le\mE h(\by)+\sum_kp_k\psi_k$. For $\delta=0$ the optimal coupling attains equality, because the cell of $\bv_k$ has $\nu$-mass $p_k$. Hence
\[
\mathrm{mc}_\delta-\mathrm{mc}(\nu,\lambda)\le\mE h(\bxi+\delta\bv)-\mE h(\bxi)=\sum_kp_k\big(H(\delta\bv_k)-H(\mathbf0)\big),\qquad H(\bz)=\mE h(\bxi+\bz).
\]
The function $H$ is the convolution of a Lipschitz function with a Gaussian density, so it is smooth, and $\|\nabla^2H(\bz)\|=\|\int\nabla h(\bx)\otimes\nabla\nu(\bx-\bz)\,d\bx\|\le C_\lambda$. Since $\sum_kp_k\bv_k=\mathbf0$, the first-order terms cancel, and $\mathrm{mc}_\delta\le\mathrm{mc}(\nu,\lambda)+C_\lambda\delta^2\sigma^2/2$. With \eqref{eq:bmc}, $b\le2\,\mathrm{mc}(\nu,\lambda)-\delta\sigma^2(1-C_\lambda\delta)$. If $\lambda$ is not a point mass, then $\sigma^2>0$, and $\delta=1/(2C_\lambda)$ gives $b<2\,\mathrm{mc}$.

Summing over components, $0\le\mathcal B\le2\mathcal G$ on $\Pi(\alpha,\beta)$. Both vanish exactly when every row and column of $\pi$ has a single positive entry (Theorem~\ref{thm:mismatch}(a)), and $\mathcal B<2\mathcal G$ otherwise. The function $\mathcal B$ is continuous. Indeed, write $\phi_k$ for the density of $\Nor(\tau\bv_k,\bS)$ and $\bar p=\sum_kp_k\phi_k$. The posterior weights are $r_k=p_k\phi_k/\bar p$, and $\mathrm{tr}\,\mathrm{Cov}(\bv\,|\,\by_\tau)=\frac12\sum_{k,l}r_kr_l\|\bv_k-\bv_l\|^2$. Since $\bar p\ge p_k\phi_k+p_l\phi_l$ and $xy/(x+y)\le\frac12\sqrt{xy}$, the integrand in \eqref{eq:mmse} is at most $\frac14\sum_{k\ne l}\sqrt{p_kp_l}\,\|\bv_k-\bv_l\|^2\int(\phi_k\phi_l)^{1/2}$. The Bhattacharyya coefficient $\int(\phi_k\phi_l)^{1/2}$ equals $\exp(-\tau^2(\bv_k-\bv_l)^\top\bS^{-1}(\bv_k-\bv_l)/8)$, so the integrand is at most $Ce^{-c\tau^2}$ uniformly in the weights; it is also continuous in the weights. Hence $\mathcal L-\mathcal B\ge\mathcal L-2\mathcal G\ge m_\star$ on $\Pi_\bm$, which gives $\varkappa_M\ge0$, and $\mathcal B\ge0$ gives $\varkappa_M\le\varkappa$. Let $\pi_B$ minimize $\mathcal L-\mathcal B$ over $\Pi_\bm$, and suppose $\varkappa>0$. If $\mathcal G(\pi_B)>0$, then $(\mathcal L-\mathcal B)(\pi_B)>(\mathcal L-2\mathcal G)(\pi_B)\ge m_\star$. If $\mathcal G(\pi_B)=0$, then $(\mathcal L-\mathcal B)(\pi_B)=\mathcal L(\pi_B)\ge\min_{\Pi_\bm}\mathcal L=m_\star+\varkappa>m_\star$. Either way $\varkappa_M>0$. Conversely, if $\varkappa=0$ then $\varkappa_M=0$.

\emph{The projection gap.} By the translation argument of the proof of Theorem~\ref{thm:expansion}(c), $\sum_kw_kc_k=(s^2M(\pi)+s\mathcal L(\pi))/(2\varepsilon)+\sum_kw_kc^0_k$. Let $\Gamma_s(\pi)$ be the last term of \eqref{eq:projgap}, without its minus sign. With the posterior weights $r_k(\bx,t)=w_k\varphi_k(\bx,t)/p^\pi_t(\bx)$, $\mathrm{tr}\,\mathrm{Cov}(\bu^L\,|\,\bx_t=\bx)=\frac12\sum_{k,l}r_kr_l\|\bu^k-\bu^l\|^2$, so
\begin{equation}\label{eq:gammapairs}
\Gamma_s(\pi)=\frac{1}{4\varepsilon}\sum_{k\ne l}\int_0^1\!\!\int\frac{w_k\varphi_k\,w_l\varphi_l}{p^\pi_t}\,\|\bu^k-\bu^l\|^2\,d\bx\,dt.
\end{equation}
Since $p^\pi_t\ge w_k\varphi_k+w_l\varphi_l$ and $xy/(x+y)\le\frac12\sqrt{xy}$, and since $\|\bu^k-\bu^l\|^2\le C(s^2+1+\|\bx-\bmu_k\|^2+\|\bx-\bmu_l\|^2)$ while the covariances are bounded above and below,
\begin{equation}\label{eq:pairbound}
\int\frac{w_k\varphi_k\,w_l\varphi_l}{p^\pi_t}\,\|\bu^k-\bu^l\|^2\,d\bx\le C\sqrt{w_kw_l}\,s^2e^{-c\|\bmu_k(t)-\bmu_l(t)\|^2}.
\end{equation}
For $k\ne l$ the affine function $\bell_k-\bell_l$ does not vanish identically, because the slopes are distinct, so there are $t_{kl}\in\bR$ and $c>0$ with $\|\bell_k(t)-\bell_l(t)\|\ge c\min(1,|t-t_{kl}|)$. Since $\|\bmu_k-\bmu_l\|\ge s\|\bell_k-\bell_l\|-C$, integrating \eqref{eq:pairbound} in $t$ gives
\begin{equation}\label{eq:pairint}
\int_0^1\!\!\int\frac{w_k\varphi_k\,w_l\varphi_l}{p^\pi_t}\,\|\bu^k-\bu^l\|^2\,d\bx\,dt\le C\sqrt{w_kw_l}\,s,
\end{equation}
and in particular $\Gamma_s(\pi)\le Cs$ for all $\pi$ and $s\ge1$.

\emph{Limit of the gap.} Let $s_n\to\infty$ and $\pi_n\to\bar\pi\in\Pi_\bm$. We claim that
\begin{equation}\label{eq:gaplimsup}
\limsup_n\Gamma_{s_n}(\pi_n)/s_n\le\mathcal B(\bar\pi)/(2\varepsilon),
\end{equation}
and that, if $\pi_n=\bar\pi$ for all $n$, then $\liminf_n\Gamma_{s_n}(\bar\pi)/s_n\ge\mathcal B(\bar\pi)/(2\varepsilon)$. Split the pairs $k\ne l$ in \eqref{eq:gammapairs} into four classes.
\begin{itemize}
\item If $\bar\pi_k\bar\pi_l=0$, the pair contributes $o(s_n)$ by \eqref{eq:pairint}.
\item If $\bar\pi_k\bar\pi_l>0$ and the pairs share neither the source nor the target, then $\bell_k(t)\ne\bell_l(t)$ for all $t\in[0,1]$. At $t\in\{0,1\}$ this holds because the slopes are distinct. At $t\in(0,1)$, $\bell_k(t)=\bell_l(t)$ would give $\bm^1_j-\bm^1_{j'}=-\frac{1-t}{t}(\bm^0_i-\bm^0_{i'})$. But $\bar\pi\in\Pi_\bm$ is an optimal coupling for the quadratic cost $\|\bm^1_j-\bm^0_i\|^2$, so its support is cyclically monotone; as $k=(i,j)$ and $l=(i',j')$ both lie in that support, $(\bm^0_i-\bm^0_{i'})^\top(\bm^1_j-\bm^1_{j'})\ge0$, whereas the relation above makes this quantity equal to $-\frac{1-t}{t}\|\bm^0_i-\bm^0_{i'}\|^2<0$, since $\bm^0_i\ne\bm^0_{i'}$, a contradiction. Hence $\min_t\|\bell_k-\bell_l\|>0$, and the pair contributes $O(s^2e^{-cs^2})$ by \eqref{eq:pairbound}.
\item The pairs share the source $i$, so $k=(i,j)$ and $l=(i,j')$ with $j\ne j'$.
\item The pairs share the target, which is symmetric to the previous class under time reversal.
\end{itemize}

Fix $i$ and consider the third class. For $t\ge\frac12$, $\|\bell_k-\bell_l\|=t\|\bm^1_j-\bm^1_{j'}\|\ge c$, so the contribution is $O(s^2e^{-cs^2})$. For $t\le\frac12$ we bound $p^\pi_t$ from below by $p_i=\sum_{j''}w_{ij''}\varphi_{ij''}$, and substitute $t=\tau/s$ and $\bx=s\bm^0_i+\bn^0_i+\by$. The contribution of the pair, divided by $s$, becomes $\int_0^{s/2}g_s(\tau)\,d\tau$, where
\[
g_s(\tau)=\int\frac{w_k\varphi_k\,w_l\varphi_l}{p_i}\Big(s\bm^0_i+\bn^0_i+\by,\frac\tau s\Big)\,\frac{\|\bu^k-\bu^l\|^2}{s^2}\,d\by.
\]
In these variables $\varphi_{ij''}$ is the density of $\Nor\big(\tau(\bdelta_{ij''}+(\bn^1_{j''}-\bn^0_i)/s),\bSigma_{ij''}(\tau/s)\big)$, which converges to $\Nor(\tau\bdelta_{ij''},\bS^0_i)$ as $s\to\infty$ with $\tau$ fixed. Also $\|\bu^k-\bu^l\|^2/s^2\to\|\bm^1_j-\bm^1_{j'}\|^2$ locally uniformly in $\by$. For $s$ large, $\|\bmu_k-\bmu_l\|\ge c\tau$, so \eqref{eq:pairbound} gives $g_s(\tau)\le Ce^{-c\tau^2}$. Dominated convergence, in $\by$ and then in $\tau$, gives
\[
\lim_n\int_0^{s_n/2}g_{s_n}(\tau)\,d\tau=\alpha_i\int_0^\infty\!\!\int\frac{\bar p_j\phi_j\,\bar p_{j'}\phi_{j'}}{\sum_{j''}\bar p_{j''}\phi_{j''}}\,\|\bm^1_j-\bm^1_{j'}\|^2\,d\by\,d\tau,\qquad\bar p_j=\frac{\bar\pi_{ij}}{\alpha_i},\ \ \phi_j=\Nor(\tau\bdelta_{ij},\bS^0_i).
\]
The sum of these limits over $j\ne j'$ is
\[
2\alpha_i\,b\Big(\Nor(\mathbf0,\bS^0_i),\sum_j\bar p_j\delta_{\bm^1_j}\Big).
\]
This uses $\mathrm{tr}\,\mathrm{Cov}=\frac12\sum_{j,j'}r_jr_{j'}\|\bv_j-\bv_{j'}\|^2$ under the posterior of the Gaussian channel $\bxi+\tau\bv$, and the translation invariance $\bdelta_{ij}=\bm^1_j-\bm^0_i$. Treating the targets in the same way near $t=1$ and adding the four classes with the factor $1/(4\varepsilon)$ proves \eqref{eq:gaplimsup}. If $\pi_n=\bar\pi$, then in the same variables $p^{\bar\pi}_{\tau/s}(s\bm^0_i+\bn^0_i+\by)$ converges to $\alpha_i\sum_j\bar p_j\phi_j(\by)$ pointwise, because the components of other sources have means at distance at least $cs$. Keeping only the pairs of the third and fourth classes, all of which contribute nonnegatively, and applying Fatou's lemma with the full density $p^{\bar\pi}_t$ in the denominator gives the lower bound.

\emph{Parts (c) and (d).} By Theorem~\ref{thm:mismatch}(b), $V^\star_s=(s^2M_\star+sm_\star)/(2\varepsilon)+O(1)$, and by the above
\begin{equation}\label{eq:markovexp}
D(\mM^\pi\|\bP^{\mu_0})-V^\star_s=\frac{s^2(M(\pi)-M_\star)+s(\mathcal L(\pi)-m_\star)}{2\varepsilon}-\Gamma_s(\pi)+O(1),
\end{equation}
uniformly in $\pi$. For fixed $\pi\in\Pi_\bm$, the two bounds on $\Gamma_s(\pi)/s$ give (c). For (d), let $\pi_B$ minimize $\mathcal L-\mathcal B$ over $\Pi_\bm$, which exists by continuity. By (c), the infimum is at most $\varkappa_Ms/(2\varepsilon)+o(s)$. Conversely, suppose that $\eta>0$, $s_n\to\infty$ and $\pi_n$ satisfy $D(\mM^{\pi_n}\|\bP^{\mu_0})-V^\star_{s_n}\le(\varkappa_M-\eta)s_n/(2\varepsilon)$. Pass to a subsequence with $\pi_n\to\bar\pi$. If $\bar\pi\notin\Pi_\bm$, then $M(\pi_n)-M_\star\ge c>0$ eventually, and since $\Gamma_s\le Cs$, the right side of \eqref{eq:markovexp} is at least $cs_n^2-Cs_n$, a contradiction. If $\bar\pi\in\Pi_\bm$, then dropping $M(\pi_n)-M_\star\ge0$ and using \eqref{eq:gaplimsup} gives $\liminf_n\big(D(\mM^{\pi_n}\|\bP^{\mu_0})-V^\star_{s_n}\big)/s_n\ge(\mathcal L(\bar\pi)-\mathcal B(\bar\pi)-m_\star)/(2\varepsilon)\ge\varkappa_M/(2\varepsilon)$, again a contradiction. \qed

\section*{Statement on AI use}
The author used Claude (Anthropic), an AI assistant, to check the proofs, to run the numerical experiments, to suggest and edit text, and to prepare the manuscript in the journal format. All results, proofs and text were verified by the author, who takes full responsibility for the content.

\clearpage
\begin{center}{\Large\bfseries Supplementary material}\end{center}
\setcounter{section}{0}\setcounter{theorem}{0}\setcounter{lemma}{0}\setcounter{proposition}{0}\setcounter{corollary}{0}\setcounter{remark}{0}\setcounter{assump}{0}\setcounter{table}{0}\setcounter{figure}{0}\setcounter{algorithm}{0}\setcounter{equation}{0}
\renewcommand{\thesection}{S\arabic{section}}
\renewcommand{\thetheorem}{S\arabic{theorem}}
\renewcommand{\theproposition}{S\arabic{proposition}}
\renewcommand{\thecorollary}{S\arabic{corollary}}
\renewcommand{\thelemma}{S\arabic{lemma}}
\renewcommand{\theremark}{S\arabic{remark}}
\renewcommand{\thetable}{S\arabic{table}}
\renewcommand{\thefigure}{S\arabic{figure}}
\renewcommand{\thealgorithm}{S\arabic{algorithm}}
\renewcommand{\theHsection}{S\arabic{section}}
\renewcommand{\theHtheorem}{S\arabic{theorem}}
\renewcommand{\theHproposition}{S\arabic{proposition}}
\renewcommand{\theHcorollary}{S\arabic{corollary}}
\renewcommand{\theHlemma}{S\arabic{lemma}}
\renewcommand{\theHremark}{S\arabic{remark}}
\renewcommand{\theHtable}{S\arabic{table}}
\renewcommand{\theHfigure}{S\arabic{figure}}
\renewcommand{\theHalgorithm}{S\arabic{algorithm}}
\renewcommand{\theHequation}{S\arabic{section}.\arabic{equation}}

This supplement contains results that the main theorems do not need, additional experiments, and the corresponding proofs. References to equations, sections and results without the prefix S are to the main paper. Section~\ref{sec:exact} shows that a positive potential generates a Markov bridge with an exact mixture-of-bridges transition kernel, and that this bridge is the SB between its own marginals. Section~\ref{sec:stability} identifies its divergence from the SB with a semi-dual gap and a drift error. Section~\ref{sec:family} gives an explicit family of non-Gaussian SBs under affine references. Section~\ref{sec:stat} studies potentials fitted on samples: a finite-sample bound, a rate when the number of components grows, and a chi-square limit law. Section~\ref{sec:reduction} shows that the pair-integral representation of the SB drift of \citet{huang2025closedform} reduces to the $h$-transform drift \eqref{eq:reduced}, and derives the variance cost of sampling pairs. Sections~\ref{sec:exactS} and~\ref{sec:sinkhorn} give exact sampling and the computation of the potential from data. Section~\ref{sec:numS} contains additional experiments, and Section~\ref{app:proofsS} the proofs, including those for Section~\ref{sec:certificate} of the main paper.

\section{Bridges generated by a potential}\label{sec:exact}

Recall the path measure $\mQ_R$ and the coupling $\mu_R$ of \eqref{eq:mur}, and let $\nu_R$ be the second marginal of $\mu_R$. The potential $R$ need not be optimal for any given target.

\begin{theorem}[Exact transitions]\label{thm:exact}
Let $R$ and $\mu_0$ be as above. Then:
\begin{enumerate}
\item[(a)] $\mQ_R$ is Markov with transition density $\mQ_R(\bx_t\in d\bz\mid\bx_s=\bx)=q(s,\bx,t,\bz)\,\rho_t(\bz)\,d\bz/\rho_s(\bx)$ for $0\le s<t<1$.
\item[(b)] This kernel is a mixture of reference bridges:
\begin{equation}\label{eq:kernel}
\mQ_R(\bx_t\in d\bz\mid\bx_s=\bx)=\int w_s(d\by\mid\bx)\,\bP^{s,\bx;1,\by}(\bx_t\in d\bz).
\end{equation}
Also, $\bx_1$ given $\bx_s=\bx$ has law $w_s(\cdot\mid\bx)$, for every $s<1$.
\item[(c)] $\mu_R$ is the unique minimizer of the static problem with marginals $(\mu_0,\nu_R)$ whenever $\log\rho_1$ and $\log\rho_0$ are integrable under the respective marginals, where $\rho_1=dR/d\lambda$ and the problem is read relative to $\mu_0(d\bx_0)\,q(0,\bx_0,1,\by)\,\lambda(d\by)$. Hence $\mQ_R$ is the SB between $\mu_0$ and $\nu_R$.
\end{enumerate}
\end{theorem}

The proof is in Section~\ref{app:exact}. Parts (a) and (b) follow from the Chapman--Kolmogorov equation; part (c) holds because $\log(d\mu_R/d(\mu_0\otimes q))$ is a sum of a function of $\bx_0$ and a function of $\by$.

Under the regularity in Section~\ref{sec:background}, the Markov process in Theorem~\ref{thm:exact} is the Doob $h$-transform of $\bP$ with $h=\rho_t$ \citep{Pavon1989,DaiPra1991,jamison1975markov}, with the drift \eqref{eq:reduced}.
Part (b) also gives an exact sampler: draw $\by\sim w_s(\cdot\mid\bx)$ and fill in the reference bridge, with no time discretization (Section~\ref{sec:exactS}). Section~\ref{sec:reduction} shows that the pair-integral representation of the SB drift in \citet{huang2025closedform} equals \eqref{eq:reduced}.

\section{Error accounting for approximate potentials}\label{sec:stability}

Recall the semi-dual functional $J$ of \eqref{eq:semidual}.

\begin{theorem}[Exact error accounting]\label{thm:stability}
Let $\mQ^\star=\mQ_{R^\star}$ be the SB between $\mu_0$ and $\mu_1$ with potential $\rho^\star$. Let $\rho$ be a positive function, with $\log\rho$ and $\log\rho^\star$ integrable under $\mu_1$ and $\log\rho_0$, $\log\rho_0^\star$ integrable under $\mu_0$. Let $\bu^\star$ and $\bu_\rho$ be the drifts \eqref{eq:reduced}. Then
\begin{equation}\label{eq:identity}
D(\mQ^\star\|\mQ_R)=D(\mu^\star\|\mu_R)=J(\rho^\star)-J(\rho).
\end{equation}
If, in addition, the relative entropy formula for diffusions applies on each $[0,\tau]$ with $\tau<1$ \citep{leonard2012girsanov}, then
\begin{equation}\label{eq:drifterror}
J(\rho^\star)-J(\rho)=\frac12\int_0^1\mE_{\mQ^\star}\!\left[\frac{\|\bu^\star(\bx_t,t)-\bu_\rho(\bx_t,t)\|^2}{\sigma(t)^2}\right]dt.
\end{equation}
Moreover, the terminal marginal of $\mQ_R$ satisfies $D(\mu_1\|\nu_R)\le J(\rho^\star)-J(\rho)$.
\end{theorem}

The proof is in Section~\ref{app:stability}. Both path measures are mixtures of the same bridges, so their divergence reduces to that of the endpoint couplings, and the log-ratio of the couplings is separable.

The identity \eqref{eq:identity} holds without further conditions, and it is the only part of the theorem used in Section~\ref{sec:certificate}. The drift-error form \eqref{eq:drifterror} requires the entropy formula. Proposition~\ref{prop:drifterror} verifies it for Gaussian-mixture marginals, both for the optimal potential and for every mixture potential \eqref{eq:mixpot}.

Theorem~\ref{thm:stability} gives three practical statements. An approximate potential, such as a Sinkhorn iterate stopped early (Section~\ref{sec:sinkhorn}), yields a drift that is the exact SB between $\mu_0$ and a perturbed target $\nu_R$, by Theorem~\ref{thm:exact}(c). Next, the concave objective $J$ can be monitored for the drift quality that it certifies, up to the unknown constant $J(\rho^\star)$, which is the optimal value; Section~\ref{sec:certificate} bounds this constant from above. Finally, the two sides of \eqref{eq:drifterror} show exactly how time is weighted in the drift error that the semi-dual controls: the weight is $\sigma(t)^{-2}$, under the law of the optimal process. The identity at the level of plans and paths is established for Wiener references and a Gaussian-mixture parameterization by \citet{korotin2024light}; we state it for any reference and any positive potential, and combine it with the entropy formula. \citet{pooladian2024plugin} use a related bound in their rate analysis.

\paragraph{Relation to prior work.} \citet{korotin2024light} parameterize the adjusted potential under a Wiener reference by a Gaussian mixture, show that the loss equals the plan-level divergence up to a constant, and note that the path-level divergence equals the plan-level one. They also sample endpoints exactly and fill in Brownian bridges. Theorems~\ref{thm:exact} and~\ref{thm:stability} extend these facts to general references and arbitrary positive potentials, and add the restart property and the identity with the drift error.

\section{An explicit non-Gaussian family}\label{sec:family}

We now specialize to affine references with scalar coefficient,
\begin{equation}\label{eq:affine}
d\bx_t=\{c(t)\bx_t+\alpha(t)\}\,dt+\sigma(t)\,d\bw_t.
\end{equation}
For $s\le t$, the transition density is $q(s,\bx,t,\by)=\Nor(\by;\tau_{s,t}\bx+\bzeta_{s,t},\,v_{s,t}\bI)$, with
\begin{equation}\label{eq:affinecoef}
\tau_{s,t}=e^{\int_s^t c},\qquad \bzeta_{s,t}=\int_s^t\tau_{r,t}\alpha(r)\,dr,\qquad v_{s,t}=\int_s^t\tau_{r,t}^2\sigma(r)^2\,dr.
\end{equation}
These satisfy the composition rules, for $s\le t\le u$,
\begin{equation}\label{eq:compose}
\tau_{s,u}=\tau_{t,u}\tau_{s,t},\qquad\bzeta_{s,u}=\tau_{t,u}\bzeta_{s,t}+\bzeta_{t,u},\qquad v_{s,u}=\tau_{t,u}^2v_{s,t}+v_{t,u}.
\end{equation}
The score is $\bs_\by(t,\bx)=\tau_{t,1}\big(\by-\tau_{t,1}\bx-\bzeta_{t,1}\big)/v_{t,1}$, and the reference bridge from $(s,\bx)$ to $(u,\by)$ at time $t$ is
\begin{equation}\label{eq:bridgegauss}
\Nor\!\left(\gamma_t\!\left[\frac{\tau_{s,t}\bx+\bzeta_{s,t}}{v_{s,t}}+\frac{\tau_{t,u}(\by-\bzeta_{t,u})}{v_{t,u}}\right],\ \gamma_t\bI\right),\qquad
\gamma_t=\left(\frac{1}{v_{s,t}}+\frac{\tau_{t,u}^2}{v_{t,u}}\right)^{-1}.
\end{equation}

Take positive weights $a_k,b_l$, positive definite matrices $\bS_k,\bA_l$, and vectors $\br_k,\bm_l$, and set
\begin{equation}\label{eq:potentials}
\rho_1(\by)=\sum_{k=1}^K a_k\,\Nor(\by;\br_k,\bS_k),\qquad\rhoh_0(\bx)=\sum_{l=1}^L b_l\,\Nor(\bx;\bm_l,\bA_l),
\end{equation}
with $\mu^\star\propto\rhoh_0\,q\,\rho_1$. Define, for each $t\in[0,1]$,
\begin{equation}\label{eq:cdefs}
\bC_k(t)=\bS_k+v_{t,1}\bI,\qquad \hat\bC_l(t)=\tau_{0,t}^2\bA_l+v_{0,t}\bI,\qquad \hat\bm_l(t)=\tau_{0,t}\bm_l+\bzeta_{0,t},
\end{equation}
\begin{equation}\label{eq:cdefs2}
\begin{aligned}
\bGamma_{kl}(t)&=\big(\hat\bC_l(t)^{-1}+\tau_{t,1}^2\bC_k(t)^{-1}\big)^{-1},\\
\bM_{kl}(t)&=\bGamma_{kl}(t)\big(\hat\bC_l(t)^{-1}\hat\bm_l(t)+\tau_{t,1}\bC_k(t)^{-1}(\br_k-\bzeta_{t,1})\big),
\end{aligned}
\end{equation}
with the conventions $v_{t,t}=0$, $\tau_{t,t}=1$, $\bzeta_{t,t}=\mathbf{0}$.

\begin{theorem}[Explicit family]\label{thm:family}
Under \eqref{eq:affine} and \eqref{eq:potentials}, define the mixing weights
\begin{equation}\label{eq:weights}
\pi_{kl}=\frac{1}{Z}\,a_kb_l\,\Nor\!\big(\br_k;\ \tau_{0,1}\bm_l+\bzeta_{0,1},\ \bS_k+\tau_{0,1}^2\bA_l+v_{0,1}\bI\big),\qquad\sum_{k,l}\pi_{kl}=1.
\end{equation}
Then $\mu^\star$ is the static SB solution between its own marginals, and:
\begin{enumerate}
\item[(a)] For every $t\in[0,1]$, the marginal of the SB at time $t$ is the Gaussian mixture
\begin{equation}\label{eq:pt}
p_t(\bx)=\sum_{k,l}\pi_{kl}\,\Nor\big(\bx;\bM_{kl}(t),\bGamma_{kl}(t)\big),
\end{equation}
whose mixing weights $\pi_{kl}$ do not depend on $t$. In particular, $\mu_0=p_0$ and $\mu_1=p_1$ are Gaussian mixtures with explicit parameters.
\item[(b)] The drift correction is
\begin{equation}\label{eq:gmmdrift}
\bu^\star(\bx,t)=\sigma(t)^2\tau_{t,1}\sum_{k=1}^K\omega_k(\bx,t)\,\bC_k(t)^{-1}\big(\br_k-\tau_{t,1}\bx-\bzeta_{t,1}\big),
\end{equation}
where $\omega_k(\bx,t)\propto a_k\,\Nor\big(\br_k;\tau_{t,1}\bx+\bzeta_{t,1},\bC_k(t)\big)$ and $\sum_k\omega_k=1$.
\item[(c)] $\mQ^\star=\sum_{k,l}\pi_{kl}\mQ^{kl}$, where $\mQ^{kl}$ is the Gaussian SB between the laws $\Nor(\bM_{kl}(0),\bGamma_{kl}(0))$ and $\Nor(\bM_{kl}(1),\bGamma_{kl}(1))$, with potentials the $k$-th and $l$-th components of \eqref{eq:potentials}.
\item[(d)] Conditionally on $\bx_s=\bx$, the terminal state is a Gaussian mixture: draw $k\sim\omega(\bx,s)$, then
\begin{equation}\label{eq:terminal}
\bx_1\sim\Nor\Big(\big(\bS_k^{-1}+v_{s,1}^{-1}\bI\big)^{-1}\big(\bS_k^{-1}\br_k+v_{s,1}^{-1}(\tau_{s,1}\bx+\bzeta_{s,1})\big),\ \big(\bS_k^{-1}+v_{s,1}^{-1}\bI\big)^{-1}\Big).
\end{equation}
\end{enumerate}
\end{theorem}

The proof (Section~\ref{app:family}) uses only Gaussian conjugacy and the composition rules \eqref{eq:compose}. The key step is that the scalar factor produced by multiplying the $l$-th component of $\rhoh_t$ with the $k$-th component of $\rho_t$ does not depend on $t$.

\begin{remark}[Which marginals are reachable]\label{rem:reach}
Theorem~\ref{thm:family} runs from potentials to marginals. It does not solve the SB between two arbitrary Gaussian mixtures: the pair $(\mu_0,\mu_1)$ must arise from a common set of $(\pi_{kl},\br_k,\bS_k,\bm_l,\bA_l)$, with component $(k,l)$ of $\mu_0$ matched to component $(k,l)$ of $\mu_1$. For prescribed general mixtures, which are the subject of \citet{ganguly2026lifted}, we do not claim a closed form; Section~\ref{sec:certificate} instead brackets the optimal value.
\end{remark}

\begin{remark}[Gaussian bridges]\label{rem:gaussian}
For $K=L=1$, the family gives a Gaussian SB. Not every Gaussian SB arises with positive definite $\bS_k$. For a Brownian reference with $\sigma=1$ in dimension one, $\mu_0=\Nor(0,1)$ and $\mu_1=\Nor(0,100)$, the known cross-covariance of \citet{bunne2023schrodingerbridgegaussianmeasures} implies that the precision of $\rho_1$ is approximately $-0.895$, which is negative. The formulas remain valid in precision form when $\bI+v_{0,1}\bS_k^{-1}\succ 0$ and the analogous condition holds on the source side, because \eqref{eq:compose} shows that $v_{t,1}\le v_{0,1}$. With this extension, $K=L=1$ covers such cases; the example above satisfies $1-0.895\,v_{0,1}>0$. We expect the argument of Theorem~\ref{thm:family} to carry over to the multivariate Ornstein--Uhlenbeck references of \citet{zhang2025nonequilibrium}, with matrix-valued $\tau_{s,t}$ and $v_{s,t}$, since it uses only Gaussian conjugacy and the composition rules, but we have neither written out nor tested that case.
\end{remark}

\paragraph{Relation to prior work.} Closest to Section~\ref{sec:family} is the benchmark of \citet{gushchin2023building}, which fixes a Gaussian source and a log-sum-exp-of-quadratics potential under a Wiener reference. Each conditional plan is then a Gaussian mixture, but the target is available only by sampling, since it is not in general a Gaussian mixture. We instead take both potentials from the mixture class, which puts both marginals in closed form and allows non-Brownian affine references. \citet{ganguly2026lifted} study prescribed Gaussian-mixture endpoints under a Wiener reference by lifting to labeled paths, and they report that the direct bridge is not in general known to stay in a finite mixture class. Our family does not contradict this: it is a parameterized subclass, generated from the potentials, on which the direct bridge provably does stay in such a class. The Gaussian cases of \citet{bunne2023schrodingerbridgegaussianmeasures} and of \citet{zhang2025nonequilibrium} relate to the family as described in Remark~\ref{rem:gaussian}.

\section{Potentials fitted on samples}\label{sec:stat}

When the marginals are known only through samples, the potential is fitted by maximizing an empirical semi-dual, as in \citet{korotin2024light}. We give a finite-sample bound for this estimator, a consistency rate when the number of components grows with the sample size, and its exact asymptotic law in the well-specified case. Let $X_1,\dots,X_n$ be i.i.d.\ from $\mu_0$ and, independently, $Y_1,\dots,Y_n$ i.i.d.\ from $\mu_1$, and set
\[
J_n(\theta)=\frac1n\sum_{i=1}^n\big\{\log\rho_\theta(Y_i)-\log\rho_{\theta,0}(X_i)\big\},
\]
where $\rho_\theta$ is the mixture potential \eqref{eq:mixpot} with parameters $\theta=(c_k,\bfeta_k,\bLambda_k)_{k\le K}$. For $M\ge1$ and $\gamma\in(0,1]$ let
\[
\Theta_{K,M,\gamma}=\big\{\theta:\ |c_k|\le M,\ \|\bfeta_k\|_\infty\le M,\ \|\bLambda_k\|_{\max}\le M,\ \bI+\varepsilon\bLambda_k\succeq\gamma\bI,\ k\le K\big\},
\]
a convex compact set of dimension $p=K(1+d+d(d+1)/2)$. An estimator $\hat\theta_n$ is a $\tau$-maximizer if $J_n(\hat\theta_n)\ge\sup_{\Theta_{K,M,\gamma}}J_n-\tau$. By Theorem~\ref{thm:stability}, its path-space error is $D(\mQ^\star\|\mQ_{\hat R_n})=V^\star-J(\rho_{\hat\theta_n})$, where $\hat R_n=\rho_{\hat\theta_n}d\by$.

\begin{theorem}[Finite-sample bound]\label{thm:finite}
Let $\mu_0,\mu_1$ be Gaussian mixtures. There is a constant $C$, depending only on $d$, $\varepsilon$, $\gamma$, $\mu_0$ and $\mu_1$, such that for every $\tau$-maximizer and every $n\ge2$,
\begin{equation}\label{eq:finite}
\mE\,D(\mQ^\star\|\mQ_{\hat R_n})\ \le\ \Big(V^\star-\sup_{\Theta_{K,M,\gamma}}J\Big)+\tau+C\kappa\left(\sqrt{\frac{p\log(nM)}{n}}+\frac{p\log(nM)}{n}\right),\qquad \kappa=M^2+\log K.
\end{equation}
\end{theorem}

\begin{corollary}[Growing number of components]\label{cor:sieve}
Let $K_n\asymp n^{d/(d+6)}$, $M_n=C_0K_n^{1/d}\log K_n$ and $\gamma=1$, for a suitable constant $C_0$. Then any $\tau_n$-maximizer over $\Theta_{K_n,M_n,1}$ with $\tau_n\le n^{-1/(d+6)}$ satisfies $\mE\,D(\mQ^\star\|\mQ_{\hat R_n})\le Cn^{-1/(d+6)}(\log n)^{5/2}$.
\end{corollary}

Theorem~\ref{thm:finite} is an excess-risk bound for an M-estimator. The approximation term is controlled by Theorem~\ref{thm:tight}. The estimation term follows from the envelope and Lipschitz bounds of the log-sum-exp functions, Bernstein's inequality for sub-exponential variables, and a union bound over a net of the parameter set. The corollary balances the two terms using the parameter sizes of the construction in the proof of Theorem~\ref{thm:tight}. These rates are slow because they are uniform. In the well-specified case the error is of order $1/n$, with an explicit limit law:

\begin{theorem}[Asymptotic law of the error]\label{thm:asymp}
Suppose $\rho^\star=\rho_{\theta^\star}$ for some $\theta^\star$ in the interior of a parameter set $\Theta\subset\Theta_{K,M,\gamma}$ in which $c_1$ is fixed; $J$ is invariant under $\rho\mapsto a\rho$, and fixing $c_1$ removes this invariance. Let $p$ be the number of free parameters. Assume that the functions $1$ and $\partial_j\log\rho_{\theta^\star}$, $j\le p$, are linearly independent, and that $\hat\theta_n\to\theta^\star$ in probability with $J_n(\hat\theta_n)\ge\sup_\Theta J_n-o_P(n^{-1})$. Let $\bs(\by)=\nabla_\theta\log\rho_{\theta^\star}(\by)$ and, with $(X,Y)\sim\mu^\star$,
\[
\bH=\mE\big[\mathrm{Cov}(\bs(Y)\mid X)\big],\qquad \bB=\mathrm{Cov}\big(\mE[\bs(Y)\mid X]\big),\qquad \bSigma=\bH+2\bB.
\]
Then $\bH$ is positive definite, $\sqrt n(\hat\theta_n-\theta^\star)\Rightarrow\Nor(\mathbf0,\bH^{-1}\bSigma\bH^{-1})$, and
\begin{equation}\label{eq:asymplaw}
n\,D(\mQ^\star\|\mQ_{\hat R_n})\ \Rightarrow\ \sum_{j=1}^p\lambda_j\chi^2_{1,j},\qquad \mE\Big[\sum_j\lambda_j\chi^2_{1,j}\Big]=\frac p2+\mathrm{tr}(\bH^{-1}\bB),
\end{equation}
where the $\chi^2_{1,j}$ are independent and $\lambda_1,\dots,\lambda_p\ge\frac12$ are the eigenvalues of $\frac12\bSigma^{1/2}\bH^{-1}\bSigma^{1/2}$. If instead the data are pairs $(X_i,Y_i)$ drawn i.i.d.\ from $\mu^\star$, the same estimator satisfies \eqref{eq:asymplaw} with $\bSigma=\bH$, so that the limit is $\frac12\chi^2_p$, with mean $p/2$.
\end{theorem}

The proofs are in Section~\ref{app:stat}. Theorem~\ref{thm:asymp} follows from M-estimation theory once the criterion is written as an average over the pairs $(X_i,Y_i)$, which are i.i.d.\ from $\mu_0\otimes\mu_1$. Its content is the identification of the two matrices. At $\theta^\star$, the gradient of $\log\rho_{\theta,0}(\bx)$ is the conditional mean $\mE[\bs(Y)\mid X=\bx]$ under $\mu^\star$, and the Hessian of $J$ reduces to the expected conditional covariance $\bH$. The law of total variance then splits the variance of the score into $\bH$ and the between-sources term $\bB$, which enters twice.

The trace $\mathrm{tr}(\bH^{-1}\bB)$ is the price of observing the two marginals separately rather than as pairs from the optimal coupling. It vanishes as $\varepsilon\to\infty$, where the coupling becomes independent and $\bB\to0$. It grows as $\varepsilon\to0$, where the conditional law of $Y$ given $X$ concentrates and $\bH$ shrinks while $\bB$ does not. In the example of Section~\ref{sec:numstat} it increases the mean error by a factor of about ten at $\varepsilon=0.1$. The well-specified case is not vacuous: by Theorem~\ref{thm:family}, every member of the explicit family has a mixture potential. If the model is misspecified and $J$ has a unique, nondegenerate maximizer $\theta_K^\star$ over $\Theta$, the same argument gives $V^\star-J(\rho_{\hat\theta_n})=(V^\star-J(\rho_{\theta_K^\star}))+O_P(n^{-1})$, with $\bH=-\nabla^2J(\theta_K^\star)$ and $\bSigma$ the covariance of $\nabla_\theta\{\log\rho_\theta(Y)-\log\rho_{\theta,0}(X)\}$ under $\mu_0\otimes\mu_1$.

\citet{korotin2024light} bound the estimation error of this estimator at the rate $n^{-1/2}$ for compactly supported marginals. Theorem~\ref{thm:finite} extends the bound to Gaussian mixtures, which have unbounded support, and Corollary~\ref{cor:sieve} adds a rate for the full nonparametric problem. For plug-in estimators of entropic transport, \citet{mena2019statistical} and \citet{rigollet2025sample} prove parametric rates, and \citet{pooladian2024plugin} give rates for the Sinkhorn bridge. Theorem~\ref{thm:asymp} concerns a different estimator, a parametric potential, for which it identifies the exact $1/n$ constant and the cost of unpaired data.

\section{Reduction to a single potential}\label{sec:reduction}

\citet{huang2025closedform} expresses the SB drift for a general reference as
\begin{equation}\label{eq:pair}
\bu^\star(\bx,t)=\frac{\sigma(t)^2\int \bs_{\bx_1}(t,\bx)\,g_t(\bx,\bx_0,\bx_1)\,\mu^\star(d\bx_0,d\bx_1)}{\int g_t(\bx,\bx_0,\bx_1)\,\mu^\star(d\bx_0,d\bx_1)},
\end{equation}
where $g_t$ is the density of the reference bridge \eqref{eq:bridge}. Approximating $\mu^\star$ by sampled pairs gives a training-free estimator. Because $\mu^\star$ factorizes as $\rhoh_0\,q\,\rho_1$ by \eqref{eq:factor}, the kernel $q(0,\bx_0,1,\bx_1)$ in the denominator of $g_t$ cancels, the integrand separates, and the $\bx_0$ integral appears as a common factor of the numerator and the denominator of \eqref{eq:pair}. Only the target-side potential remains.

\begin{theorem}[Reduction]\label{thm:reduction}
Let $\mu$ have the form \eqref{eq:factor} with target-side measure $R$, and let $t\in(0,1)$ and $\bx$ satisfy $\rhoh_t(\bx)>0$. Then
\begin{align}
\int g_t(\bx,\bx_0,\bx_1)\,\mu(d\bx_0,d\bx_1)&=\rhoh_t(\bx)\,\rho_t(\bx),\label{eq:denom}\\
\int \bs_{\bx_1}(t,\bx)\,g_t(\bx,\bx_0,\bx_1)\,\mu(d\bx_0,d\bx_1)&=\rhoh_t(\bx)\,\nabla\rho_t(\bx).\label{eq:num}
\end{align}
Consequently, the pair-integral expression \eqref{eq:pair} satisfies
\begin{equation}\label{eq:reducedS}
\bu(\bx,t)=\sigma(t)^2\nabla\log\rho_t(\bx)=\sigma(t)^2\int\bs_{\by}(t,\bx)\,w_t(d\by\mid\bx).
\end{equation}
In particular, the drift depends on $\mu_0$ and on $\rhoh_0$ only through $R$. If $R=\sum_{j=1}^n e^{\ell_j}\delta_{\by_j}$, then
\begin{equation}\label{eq:reducedatoms}
\bu(\bx,t)=\sigma(t)^2\sum_{j=1}^n w_j(\bx,t)\,\bs_{\by_j}(t,\bx),\qquad
w_j(\bx,t)=\frac{e^{\ell_j}q(t,\bx,1,\by_j)}{\sum_{i=1}^n e^{\ell_i}q(t,\bx,1,\by_i)}.
\end{equation}
\end{theorem}

The proof (Section~\ref{app:reduction}) is a direct calculation: after the cancellation described above, $g_t\,\mu$ is a product measure in $(\bx_0,\bx_1)$, and the $\bx_0$ factor is $\rhoh_t(\bx)$.

Theorem~\ref{thm:reduction} shows that the double integral in \eqref{eq:pair} is the classical $h$-transform drift written in a redundant form. The factor $\rhoh_t(\bx)$ is common to the numerator and the denominator, so its computation is unnecessary. Equation \eqref{eq:denom} also recovers the familiar relation $p_t=\rhoh_t\rho_t$ for the time marginals.

\begin{remark}[The role of factorization]\label{rem:project}
The cancellation requires the form \eqref{eq:factor}. For a general coupling $\gamma$, the expression \eqref{eq:pair} with $\gamma$ in place of $\mu^\star$ is the drift of the Markovian projection of the bridge mixture $\int\bP^{0,\bx_0;1,\bx_1}\gamma(d\bx_0,d\bx_1)$ \citep{shi2023diffusion}. That process matches the time marginals of the mixture, but it is the SB only if $\gamma$ already factorizes. Observed pairs therefore need not yield the SB through \eqref{eq:pair}.
\end{remark}

\subsection{Variance of sampled pairs}

Suppose that a plan $\mu$ of the form \eqref{eq:factor} is available and that $(\bx_0^{(i)},\bx_1^{(i)})_{i\le N}$ are i.i.d.\ draws from $\mu$. The sampled-pair estimator of \citet{huang2025closedform} is
\begin{equation}\label{eq:sampled}
\hat\bu_N(\bx,t)=\frac{\sigma(t)^2\sum_{i=1}^N\bs_{\bx_1^{(i)}}(t,\bx)\,g_t(\bx,\bx_0^{(i)},\bx_1^{(i)})}{\sum_{i=1}^N g_t(\bx,\bx_0^{(i)},\bx_1^{(i)})}.
\end{equation}
This is a self-normalized importance sampler. Its target is the conditional law $\Pi_{\bx,t}$ of $(\bx_0,\bx_1)$ given $\bx_t=\bx$, and its proposal is $\mu$.

\begin{proposition}\label{prop:variance}
Fix $(\bx,t)$ with $p_t(\bx)>0$. Write $g=g_t(\bx,\cdot,\cdot)$, $\bu=\bu(\bx,t)$, and $\bz=\sigma(t)^2\bs_{\bx_1}(t,\bx)-\bu$. Suppose $\mE_\mu[g^2\|\bz\|^2]<\infty$. Then
\begin{equation}\label{eq:clt}
\sqrt{N}\,\big(\hat\bu_N(\bx,t)-\bu(\bx,t)\big)\Rightarrow\Nor(\mathbf{0},\bV(\bx,t)),\qquad
\bV(\bx,t)=\mE_{\Pi_{\bx,t}}\!\left[\frac{d\Pi_{\bx,t}}{d\mu}\,\bz\bz^{\top}\right].
\end{equation}
By contrast, \eqref{eq:reducedatoms} evaluated on the same atomic plan has no Monte Carlo error.
\end{proposition}

The proof (Section~\ref{app:variance}) is the standard delta-method argument for self-normalized importance sampling, combined with \eqref{eq:denom}.

The density ratio in \eqref{eq:clt} explains the behavior near the endpoints. As $t\to 1$ the posterior of $\bx_1$ concentrates, and as $t\to 0$ the kernel $q(0,\bx_0,t,\bx)$ concentrates the posterior of $\bx_0$. In either limit $\Pi_{\bx,t}$ departs from $\mu$. Under \eqref{eq:reducedatoms} the second source of variance is absent altogether, since $\bx_0$ has been integrated out analytically. When the source is an empirical measure, the sampled-pair weight is also driven by the distance from $\bx$ to the nearest sampled $\bx_0^{(i)}$ as $t\to0$, a dependence that the exact drift does not have.

\begin{remark}[Atomic marginals]\label{rem:atoms}
If $\mu_1$ is atomic and $\bP_1$ has a density, then $D(\mQ\|\bP)=\infty$ for every feasible $\mQ$. As usual we then read the static problem in its entropic optimal transport form, minimizing $-\int\log q\,d\gamma+D(\gamma\|\mu_0\otimes\mu_1)$ over couplings $\gamma$, whose solution has the form \eqref{eq:factor}. When $\mu_1$ has a density and finite entropy, this objective differs from $D(\gamma\|\bP_{01})$ by a constant. In the atomic case, ``the SB'' means the bridge mixture built on this coupling.
\end{remark}

\section{Exact sampling}\label{sec:exactS}

\begin{corollary}\label{cor:paths}
Drawing $\bx_0\sim\mu_0$ and $\by\sim w_0(\cdot\mid\bx_0)$, and then sampling the reference bridge between them at any grid of times, gives an exact sample of $\mQ_R$ on that grid. For a state $\bx$ at time $s$, including a state that was not used to compute $R$, the same operation with $w_s(\cdot\mid\bx)$ gives the exact conditional law on $[s,1]$.
\end{corollary}

For a finitely supported $R$ this costs one $O(n)$ categorical draw per trajectory, in place of one $O(n)$ drift evaluation per Euler step. Resampling at intermediate times (Equation \ref{eq:kernel} applied repeatedly) is unnecessary for the law but is valid, which allows branching and restarting from intermediate states. For an affine reference the bridge is Gaussian; its mean and variance are given in \eqref{eq:bridgegauss} below. More generally, the construction applies whenever the reference bridge can be sampled and $w_s$ can be evaluated.

\section{Computing the target potential}\label{sec:sinkhorn}

We now describe how the potential $\ell$ in \eqref{eq:reducedatoms} is obtained from data. This is step 2 of Algorithm~\ref{alg:potential}. Let $\mu_0=\sum_{i=1}^m\alpha_i\delta_{\bx^{(i)}}$ and $\mu_1=\sum_{j=1}^n\beta_j\delta_{\by_j}$, with $\alpha_i=1/m$ and $\beta_j=1/n$ in our experiments. Set
\begin{equation}\label{eq:logkernel}
C_{ij}=\log q(0,\bx^{(i)},1,\by_j)=-\frac{\|\by_j-\tau_{0,1}\bx^{(i)}-\bzeta_{0,1}\|^2}{2v_{0,1}}+\text{const},
\end{equation}
where the second expression holds for the affine reference \eqref{eq:affine}. The constant can be dropped, because it is absorbed by the invariance $\ell\mapsto\ell+c$ discussed below. In discrete form, \eqref{eq:factor} reads $\mu(\bx^{(i)},\by_j)=\exp(f_i+C_{ij}+\ell_j)$, where $e^{f_i}$ is the mass of $\rhoh_0\lambda_0$ at $\bx^{(i)}$ and $R=\sum_je^{\ell_j}\delta_{\by_j}$.

\paragraph{Log-domain Sinkhorn.} Start from $\ell=\mathbf{0}$ and alternate
\begin{equation}\label{eq:sinkhorn}
f_i\leftarrow\log\alpha_i-\operatorname{LSE}_{j}\big(C_{ij}+\ell_j\big),\qquad
\ell_j\leftarrow\log\beta_j-\operatorname{LSE}_{i}\big(C_{ij}+f_i\big),
\end{equation}
where $\operatorname{LSE}_j(a_j)=\log\sum_je^{a_j}$ is computed after subtracting $\max_ja_j$. The log domain is needed because $v_{0,1}$ may be small, and then $e^{C_{ij}}$ underflows. Each sweep costs $O(mnd)$ operations. Memory is $O(mn)$ if $C$ is stored, or $O(m+n)$ if $C$ is recomputed in blocks. We stop when the $L^1$ marginal error falls below a tolerance. Only $\ell$ and the atoms $\by_j$ are kept; $f$ and $C$ are discarded.

Three facts explain why $\ell$ alone is enough.
\begin{enumerate}
\item[(i)] \emph{The source potential is a function of $\ell$.} The first update in \eqref{eq:sinkhorn} gives $e^{f_i}=\alpha_i/\rho_0(\bx^{(i)})$, where $\rho_0(\bx)=\sum_je^{\ell_j}q(0,\bx,1,\by_j)$ as in \eqref{eq:rhot}. Hence, after this update, the plan is exactly $\mu_R$ of \eqref{eq:mur}. Substituting $f$ into the second update removes $f$ altogether, and Sinkhorn becomes an iteration on $\ell$ alone:
\begin{equation}\label{eq:sinkhornell}
\ell_j\leftarrow\ell_j+\log\beta_j-\log\nu_R(\by_j),\qquad
\nu_R(\by_j)=\sum_{i=1}^m\alpha_i\,w_0(\by_j\mid\bx^{(i)}),
\end{equation}
with $w_0$ given by \eqref{eq:reducedatoms} at $t=0$. Its iterates coincide with those of \eqref{eq:sinkhorn}.
\item[(ii)] \emph{The iteration ascends the semi-dual.} With $\lambda$ the counting measure on $\{\by_j\}$ and $\rho(\by_j)=e^{\ell_j}$, the functional \eqref{eq:semidual} is
\[
J(\ell)=\sum_j\beta_j\ell_j-\sum_i\alpha_i\operatorname{LSE}_j\big(C_{ij}+\ell_j\big),\qquad
\frac{\partial J}{\partial\ell_j}=\beta_j-\nu_R(\by_j).
\]
A fixed point of \eqref{eq:sinkhornell} is therefore a maximizer of $J$. The error $\|\nu_R-\mu_1\|_1$ is the terminal marginal error of the process actually simulated (Theorem~\ref{thm:exact}(c)), and $J(\ell)$ can be tracked along the iterations. By Theorem~\ref{thm:stability}, the increase of $J$ that remains equals the path-space divergence from the SB.
\item[(iii)] \emph{$\ell$ is determined up to an additive constant,} and the constant cancels in $w_j$. We normalize $\max_j\ell_j=0$.
\end{enumerate}
Given $\ell$, the weights are computed as a softmax over $j$:
\[
\log w_j(\bx,t)=\ell_j-\frac{\|\by_j-\tau_{t,1}\bx-\bzeta_{t,1}\|^2}{2v_{t,1}}-\operatorname{LSE}_k\Big(\ell_k-\frac{\|\by_k-\tau_{t,1}\bx-\bzeta_{t,1}\|^2}{2v_{t,1}}\Big).
\]
Equation \eqref{eq:reducedatoms} then gives the drift, with $\bs_{\by_j}(t,\bx)=\tau_{t,1}(\by_j-\tau_{t,1}\bx-\bzeta_{t,1})/v_{t,1}$. Taking $t=s$ gives the categorical law used for exact sampling. For a general reference, $C_{ij}$ and the score are replaced by $\log q$ and $\nabla_\bx\log q$.

\paragraph{Comparison with the pair-based method.} The method based on \eqref{eq:pair} also needs the plan $\mu^\star$, and in practice obtains it from the same Sinkhorn run, since $\mu^\star=\exp(f+C+\ell)$. Both approaches therefore pay the same cost to solve the static problem. They differ in what is stored afterwards and in how the drift is evaluated:
\begin{enumerate}
\item \emph{Storage.} The one-sum form keeps $n$ scalars and the $n$ target atoms. The pair form keeps the $m\times n$ plan, or $N$ sampled pairs in $\bR^{2d}$.
\item \emph{Cost and accuracy of a drift evaluation.} Evaluating \eqref{eq:pair} on the full plan costs $O(mnd)$ per $(\bx,t)$. By Theorem~\ref{thm:reduction} it returns the same value as \eqref{eq:reducedatoms}, which costs $O(nd)$. The same equality holds at every Sinkhorn iterate, since every iterate $\exp(f+C+\ell)$ factorizes, so the extra work never buys accuracy. The sampled-pair estimator \eqref{eq:sampled} costs $O(Nd)$ but adds Monte Carlo error with covariance $\bV/N$ (Proposition~\ref{prop:variance}). This error grows near $t=0$ and $t=1$, and matching the one-sum form requires $N\gg n$ (Tables~\ref{tab:e2} and~\ref{tab:e4}). The one-sum form thus has the value of the full-plan form at the cost of the sampled form with $N=n$.
\item \emph{Numerical behavior near $t=0$.} The weight $g_t$ contains $q(0,\bx_0,t,\bx)$, whose variance $v_{0,t}$ tends to zero. The weights in \eqref{eq:sampled} then collapse onto the source atom nearest to $\bx$. The one-sum weights contain no source factor.
\item \emph{Sampling.} The categorical law $w_s(\cdot\mid\bx)$ in Algorithm~\ref{alg:potential} depends only on $\ell$. The exact kernel of Theorem~\ref{thm:exact} is thus available from any state, including states not in the training sample. The pair form gives a drift, and that drift is integrated with an SDE solver.
\item \emph{Diagnostics and alternative solvers.} $J(\ell)$ certifies the quality of a truncated solve through Theorem~\ref{thm:stability}. Because $\ell$ is the only quantity needed, any maximizer of the concave function $J$ can replace Sinkhorn. One example is stochastic gradient ascent with minibatches of source samples, which never forms the $m\times n$ kernel. We have not studied such solvers here.
\end{enumerate}
The pair form does not need the plan to factorize. As Remark~\ref{rem:project} explains, however, for a non-factorized coupling it yields the Markovian projection and not the SB. When the plan comes from Sinkhorn, nothing is lost by discarding the source potential.

\begin{algorithm}[t]
\caption{Potential-form SB: drift and exact sampling}
\label{alg:potential}
\begin{algorithmic}[1]
\STATE \textbf{Input:} source atoms $\{\bx^{(i)}\}_{i\le m}$, target atoms $\{\by_j\}_{j\le n}$, reference with tractable $q$ and bridges.
\STATE Compute $C_{ij}$ by \eqref{eq:logkernel}, run log-domain Sinkhorn \eqref{eq:sinkhorn} (equivalently \eqref{eq:sinkhornell}) until the marginal error is below tolerance, and keep only the target potential $\ell=(\ell_j)_{j\le n}$.
\STATE \textbf{Drift at $(\bx,t)$:} evaluate \eqref{eq:reducedatoms}.
\STATE \textbf{Exact sample from state $\bx$ at time $s$, on times $s<t_1<\dots<t_k\le1$:}
\STATE \quad Draw $j$ with probability $w_j(\bx,s)$ and set $\by\leftarrow\by_j$.
\STATE \quad For $i=1,\dots,k$, sample $\bx_{t_i}$ from the reference bridge between $(t_{i-1},\bx_{t_{i-1}})$ and $(1,\by)$, with $\bx_{t_0}=\bx$.
\STATE \textbf{Output:} drift values and exact trajectories.
\end{algorithmic}
\end{algorithm}

\section{Additional numerical experiments}\label{sec:numS}

Sections~\ref{sec:numverify}--\ref{sec:numgap} test the results of Sections~\ref{sec:exact}--\ref{sec:family} and~\ref{sec:reduction}. Unless noted otherwise, they use the Ornstein--Uhlenbeck reference with $c=-0.5$, $\alpha=0$ and $\sigma=1$. Section~\ref{sec:numcertS} complements the experiments on prescribed mixtures in Section~\ref{sec:numerics}, which use a Brownian reference.

\subsection{Verification on the explicit family}\label{sec:numverify}

\begin{figure}[t]
\centering
\includegraphics[width=\textwidth]{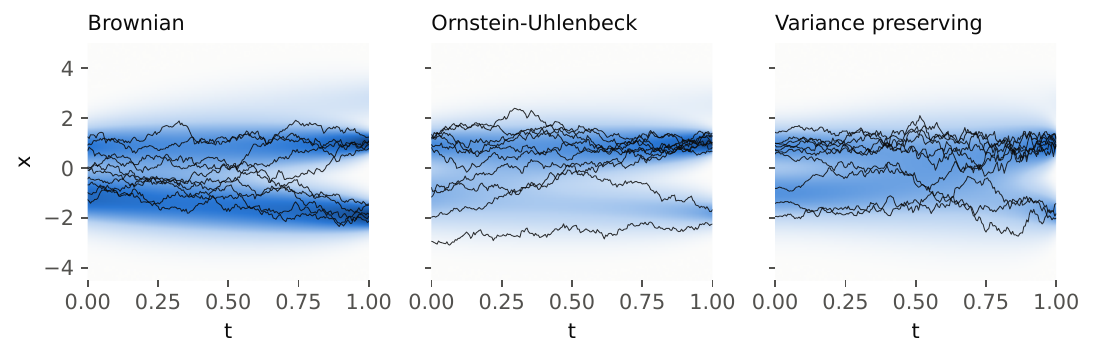}
\caption{Explicit SB of Theorem~\ref{thm:family} under three references, with the same potentials. Shading: analytic density $p_t(\bx)$ (square-root scale). Black curves: ten exact trajectories from the mixture-of-bridges kernel.}
\label{fig:family}
\end{figure}

We take the one-dimensional instance $K=3$, $L=2$ of Theorem~\ref{thm:family}, with three references: Brownian ($\sigma=1$), Ornstein--Uhlenbeck ($c=-0.5$, $\alpha=0.3$, $\sigma=1$), and variance preserving ($\beta(t)$ linear from $0.1$ to $4$). Figure~\ref{fig:family} shows the resulting marginals and exact trajectories. Table~\ref{tab:verify} reports five checks. The mixing weights, recomputed from the time-$t$ product form, agree with \eqref{eq:weights} to machine precision. The Fokker--Planck residual of \eqref{eq:pt} under \eqref{eq:gmmdrift}, computed by finite differences, is of order $10^{-4}$ relative to $\max|\partial_tp_t|$, a level we attribute to the differencing and which we did not study further. The pair integral \eqref{eq:pair} evaluated by quadrature on a $801\times1401$ grid agrees with \eqref{eq:gmmdrift} to about $10^{-14}$. Exact chained transitions pass a Kolmogorov--Smirnov comparison with the analytic marginal at $t\in\{0.25,0.5,0.75,1\}$ ($N=2\times10^5$; 5\% critical value $0.0030$). In contrast, Euler--Maruyama with 400 steps shows a detectable terminal bias under the variance-preserving reference, and is near the critical value for the other two. For $K=L=1$ under the Brownian reference, the marginal variances and cross-covariance agree with the closed form of \citet{bunne2023schrodingerbridgegaussianmeasures} to within $3\times10^{-16}$ for the three parameter settings we tested.

\begin{table}[t]
\centering\small
\caption{Verification on the explicit family. ``Weight change'' is the largest change in log mixing weight across $t\in\{0,0.2,0.5,0.8,1\}$. ``FP residual'' is the maximum relative Fokker--Planck residual across five times. ``Pair-integral error'' is the maximum absolute difference from \eqref{eq:gmmdrift}. KS values are against the analytic marginal (maximum across four times for the exact sampler, terminal time for Euler); the 5\% critical value is $0.0030$.}
\label{tab:verify}
\begin{tabular}{lccccc}
\toprule
Reference & Weight change & FP residual & Pair-integral error & KS exact & KS Euler (400) \\
\midrule
Brownian & $8.9\times10^{-16}$ & $1.1\times10^{-4}$ & $5.3\times10^{-15}$ & 0.0022 & 0.0030 \\
OU & $1.8\times10^{-15}$ & $1.7\times10^{-4}$ & $8.9\times10^{-15}$ & 0.0023 & 0.0031 \\
VP & $4.4\times10^{-16}$ & $1.4\times10^{-4}$ & $5.3\times10^{-15}$ & 0.0023 & 0.0090 \\
\bottomrule
\end{tabular}
\end{table}

\subsection{Sampled pairs versus the one-sum form on a fixed plan}

\begin{figure}[t]
\centering
\includegraphics[width=0.68\textwidth]{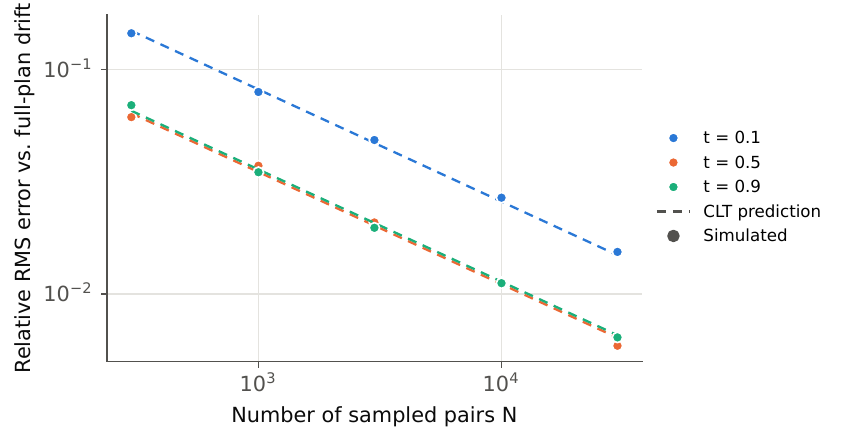}
\caption{Error of the sampled-pair estimator relative to the exact full-plan drift, with the prediction from Proposition~\ref{prop:variance}. The error is scaled by the root mean squared size of the drift at that time.}
\label{fig:variance}
\end{figure}

We fix $m=n=300$ atoms drawn from a Gaussian source and a target of eight Gaussians, and solve the plan to convergence. By Theorem~\ref{thm:reduction}, the full-plan expression \eqref{eq:pair} and \eqref{eq:reducedatoms} agree; on a $200\times300$ instance of the same problem, the maximum difference at $t\in\{0.1,0.5,0.9\}$ was about $2\times10^{-13}$. We then draw $N$ pairs from the plan and measure the error of \eqref{eq:sampled} at 300 points drawn from $p_t$, over 20 replications. Figure~\ref{fig:variance} and Table~\ref{tab:e2} show that the prediction of Proposition~\ref{prop:variance} matches the simulated error. The effective sample size fraction falls toward both ends of the time interval, and the relative error at $t=0.01$ and $t=0.99$ is several times that at $t=0.5$ when $N=3000$.

\begin{table}[t]
\centering\small
\caption{Sampled-pair estimator on a fixed $300\times300$ plan. The ESS fraction is $(\mE_{\Pi}[d\Pi/d\mu])^{-1}$, with the median taken over test points.}
\label{tab:e2}
\begin{tabular}{lccccc}
\toprule
$t$ & 0.01 & 0.1 & 0.5 & 0.9 & 0.99 \\
\midrule
Median ESS fraction & 0.036 & 0.193 & 0.160 & 0.097 & 0.042 \\
Relative RMS, simulated ($N=3000$) & 0.150 & 0.049 & 0.021 & 0.020 & 0.088 \\
Relative RMS, predicted ($N=3000$) & 0.147 & 0.047 & 0.020 & 0.021 & 0.090 \\
\bottomrule
\end{tabular}
\end{table}

\subsection{Exact sampling versus discretization}

On a small problem ($12\times12$ atoms) the plan is known, so the total variation distance between the realized coupling and the plan can be estimated with $2\times10^5$ particles. Table~\ref{tab:e3} gives results averaged over five replications. The exact kernel attains the Monte Carlo floor with one step, as Theorem~\ref{thm:exact} predicts. Euler--Maruyama, run to $t=0.999$ and assigned to the nearest atom, approaches the floor as steps are added, and remains slightly above it at 1000 steps. Timings are indicative only, since these jobs shared a machine with other workloads; the operation counts in Section~\ref{sec:exact} are the more reliable comparison.

\begin{table}[t]
\centering\small
\caption{Coupling error of samplers built from the same potential. Mean over five replications.}
\label{tab:e3}
\begin{tabular}{lccc}
\toprule
Sampler & Steps & Total variation & Time (s) \\
\midrule
Monte Carlo floor & -- & 0.0091 & -- \\
Exact kernel \eqref{eq:kernel} & 1 & 0.0091 & 1.74 \\
Exact kernel \eqref{eq:kernel} & 2 & 0.0089 & 2.60 \\
Exact kernel \eqref{eq:kernel} & 5 & 0.0093 & 4.51 \\
Euler--Maruyama & 10 & 0.0457 & 33.67 \\
Euler--Maruyama & 50 & 0.0163 & 144.59 \\
Euler--Maruyama & 200 & 0.0120 & 424.07 \\
Euler--Maruyama & 1000 & 0.0101 & 1033.06 \\
\bottomrule
\end{tabular}
\end{table}

\subsection{Population drift error on the explicit family}

Theorem~\ref{thm:family} supplies the true drift, so estimators can be scored against the population solution with independent samples from $\mu_0$ and $\mu_1$. We take $K=4$ and $L=2$, with $\br_k$ on a circle of radius 3 in the first two coordinates, $\bm_l=(\pm1,0,\dots,0)$, $\bS_k=0.1\bI$, $\bA_l=0.3\bI$, and uniform $a_k,b_l$. The resulting $\pi_{kl}$ range from $0.0067$ to $0.358$. Sinkhorn stopped at $L^1$ marginal error below $10^{-4}$, within 50 iterations in every run. Table~\ref{tab:e4} reports the relative root mean squared error of \eqref{eq:reducedatoms} and of \eqref{eq:sampled} with $N=n$ pairs from the same plan, at 1000 test points from the analytic $p_t$, over five seeds.

The one-sum form has lower error in all 45 settings when averaged over seeds, and in 99\% of the individual seed-level comparisons. The gap is largest at small $t$ and grows with dimension: at $d=32$, $n=4000$, $t=0.01$, the relative errors are $0.048$ and $1.029$, the latter being no better than predicting zero drift. The results have an important limitation. Near $t=1$ both estimators are poor, with relative errors well above one for $d\ge8$ at $t=0.99$, and the difference between them is small. There the error is dominated by the atomic target, whose drift points to individual training points rather than to the smooth population target, and neither estimator can repair this. At $d=32$ this already affects $t=0.9$. Also, the sampled-pair error can be reduced by using $N>n$ pairs, as the preceding experiment shows, at a proportional cost in evaluation time.

\begin{table}[t]
\centering\small
\caption{Relative RMS error of estimated drift against the analytic drift, shown as one-sum form / sampled pairs ($N=n$). Five seeds.}
\label{tab:e4}
\begin{tabular}{rrccccc}
\toprule
$d$ & $n$ & $t=0.01$ & $t=0.1$ & $t=0.5$ & $t=0.9$ & $t=0.99$ \\
\midrule
2 & 250 & 0.261 / 0.626 & 0.243 / 0.326 & 0.130 / 0.147 & 0.171 / 0.237 & 1.618 / 2.082 \\
2 & 1000 & 0.114 / 0.380 & 0.105 / 0.160 & 0.056 / 0.078 & 0.088 / 0.111 & 0.837 / 1.088 \\
2 & 4000 & 0.076 / 0.210 & 0.068 / 0.095 & 0.037 / 0.047 & 0.044 / 0.060 & 0.447 / 0.583 \\
\addlinespace
8 & 250 & 0.267 / 1.006 & 0.243 / 0.668 & 0.148 / 0.236 & 0.494 / 0.594 & 6.457 / 6.969 \\
8 & 1000 & 0.122 / 0.899 & 0.108 / 0.490 & 0.066 / 0.132 & 0.309 / 0.388 & 5.122 / 5.552 \\
8 & 4000 & 0.063 / 0.872 & 0.057 / 0.358 & 0.036 / 0.070 & 0.187 / 0.245 & 3.987 / 4.343 \\
\addlinespace
32 & 250 & 0.182 / 1.090 & 0.181 / 0.901 & 0.252 / 0.476 & 1.112 / 1.192 & 10.444 / 10.776 \\
32 & 1000 & 0.149 / 1.084 & 0.140 / 0.860 & 0.160 / 0.383 & 0.968 / 1.036 & 9.723 / 9.956 \\
32 & 4000 & 0.048 / 1.029 & 0.047 / 0.790 & 0.089 / 0.300 & 0.828 / 0.896 & 9.058 / 9.269 \\
\bottomrule
\end{tabular}
\end{table}

\subsection{Error accounting along Sinkhorn iterations}\label{sec:numgap}

\begin{figure}[t]
\centering
\includegraphics[width=0.68\textwidth]{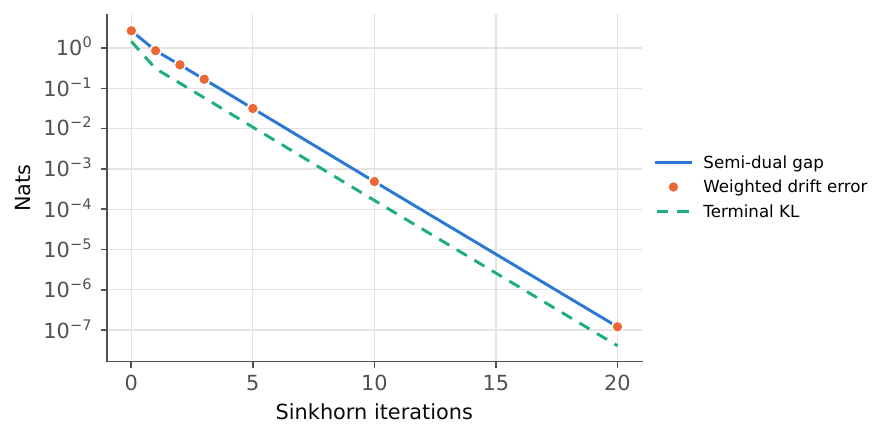}
\caption{Semi-dual gap, weighted drift error, and terminal divergence along Sinkhorn iterations.}
\label{fig:gap}
\end{figure}

Theorem~\ref{thm:stability} is tested with $m=n=100$ atoms and $\sigma=0.7$, where $\rho^\star$ is computed to an $L^1$ marginal error of about $10^{-14}$, and $\rho$ is the Sinkhorn iterate. The drift error is estimated by Gauss--Legendre quadrature in $s=-\log(1-t)$ with 60 nodes on $[0,14]$ and $2\times10^4$ exact samples per node. Table~\ref{tab:e5} and Figure~\ref{fig:gap} show that the plan divergence and the semi-dual gap differ by at most about $10^{-14}$ over this range (in absolute terms), and that the drift error matches them to within $0.4\%$. The terminal divergence stays below the gap, as the theorem requires.

\begin{table}[t]
\centering\small
\caption{Numerical check of Theorem~\ref{thm:stability}.}
\label{tab:e5}
\begin{tabular}{rcccc}
\toprule
Iterations & $D(\mu^\star\|\mu_R)$ & $J(\rho^\star)-J(\rho)$ & Weighted drift error & $D(\mu_1\|\nu_R)$ \\
\midrule
0 & 2.68802 & 2.68802 & 2.69244 & 1.46517 \\
1 & 0.861358 & 0.861358 & 0.864592 & 0.307972 \\
3 & 0.167675 & 0.167675 & 0.168063 & 0.0584577 \\
5 & 0.031611 & 0.031611 & 0.0316657 & 0.0108845 \\
10 & 0.000485262 & 0.000485262 & 0.000485635 & 0.000165472 \\
20 & 1.20954e-07 & 1.20954e-07 & 1.20956e-07 & 4.09245e-08 \\
\bottomrule
\end{tabular}
\end{table}

\subsection{Further experiments on prescribed mixtures}\label{sec:numcertS}

\begin{figure}[t]
\centering
\includegraphics[width=\textwidth]{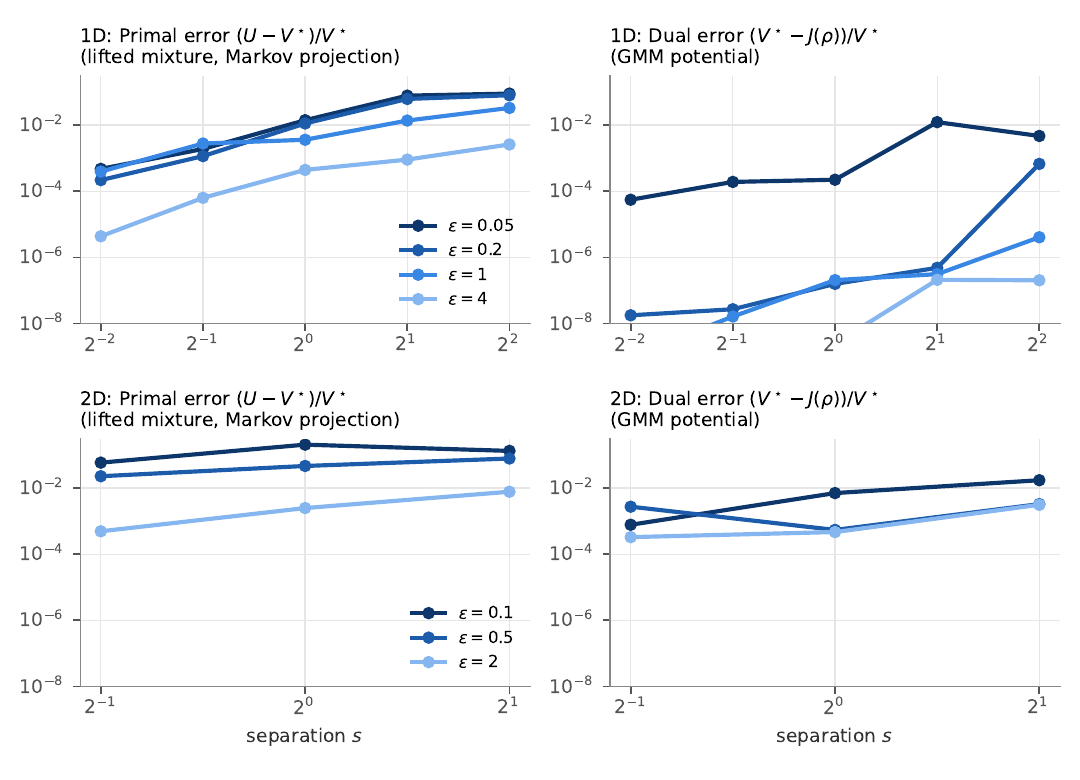}
\caption{Relative errors of the two sides of the certificate for mismatched mixtures, against the grid value $V^\star$. Left: best feasible process (lifted mixture or its Markov projection). Right: mixture potential. Values below $10^{-8}$ are clipped.}
\label{fig:cert}
\end{figure}

\paragraph{Affine references.} To test the reduction of Section~\ref{sec:certificate}, we solve the one-dimensional mismatched problem directly under two Ornstein--Uhlenbeck references and the variance-preserving reference, with log-domain Sinkhorn on the reference kernel. We compare this value with the grid value of the Brownian problem with $\varepsilon'=v_{0,1}/\tau_{0,1}^2$ and target $T_\#\mu_1$. Table~\ref{tab:ou} shows agreement in all printed digits. The certificate therefore needs to be built only once for this class of references.

\begin{table}[t]
\centering\small
\caption{Static SB value under affine references, computed directly and through the equivalent Brownian problem, with the certificate for the latter.}
\label{tab:ou}
\begin{tabular}{lrrrrrr}
\toprule
Reference & $s$ & $\varepsilon'$ & $V^\star$ direct & $V^\star$ Brownian & $J(\rho)$ & $U$ \\
\midrule
OU, $c=-0.5$, $\alpha=0.3$, $\sigma=0.5$ & 1 & 0.4296 & 3.735126 & 3.735126 & 3.73513 & 3.76051 \\
OU, $c=-0.5$, $\alpha=0.3$, $\sigma=0.5$ & 2 & 0.4296 & 8.785618 & 8.785618 & 8.78550 & 9.02093 \\
OU, $c=-2$, $\alpha=0$, $\sigma=1$ & 1 & 13.3995 & 4.953846 & 4.953846 & 4.95385 & 4.95505 \\
OU, $c=-2$, $\alpha=0$, $\sigma=1$ & 2 & 13.3995 & 12.954028 & 12.954028 & 12.95403 & 12.95832 \\
VP, $\beta$: $0.1\to4$ & 1 & 6.7679 & 1.083364 & 1.083364 & 1.08336 & 1.08413 \\
VP, $\beta$: $0.1\to4$ & 2 & 6.7679 & 2.758705 & 2.758705 & 2.75870 & 2.76093 \\
\bottomrule
\end{tabular}

\end{table}

\paragraph{Higher dimension.} To obtain exact ground truth for $d>2$, we embed the two-dimensional mismatched problem in $\bR^d$. We add $d-2$ independent coordinates distributed as $\Nor(0,0.5)$ under $\mu_0$ and $\Nor(0,1.5)$ under $\mu_1$, and apply a random rotation. The Brownian reference is rotation invariant and the extra coordinates are independent, so $V^\star$ is the two-dimensional grid value plus a Gaussian closed form. We fit the potential with full precision matrices, parameterized by $\bI+\varepsilon\bLambda_k=\mathbf L_k\mathbf L_k^\top$ so that admissibility holds automatically, with $K=12$ and three initializations, on $2\times10^4$ samples from each marginal. We evaluate $J$ on $4\times10^5$ fresh samples. The upper bound uses the entropic coupling, with Monte Carlo in place of quadrature.

Table~\ref{tab:highd} shows that the primal error does not change with $d$, as the construction implies: the lifted method is exact in the extra Gaussian coordinates. The dual error grows with $d$, from $0.0045$ to $0.045$ in the first setting, so at $d=20$ the gap is about twice the primal error. The value of $J$ on the training samples exceeds $V^\star$ at $d=20$ ($2.392$ against $2.301$), so only a $J$ computed on independent samples is a valid bound. This test has a clear limitation: the extra coordinates are Gaussian and independent of the labels, so it tests how the dual side scales more than the primal side.

\begin{table}[t]
\centering\small
\caption{Certificate in dimension $d$, for the embedded two-dimensional problem. $J(\rho)$ is evaluated on $4\times10^5$ independent samples, and ``$J$ train'' on the $2\times10^4$ fitting samples. Standard errors are in parentheses.}
\label{tab:highd}
\begin{tabular}{rrrrrrrrr}
\toprule
$s$ & $\varepsilon$ & $d$ & $V^\star$ & $J(\rho)$ (s.e.) & $J$ train & $U$ (s.e.) & $V^\star-J$ & $U-V^\star$ \\
\midrule
1 & 0.5 & 2 & 1.1311 & 1.1266 (0.0030) & 1.1006 & 1.1850 (0.0011) & 0.0045 & 0.0538 \\
1 & 0.5 & 5 & 1.3260 & 1.3151 (0.0035) & 1.3419 & 1.3788 (0.0011) & 0.0110 & 0.0527 \\
1 & 0.5 & 10 & 1.6509 & 1.6234 (0.0038) & 1.6480 & 1.7056 (0.0011) & 0.0275 & 0.0547 \\
1 & 0.5 & 20 & 2.3007 & 2.2556 (0.0047) & 2.3916 & 2.3534 (0.0012) & 0.0451 & 0.0527 \\
2 & 0.1 & 2 & 17.3850 & 17.1427 (0.0524) & 16.8580 & 19.7275 (0.0151) & 0.2423 & 2.3425 \\
2 & 0.1 & 5 & 20.6236 & 20.4249 (0.0548) & 20.4828 & 22.9466 (0.0152) & 0.1987 & 2.3230 \\
2 & 0.1 & 10 & 26.0212 & 25.6901 (0.0548) & 25.3112 & 28.3586 (0.0155) & 0.3311 & 2.3374 \\
2 & 0.1 & 20 & 36.8164 & 36.4248 (0.0609) & 36.5317 & 39.1605 (0.0161) & 0.3917 & 2.3440 \\
\bottomrule
\end{tabular}

\end{table}

\paragraph{Potentials fitted on samples.} Finally, we fit the full-precision potential on $n$ samples from each marginal, as in \citet{korotin2024light}, and score it by the exact $J$ computed by quadrature. Table~\ref{tab:lightsb} reports the dual error $V^\star-J$, averaged over three seeds. In the two easier cases the error decreases roughly as $1/n$ or faster, from about $10^{-1}$ at $n=256$ to about $10^{-3}$ at $n=16384$. In the two harder cases, the potential fitted on $16384$ samples has a smaller dual error than the potential fitted with the known marginals in Table~\ref{tab:cert} ($0.15$ against $0.27$, and $0.23$ against $0.30$). In one dimension the two use the same class, so the known-marginal fit is limited by its optimizer, not by the class. The dual errors in Table~\ref{tab:cert} are therefore conservative in the hardest cases, and a better optimizer would narrow the gap there.

\begin{table}[t]
\centering\small
\caption{Dual error $V^\star-J(\rho)$ for potentials fitted with the known marginals (``known'') and on $n$ samples (mean over three seeds), with $J$ evaluated exactly by quadrature.}
\label{tab:lightsb}
\begin{tabular}{rrrrrrrrr}
\toprule
$d$ & $s$ & $\varepsilon$ & $V^\star$ & known & $n=256$ & $1024$ & $4096$ & $16384$ \\
\midrule
1 & 1 & 0.2 & 3.2969 & 5.2e-07 & 8.3e-02 & 2.8e-02 & 3.9e-03 & 1.4e-03 \\
1 & 2 & 0.05 & 21.9277 & 2.7e-01 & 1.1e+00 & 3.8e-01 & 2.2e-01 & 1.5e-01 \\
2 & 1 & 0.5 & 1.1311 & 6.1e-04 & 1.8e-01 & 4.2e-02 & 8.4e-03 & 1.8e-03 \\
2 & 2 & 0.1 & 17.3850 & 3.0e-01 & 5.5e-01 & 3.1e-01 & 2.6e-01 & 2.3e-01 \\
\bottomrule
\end{tabular}

\end{table}

\subsection{Fitted potentials: the limit law}\label{sec:numstat}

 To test Theorem~\ref{thm:asymp}, we take a one-dimensional member of the explicit family under the Brownian reference. The target-side potential has three components, with weights $(0.3,0.3,0.4)$, centers $(-2,0.5,2.5)$ and variances $(0.3,0.2,0.4)$. The source-side potential has two, with equal weights, centers $\pm1$ and variances $(0.4,0.3)$. Then $\rho^\star$ is a three-component mixture potential, and after fixing the scale there are $p=8$ free parameters. For each $n$ we draw $300$ data sets. We fit $\hat\theta_n$ by L-BFGS on $J_n$, started at $\theta^\star$ to separate statistical from optimization error, and compute $D(\mQ^\star\|\mQ_{\hat R_n})=J(\theta^\star)-J(\hat\theta_n)$ by quadrature. We compute $\bH$ as minus the Hessian of $J$ at $\theta^\star$, and $\bSigma$ as the covariance of the gradient under $\mu_0\otimes\mu_1$, both by quadrature. At $\theta^\star$ the gradient of $J$ is below $10^{-9}$, and $\bH$ has rank $8$.

Table~\ref{tab:stat} shows that $n\,\mE D$ agrees with the predicted mean $\frac12\mathrm{tr}(\bH^{-1}\bSigma)$ at every sample size, within two to three standard errors. With pairs from $\mu^\star$, it agrees with $p/2=4$, as predicted. The cost of unpaired data is substantial and grows as the noise decreases: the mean error is $1.4$ times the paired value at $\varepsilon=1$, and $9.6$ times at $\varepsilon=0.1$. This is consistent with the decay of order $1/n$ seen for fitted potentials in Table~\ref{tab:lightsb}.

\begin{table}[t]
\centering\small
\caption{Fitted potentials in the well-specified case (Theorem~\ref{thm:asymp}): $n\,\mE\,D(\mQ^\star\|\mQ_{\hat R_n})$ over $300$ replications, with standard errors in parentheses. ``Unpaired'': independent samples from $\mu_0$ and $\mu_1$, with predicted mean $\frac12\mathrm{tr}(\bH^{-1}\bSigma)$. ``Paired'': pairs from $\mu^\star$, with predicted mean $p/2$.}
\label{tab:stat}
\begin{tabular}{rrrrrr}
\toprule
$\varepsilon$ & $n$ & unpaired & prediction & paired & prediction \\
\midrule
1 & 250 & 6.30 (0.23) & 5.73 & 4.32 (0.12) & 4.0 \\
 & 1000 & 5.91 (0.22) &  & 4.16 (0.13) &  \\
 & 4000 & 5.83 (0.21) &  & 4.00 (0.12) &  \\
 & 16000 & 5.59 (0.19) &  & 3.90 (0.12) &  \\
\midrule
0.1 & 250 & 37.16 (2.12) & 38.44 & 4.48 (0.17) & 4.0 \\
 & 1000 & 38.58 (2.40) &  & 4.16 (0.14) &  \\
 & 4000 & 41.62 (2.56) &  & 3.92 (0.12) &  \\
 & 16000 & 36.63 (2.03) &  & 3.98 (0.12) &  \\
\bottomrule
\end{tabular}

\end{table}

\section{Proofs}\label{app:proofsS}

\subsection{Proof of Theorem~\ref{thm:certificate}}\label{app:certificate}

Both $\mQ_R$ and $\bP^{\mu_0}$ are mixtures of the reference bridges, with endpoint laws $\mu_R$ and $\mu_0\otimes q$. By \eqref{eq:mur}, $d\mQ_R/d\bP^{\mu_0}=\rho(\bx_1)/\rho_0(\bx_0)$, which is positive. Hence $\mQ\ll\bP^{\mu_0}$ implies $\mQ\ll\mQ_R$, and
\[\log\frac{d\mQ}{d\bP^{\mu_0}}=\log\frac{d\mQ}{d\mQ_R}+\log\rho(\bx_1)-\log\rho_0(\bx_0)\qquad\mQ\text{-a.s.}\]
The last two terms are $\mQ$-integrable by assumption, and their expectation is $J(\rho)$ because the marginals of $\mQ$ are $\mu_0$ and $\mu_1$. Taking expectations gives \eqref{eq:certid}. The right side of \eqref{eq:certid} is nonnegative, so $J(\rho)\le D(\mQ\|\bP^{\mu_0})$ for every feasible $\mQ$, and taking the infimum gives \eqref{eq:sandwich}. Applying \eqref{eq:certid} with $\rho=\rho^\star$ gives $D(\mQ\|\bP^{\mu_0})=J(\rho^\star)+D(\mQ\|\mQ^\star)$ for every feasible $\mQ$. Taking $\mQ=\mQ^\star$ shows $V^\star=J(\rho^\star)$, which by \eqref{eq:sandwich} is the supremum of $J$. Subtracting $J(\rho)$ and using $J(\rho^\star)-J(\rho)=D(\mQ^\star\|\mQ_R)$ from Theorem~\ref{thm:stability} gives \eqref{eq:gapsplit}. \qed

\subsection{Proof of Proposition~\ref{prop:upper}}\label{app:upper}

Since $\sum_j\pi_{ij}=\alpha_i$ and $\sum_i\pi_{ij}=\beta_j$, the marginals of $\mQ^\pi$ are $\mu_0$ and $\mu_1$. Each $\mQ^{ij}$ is a mixture of reference bridges, hence so is $\mQ^\pi$, and the chain rule gives the middle equality. For the last inequality, consider the joint law $\pi_{ij}\gamma^{ij}$ of the label $(i,j)$ and the endpoints, and the reference law $\pi_{ij}\,\Nor(\bm^0_i,\bS^0_i)\otimes q$, whose endpoint marginal is $\mu_0\otimes q$. The chain rule over the label gives the divergence $\sum\pi_{ij}c_{ij}$. The chain rule over the endpoints gives $D(\gamma^\pi\|\mu_0\otimes q)$ plus the expected divergence between the two conditional laws of the label, which is nonnegative.

It remains to prove that $\mM^\pi$ has marginals $\mu_0$ and $\mu_1$, and the first equality and inequality in \eqref{eq:upper}. We proceed in four steps.

\emph{Step 1: the lifted mixture is an It\^o process.} Each component $\mQ^{ij}$ is the Gaussian SB, which by Theorem~\ref{thm:exact} and Lemma~\ref{lem:Bk}(c) is the bridge generated by an exponential-quadratic potential. By the argument of Step~2 in the proof of Proposition~\ref{prop:drifterror}, it is the law of the diffusion $d\bx_t=\varepsilon\nabla\log\rho^{ij}_t(\bx_t)\,dt+\sqrt\varepsilon\,d\bw_t$ started from $\Nor^0_i$. Its drift is affine in $\bx$ with a symmetric linear part, being a gradient of a quadratic function. The covariance $\bSigma^{ij}_t$ of its marginals therefore solves $\dot\bSigma=\bF\bSigma+\bSigma\bF+\varepsilon\bI$ with $\bF$ symmetric. That equation has the unique symmetric solution $\bF^{ij}_t$, because $\bSigma^{ij}_t\succ0$, and the mean equation gives the constant term; so the drift is $\bu^{ij}$. Since $\bSigma^{ij}_t\succ0$ and $\dot\bSigma^{ij}_t$ are continuous on $[0,1]$, so is $\bF^{ij}_t$, and the identification, which that argument gives on $[0,\tau]$ for every $\tau<1$, extends to $[0,1]$ by continuity of paths. Let $L$ be a label with $\mathbb P(L=(i,j))=\pi_{ij}$, and given $L$ let $\bx$ have law $\mQ^L$. Then $\bx$ has law $\mQ^\pi$. In the filtration $\mathcal G_t=\sigma(L,\bx_s:s\le t)$, $\bx$ is an It\^o process $d\bx_t=\bu^L(\bx_t,t)\,dt+\sqrt\varepsilon\,d\bw_t$ with $\mE\int_0^1\|\bu^L(\bx_t,t)\|^2dt=\sum\pi_{ij}\cdot2\varepsilon\,D(\mQ^{ij}\|\bP^{\Nor^0_i})<\infty$.

\emph{Step 2: marginals of the projection.} Given $\bx_t=\bx$, the label has the posterior
\[
\mathbb P\big(L=(i,j)\mid\bx_t=\bx\big)=\pi_{ij}\Nor(\bx;\bm^{ij}_t,\bSigma^{ij}_t)/p^\pi_t(\bx),
\]
so $\mE[\bu^L(\bx_t,t)\mid\bx_t]=\bu^\pi(\bx_t,t)$. By the mimicking theorem of \citet[Corollary~3.7]{brunick2013mimicking}, the equation $d\by_t=\bu^\pi(\by_t,t)\,dt+\sqrt\varepsilon\,d\bw_t$ with $\by_0\sim\mu_0$ has a weak solution whose one-dimensional marginals equal those of $\bx$, namely $p^\pi_t$. The matrices $\bSigma^{ij}_t$ are continuous and positive definite on $[0,1]$, so $\bu^\pi$ is locally Lipschitz in $\bx$ with linear growth, uniformly in $t$. Hence pathwise uniqueness holds, and by the Yamada--Watanabe theorem so does uniqueness in law. The weak solution therefore has law $\mM^\pi$, and $\mM^\pi_t=p^\pi_t$; in particular $\mM^\pi_1=\mu_1$.

\emph{Step 3: entropy formula.} If a path measure $\mQ$ with initial law $\mu_0$ is the law of an It\^o process $d\bx_t=\bbeta_t\,dt+\sqrt\varepsilon\,d\bw_t$ in the filtration generated by $\bx$, with $\mE\int_0^1\|\bbeta_t\|^2dt<\infty$, then $D(\mQ\|\bP^{\mu_0})=(2\varepsilon)^{-1}\mE\int_0^1\|\bbeta_t\|^2dt$ \citep[Chapter~7]{liptser2001statistics}; see also \citet{leonard2012girsanov}. Applied to $\mM^\pi$, with $\bbeta_t=\bu^\pi(\by_t,t)$ and the marginals of Step~2, this gives the equality in \eqref{eq:upper}; the energy $\mE\int_0^1\|\bu^\pi(\by_t,t)\|^2dt$ is finite by the Jensen bound of Step~4.

\emph{Step 4: inequality.} Let $(\mathcal F^{\bx}_t)$ be the filtration generated by $\bx$ alone. By the innovations theorem \citep[Chapter~7]{liptser2001statistics}, which applies because $\mE\int_0^1\|\bu^L(\bx_t,t)\|dt<\infty$, $\bx$ is an It\^o process in $(\mathcal F^{\bx}_t)$ with drift $\bbeta_t=\mE[\bu^L(\bx_t,t)\mid\mathcal F^{\bx}_t]$ and an $(\mathcal F^{\bx}_t)$-Brownian motion. By Step~3, $D(\mQ^\pi\|\bP^{\mu_0})=(2\varepsilon)^{-1}\mE\int_0^1\|\bbeta_t\|^2dt$. Since $\sigma(\bx_t)\subset\mathcal F^{\bx}_t$, the tower property gives $\mE[\bbeta_t\mid\bx_t]=\bu^\pi(\bx_t,t)$, and the conditional Jensen inequality gives $\mE\|\bu^\pi(\bx_t,t)\|^2\le\mE\|\bbeta_t\|^2$. Integrating in $t$, and using that $\bx_t$ and $\by_t$ have the same law, gives $D(\mM^\pi\|\bP^{\mu_0})\le D(\mQ^\pi\|\bP^{\mu_0})$. \qed

\subsection{Proofs for Section~\ref{sec:tight}}\label{app:tight}

\emph{Proof of Proposition~\ref{prop:regularity}.} Write $c(\bx,\by)=\frac12\|\bx-\by\|^2$. The cost is integrable under $\mu_0\otimes\mu_1$, so the entropic problem has a unique solution of the form $\mu^\star(d\bx,d\by)=\exp\{(f(\bx)+g(\by)-c(\bx,\by))/\varepsilon\}\,\mu_0(d\bx)\mu_1(d\by)$, with potentials that can be chosen to satisfy the Schr\"odinger equations
\begin{equation}\label{eq:schrodeq}
f(\bx)=-\varepsilon\log\!\int e^{(g(\by)-c(\bx,\by))/\varepsilon}\mu_1(d\by),\qquad g(\by)=-\varepsilon\log\!\int e^{(f(\bx)-c(\bx,\by))/\varepsilon}\mu_0(d\bx)
\end{equation}
for every $\bx$ and $\by$ \citep{csiszar1975divergence,ruschendorf1993note,nutz2021introduction}. The potentials are determined up to $(f+a,g-a)$; we choose $a$ so that $\int f\,d\mu_0=\int g\,d\mu_1$. Their sum is $\int(f+g)\,d\mu^\star=\int c\,d\mu^\star+\varepsilon D(\mu^\star\|\mu_0\otimes\mu_1)\ge0$, so both integrals are nonnegative. Comparing with \eqref{eq:factor}, $\rho^\star(\by)=\kappa\,\mu_1(\by)e^{g(\by)/\varepsilon}$ and $\rho^\star_0(\bx)=\kappa(2\pi\varepsilon)^{-d/2}e^{-f(\bx)/\varepsilon}$ for a constant $\kappa>0$, which we set to one.

\emph{Upper bounds.} By Jensen's inequality in \eqref{eq:schrodeq}, $f(\bx)\le\int(c(\bx,\by)-g(\by))\,\mu_1(d\by)\le\frac12\|\bx\|^2+M\|\bx\|+M$, with $M$ depending on the first two moments of $\mu_1$. Similarly $g(\by)\le\frac12\|\by\|^2+M\|\by\|+M$.

\emph{Lower bounds.} Inserting the upper bound on $g$ into \eqref{eq:schrodeq},
\[
f(\bx)\ \ge\ \tfrac12\|\bx\|^2-M-\varepsilon\log\!\int e^{(\bx^\top\by+M\|\by\|)/\varepsilon}\mu_1(d\by).
\]
Each component of $\mu_1$ is Gaussian, so the integral is at most $C\exp(m\|\bx\|/\varepsilon+\sigma^2\|\bx\|^2/\varepsilon^2)$, where $m$ bounds the norms of the means and $\sigma^2$ the eigenvalues of the covariances. Hence $f(\bx)\ge-C(1+\|\bx\|^2)$, and likewise $g(\by)\ge-C(1+\|\by\|^2)$. Since $\log\mu_1$ lies between two quadratic functions, these bounds give the first and third inequalities in \eqref{eq:regularity}.

\emph{Gradient.} By \eqref{eq:schrodeq}, $\Phi(\by)=\frac12\|\by\|^2-g(\by)=\varepsilon\log\int e^{(f(\bx)-\frac12\|\bx\|^2+\bx^\top\by)/\varepsilon}\mu_0(d\bx)$ is a log-Laplace transform, hence convex. It is finite and smooth: by the upper bound on $f$, the integrand is at most $e^{(\bx^\top\by+M\|\bx\|+M)/\varepsilon}$ times the Gaussian-mixture density of $\mu_0$, and differentiation under the integral sign is justified locally uniformly in $\by$. By the bounds above, $|\Phi(\by)|\le C(1+\|\by\|^2)$. For a differentiable convex function and any $r>0$, $\|\nabla\Phi(\by)\|\le\sup_{\|\bz-\by\|=r}(\Phi(\bz)-\Phi(\by))/r$. Taking $r=1+\|\by\|$ gives $\|\nabla\Phi(\by)\|\le C(1+\|\by\|)$, so $\|\nabla g(\by)\|\le C(1+\|\by\|)$. Finally, $\nabla\log\mu_1$ is a posterior average of the affine maps $-(\bS^1_j)^{-1}(\by-\bm^1_j)$, so it also has linear growth. This proves the gradient bound. The final claims follow from Theorem~\ref{thm:certificate}. \qed

\emph{Proof of Proposition~\ref{prop:drifterror}.} Write $v_t=\varepsilon(1-t)$, so that $\rho_t(\bx)=\int\Nor(\by;\bx,v_t\bI)\rho(\by)\,d\by$, and fix $\tau<1$. Constants below may depend on $\tau$.

\emph{Step 1: growth bounds.} We show that for $t\le\tau$, $\rho_t$ is finite, positive and smooth, solves $\partial_t\rho_t+\frac\varepsilon2\Delta\rho_t=0$, and satisfies $|\log\rho_t(\bx)|\le C(1+\|\bx\|^2)$ and $\|\nabla\log\rho_t(\bx)\|\le C(1+\|\bx\|)$. For a mixture potential, Gaussian integration shows that $\rho_t$ is again a mixture of exponential quadratics, with precisions $\bLambda_k(\bI+v_t\bLambda_k)^{-1}$. These are finite because $\bI+v_t\bLambda_k=t\bI+(1-t)(\bI+\varepsilon\bLambda_k)\succ0$. So $\nabla\log\rho_t$ is a posterior average of affine maps with coefficients bounded on $[0,\tau]$, and the bounds follow. For $\rho^\star$, the proof of Proposition~\ref{prop:regularity} gives $\log\rho^\star(\by)\le(\frac1{2\varepsilon}-\frac1{2\lambda})\|\by\|^2+C(1+\|\by\|)$, where $\lambda$ is the largest eigenvalue of the component covariances of $\mu_1$, and $\log\rho^\star(\by)\ge-A(1+\|\by\|^2)$. Since $\frac1{2v_t}\ge\frac1{2\varepsilon}$, the integral defining $\rho^\star_t$ converges, can be differentiated under the integral sign, and lies between $e^{-C(1+\|\bx\|^2)}$ and $e^{C(1+\|\bx\|^2)}$. The function $\log\rho^\star_t(\bx)+\|\bx\|^2/(2v_t)$ is a log-Laplace transform, hence convex, and it has quadratic bounds uniform in $t\le\tau$. The argument for $\Phi$ in the proof of Proposition~\ref{prop:regularity} then gives the gradient bound. The heat equation follows by differentiating under the integral sign.

\emph{Step 2: the bridge as a diffusion.} Let $\varphi_t=\log\rho_t$. Under $\bP^{\mu_0}$, $Z_t=\rho_t(\bx_t)/\rho_0(\bx_0)$ is a positive martingale on $[0,\tau]$ with mean one, by Theorem~\ref{thm:exact}(a), and $d\mQ_R|_{\mathcal F_\tau}=Z_\tau\,d\bP^{\mu_0}|_{\mathcal F_\tau}$. By It\^o's formula and the heat equation, $d\varphi_t(\bx_t)=\nabla\varphi_t(\bx_t)\cdot d\bx_t-\frac\varepsilon2\|\nabla\varphi_t(\bx_t)\|^2dt$, so $Z$ is the stochastic exponential of $\int\nabla\varphi_t\cdot d\bx_t$. By Girsanov's theorem, under $\mQ_R$ the process $\bx_t-\int_0^t\varepsilon\nabla\varphi_s(\bx_s)\,ds$ is $\sqrt\varepsilon$ times a Brownian motion on $[0,\tau]$. The same holds for $\mQ^\star$ with $\varphi^\star_t=\log\rho^\star_t$.

\emph{Step 3: the identity.} By Step~2, $\log(d\mQ^\star|_{\mathcal F_\tau}/d\mQ_R|_{\mathcal F_\tau})=(\varphi^\star_\tau-\varphi_\tau)(\bx_\tau)-(\varphi^\star_0-\varphi_0)(\bx_0)$. Under $\mQ^\star$, $d\bx_t=\varepsilon\nabla\varphi^\star_t\,dt+\sqrt\varepsilon\,d\tilde\bw_t$, and It\^o's formula gives
\[
d(\varphi^\star_t-\varphi_t)(\bx_t)=\sqrt\varepsilon\,\nabla(\varphi^\star_t-\varphi_t)\cdot d\tilde\bw_t+\tfrac\varepsilon2\|\nabla\varphi^\star_t-\nabla\varphi_t\|^2dt .
\]
The marginals of $\mQ^\star$ have second moments bounded on $[0,1]$, because $\mQ^\star$ is a mixture of Brownian bridges between endpoints with finite second moments. By Step~1, the stochastic integral is therefore a martingale and both endpoint terms are integrable. Taking expectations gives $D(\mQ^\star|_{[0,\tau]}\|\mQ_R|_{[0,\tau]})=\frac12\int_0^\tau\mE_{\mQ^\star}\|\bu^\star-\bu_\rho\|^2/\varepsilon\,dt$. Letting $\tau\uparrow1$, as in the proof of Theorem~\ref{thm:stability}, gives \eqref{eq:drifterror}. For a scalar affine reference the same computation applies, because the drift $\bb$ enters the generator of both processes and cancels. \qed

\emph{Proof of Lemma~\ref{lem:logvar}.} By Theorem~\ref{thm:exact}(b) with $s=0$, $\rho_0(\bx)/\rho^\star_0(\bx)=\int f(\by)\,w^\star_0(d\by\mid\bx)$, where $w^\star_0(\cdot\mid\bx)$ is the conditional law of $\bx_1$ given $\bx_0=\bx$ under $\mQ^\star$. By Jensen's inequality for the logarithm, and because the second marginal of $\mu_0(d\bx)w^\star_0(d\by\mid\bx)$ is $\mu_1$,
\[
\int\log\frac{\rho_0}{\rho^\star_0}\,d\mu_0\ \le\ \log\int\!\!\int f(\by)\,w^\star_0(d\by\mid\bx)\,\mu_0(d\bx)=\log\int f\,d\mu_1.
\]
Since $V^\star-J(\rho)=J(\rho^\star)-J(\rho)=-\int\log f\,d\mu_1+\int\log(\rho_0/\rho^\star_0)\,d\mu_0$, this proves \eqref{eq:logvar}. For the second claim, the right side of \eqref{eq:logvar} is unchanged when $f$ is replaced by $e^{-c}f$, so we may take $c=0$. Write $\phi=\log f$ and $p=\mu_1(B^c)$. On $B$, $e^\phi\le1+\phi+\frac12e^\delta\phi^2\le1+\phi+\frac12e^\delta\delta^2$. Using $\log z\le z-1$,
\[
\log\int e^\phi d\mu_1\le-p+\int_B\phi\,d\mu_1+\tfrac12e^\delta\delta^2+\int_{B^c}e^\phi d\mu_1,
\]
and subtracting $\int\phi\,d\mu_1$ gives the claim. \qed

\emph{Proof of Theorem~\ref{thm:tight}.} A $K$-component potential is also a $(K+1)$-component one, since a component can be split into two halves; so $J_K$ is nondecreasing. Also $J_K\le V^\star$ by Theorem~\ref{thm:certificate}, and the final statement follows from \eqref{eq:tightrate} and \eqref{eq:certid}. It remains to construct, for every large $K$, a potential with at most $K$ components that satisfies \eqref{eq:tightrate}. For $2\le K<K_0$, the bound holds with a large $C$, because $V^\star-J_1<\infty$.

Let $u=\log\rho^\star$, normalized as in Proposition~\ref{prop:regularity}. Write $\varphi_h$ for the $\Nor(\mathbf0,h^2\bI)$ density. For $R\ge1$ and $0<\eta\le h\le1$, let $Z=\eta\mathbb Z^d\cap\{\|\bz\|\le R\}$, so that $|Z|\le(2R/\eta+1)^d$, and let
\[
\rho(\by)=\sum_{\bz\in Z}\eta^d e^{u(\bz)}\varphi_h(\by-\bz),\qquad f=\rho/\rho^\star .
\]
Each term is of the form \eqref{eq:mixpot}, with $\bLambda_k=h^{-2}\bI$. Both $\rho$ and, by \eqref{eq:mixpot0}, $\rho_0$ are finite sums of exponentials of quadratics, so $\log\rho$ and $\log\rho_0$ lie between two quadratic functions; they are therefore integrable under the Gaussian mixtures $\mu_1$ and $\mu_0$, and $\rho$ satisfies the conditions of Theorem~\ref{thm:certificate} and Lemma~\ref{lem:logvar}. Constants $C,c$ below depend only on $d$, $A$, $L$ and $\mu_1$, and may change from line to line. We use two facts about lattice sums. For $\bz'$ in the cube $Q_{\bz}$ of side $\eta$ centered at $\bz$, $\|\bz'-\bz\|\le\sqrt d\,\eta$. And if $\psi$ is a nonnegative radial function that is nonincreasing in $\|\bw\|$ for $\|\bw\|\ge r_0$, with $r_0\ge\sqrt d\eta$, then
\begin{equation}\label{eq:latticesum}
\sum_{\bz\in\eta\mathbb Z^d,\ \|\bz-\by\|\ge r_0+\sqrt d\eta}\eta^d\psi(\by-\bz)\ \le\ 2^{d-1}\int_{\|\bw\|\ge r_0}\psi(\bw)\,d\bw.
\end{equation}
Indeed, write $\psi(\bw)=\bar\psi(\|\bw\|)$ and $a=\sqrt d\eta/2$. For $\bz'\in Q_{\bz}$, $r_0\le\|\by-\bz\|-a\le\|\by-\bz'\|-a\le\|\by-\bz\|$, so $\eta^d\psi(\by-\bz)\le\int_{Q_{\bz}}\bar\psi(\|\by-\bz'\|-a)\,d\bz'$. The cubes are disjoint and lie in $\{\|\bz'-\by\|\ge r_0+a\}$, so in polar coordinates the sum is at most $|S^{d-1}|\int_{r_0}^\infty\bar\psi(s)(s+a)^{d-1}ds\le(1+a/r_0)^{d-1}\int_{\|\bw\|\ge r_0}\psi(\bw)\,d\bw$, and $a/r_0\le\frac12$. (Without the factor $2^{d-1}$ the bound can fail for $d\ge2$.)

\emph{Bulk.} Let $\|\by\|\le R/2$ and $t=16h\sqrt{\log(1/h)}$, and assume $t+\sqrt d\eta\le R/4$ and $t\ge32h^2L(1+R)+2\sqrt d\eta$. For $\|\bw\|\le t+\sqrt d\eta$, the mean value theorem and \eqref{eq:regularity} give $|u(\by+\bw)-u(\by)|\le\omega:=L(2+R)(t+\sqrt d\eta)$. For $\bz\in Z$ with $\|\bz-\by\|\le t$, the function $F(\bz')=u(\bz')-\|\by-\bz'\|^2/(2h^2)$ varies on $Q_{\bz}$ by at most $\gamma:=\sqrt d\eta\,(L(2+R)+(t+\sqrt d\eta)/h^2)$. So the near part of the sum defining $f(\by)$ lies within a factor $e^{\pm\gamma}$ of $\int\varphi_h(\bw)e^{u(\by+\bw)-u(\by)}d\bw$ over a region between the balls of radii $t-\sqrt d\eta$ and $t+\sqrt d\eta$. That integral lies between $e^{-\omega}(1-Ch^4)$ and $e^{\omega}$. For the far part, \eqref{eq:regularity} gives $u(\bz)-u(\by)\le L(1+\|\by\|)r+Lr^2$ with $r=\|\bz-\by\|$. For $h^2\le1/(4L)$ and $r\ge8h^2L(1+R)$, the summand is therefore at most $\eta^d(2\pi h^2)^{-d/2}e^{-r^2/(8h^2)}$. By \eqref{eq:latticesum} with $r_0=t-\sqrt d\eta\ge t/2\ge\sqrt d\eta$, the far part is at most $2^{d-1}\int_{\|\bw\|\ge t/2}(2\pi h^2)^{-d/2}e^{-\|\bw\|^2/(8h^2)}d\bw\le Ce^{-t^2/(64h^2)}=Ch^4$. Hence, for $h$ small,
\begin{equation}\label{eq:bulkdelta}
\sup_{\|\by\|\le R/2}|\log f(\by)|\ \le\ \delta:=\gamma+\omega+Ch^4\ \le\ C\Big(Rh\sqrt{\log(1/h)}+\frac{\eta\sqrt{\log(1/h)}}{h}+R\eta+h^4\Big).
\end{equation}

\emph{Tails.} For every $\by$ and $\bz\in Z$, with $r=\|\bz-\by\|$, \eqref{eq:regularity} and $h^2\le1/(4L)$ give $u(\bz)-u(\by)-r^2/(2h^2)\le L(1+\|\by\|)r-r^2/(4h^2)\le-r^2/(8h^2)+2h^2L^2(1+\|\by\|)^2$. The lattice points with $r<2\sqrt d\eta$ are at most $(4\sqrt d+1)^d$ in number, and for them $\eta^d(2\pi h^2)^{-d/2}\le1$ because $\eta\le h$. The remaining terms are bounded by \eqref{eq:latticesum} with $r_0=\sqrt d\eta$. Hence $f(\by)\le Ce^{2h^2L^2(1+\|\by\|)^2}$ for all $\by$. For a lower bound, let $\mathbf p=R\by/\max(R,\|\by\|)$, so $\|\mathbf p\|\le R$ and $\|\mathbf p-\by\|=\max(0,\|\by\|-R)$. Rounding $(1-\sqrt d\eta/R)\mathbf p$ to a nearest point of $\eta\mathbb Z^d$ gives a point $\bz$ with $\|\bz\|\le R$, hence $\bz\in Z$, and $\|\bz-\mathbf p\|\le\frac32\sqrt d\eta$. Then $\|\bz-\by\|\le\max(0,\|\by\|-R)+2\sqrt d\eta\le\|\by\|+2\sqrt d\eta$, and $\|\bz\|\le\|\by\|+2\sqrt d\eta$, and by \eqref{eq:regularity}, $-\log f(\by)\le-\log(\eta^d\varphi_h(\by-\bz))+|u(\bz)-u(\by)|\le C(\log(1/\eta)+(1+\|\by\|^2)/h^2)$. Since $\mu_1$ has Gaussian tails, for $Ch^2$ small enough,
\[
\int_{\|\by\|>R/2}f\,d\mu_1+\int_{\|\by\|>R/2}|\log f|\,d\mu_1\ \le\ C\big(\log(1/\eta)+h^{-2}\big)e^{-cR^2}.
\]

\emph{Choice of parameters.} By Lemma~\ref{lem:logvar} with $B=\{\|\by\|\le R/2\}$ and $c=0$, $V^\star-J(\rho)\le\frac12e^\delta\delta^2+C(\log(1/\eta)+h^{-2})e^{-cR^2}$. Take $R=C_R\sqrt{\log K}$, $\eta=3RK^{-1/d}$, so that $|Z|\le K$, and $h=\sqrt{\eta/R}=\sqrt3\,K^{-1/(2d)}$. For $K$ large, the conditions $\eta\le h$, $t+\sqrt d\eta\le R/4$, $t\ge32h^2L(1+R)+2\sqrt d\eta$ and $h^2\le\min(1/(4L),c')$ hold. Then \eqref{eq:bulkdelta} gives $\delta\le CK^{-1/(2d)}\log K$. With $C_R$ large, the tail term is at most $K^{-1/d}$. Hence $V^\star-J(\rho)\le CK^{-1/d}(\log K)^2$. \qed

\subsection{Proof of Theorem~\ref{thm:exact}}\label{app:exact}

For $0<t_1<\dots<t_k<1$, the bridge representation and the Markov property of $\bP$ give the joint law of $(\bx_0,\bx_{t_1},\dots,\bx_{t_k},\bx_1)$ as
\[\mu_0(d\bx_0)\,\rho_0(\bx_0)^{-1}\prod_{i<k} q(t_i,\bx_{t_i},t_{i+1},\bx_{t_{i+1}})\,d\bx_{t_{i+1}}\;q(t_k,\bx_{t_k},1,\by)\,R(d\by),\qquad t_0=0.\]
 Integrating out $\by$ and telescoping with $\rho_s(\bx)=\int q(s,\bx,t,\bz)\rho_t(\bz)d\bz$ (Chapman--Kolmogorov) gives (a). For (b), insert $\rho_t(\bz)=\int q(t,\bz,1,\by)R(d\by)$ in (a) and rearrange:
\begin{equation*}
\frac{q(s,\bx,t,\bz)\,q(t,\bz,1,\by)\,R(d\by)}{\rho_s(\bx)}=\frac{q(s,\bx,1,\by)R(d\by)}{\rho_s(\bx)}\cdot\frac{q(s,\bx,t,\bz)\,q(t,\bz,1,\by)}{q(s,\bx,1,\by)},
\end{equation*}
which is $w_s(d\by\mid\bx)$ times the bridge density \eqref{eq:bridge}. Integrating in $\by$ gives \eqref{eq:kernel}, and the statement about $\bx_1$ follows by the same calculation.

For (c), let $\bar\mu(d\bx_0,d\by)=\mu_0(d\bx_0)q(0,\bx_0,1,\by)\lambda(d\by)$, so that $\log(d\mu_R/d\bar\mu)=\log\rho_1(\by)-\log\rho_0(\bx_0)$ is a sum of functions of one variable. Its integral therefore takes the same value under every coupling $\gamma$ of $(\mu_0,\nu_R)$. Hence, for any such $\gamma$ with finite divergence, $D(\gamma\|\bar\mu)-D(\mu_R\|\bar\mu)=D(\gamma\|\mu_R)\ge 0$, with equality only at $\gamma=\mu_R$. \qed

\subsection{Proof of Theorem~\ref{thm:stability}}\label{app:stability}

Both path measures are mixtures of the same bridges, so the chain rule gives $D(\mQ^\star\|\mQ_R)=D(\mu^\star\|\mu_R)$. By \eqref{eq:mur},
\[\log\frac{d\mu^\star}{d\mu_R}(\bx_0,\by)=\log\rho^\star(\by)-\log\rho_0^\star(\bx_0)-\log\rho(\by)+\log\rho_0(\bx_0).\]
 Integrating under $\mu^\star$, whose marginals are $\mu_0$ and $\mu_1$, gives \eqref{eq:identity}. For $\tau<1$, both restrictions to $[0,\tau]$ are diffusions with the same volatility and initial law, whose drifts differ by $\bu^\star-\bu_\rho$, so the entropy formula gives
$D(\mQ^\star|_{[0,\tau]}\|\mQ_R|_{[0,\tau]})=\tfrac12\int_0^\tau\mE_{\mQ^\star}[\|\bu^\star-\bu_\rho\|^2/\sigma(t)^2]\,dt$. As $\tau\uparrow1$ the left side increases to the full divergence, since the $\sigma$-fields generate the path $\sigma$-field and relative entropy is continuous along increasing filtrations, and the right side converges by monotone convergence. The final inequality is the data-processing inequality for the map from a path to $\bx_1$. \qed

\subsection{Proof of Theorem~\ref{thm:family}}\label{app:family}

Optimality follows from the factorized form, by the argument of Theorem~\ref{thm:exact}(c). Convolving Gaussian components in \eqref{eq:rhot} gives $\rho_t(\bx)=\sum_k a_k\Nor(\br_k;\tau_{t,1}\bx+\bzeta_{t,1},\bC_k(t))$ and $\rhoh_t(\bx)=\sum_l b_l\Nor(\bx;\hat\bm_l(t),\hat\bC_l(t))$. Part (b) follows by differentiating $\log\rho_t$ and using \eqref{eq:reduced}. For (a), Theorem~\ref{thm:exact}(a) gives $p_t=\rhoh_t\rho_t$, with $\rhoh_t$ as in \eqref{eq:rhot}, and for each $(k,l)$, the Gaussian conjugacy identity gives
\begin{align*}
&\Nor(\bx;\hat\bm_l(t),\hat\bC_l(t))\,\Nor(\br_k;\tau_{t,1}\bx+\bzeta_{t,1},\bC_k(t))\\
&\qquad=\Nor\big(\br_k;\tau_{t,1}\hat\bm_l(t)+\bzeta_{t,1},\ \bC_k(t)+\tau_{t,1}^2\hat\bC_l(t)\big)\,\Nor(\bx;\bM_{kl}(t),\bGamma_{kl}(t)).
\end{align*}
By \eqref{eq:compose}, $\tau_{t,1}\hat\bm_l(t)+\bzeta_{t,1}=\tau_{0,1}\bm_l+\bzeta_{0,1}$ and $\bC_k(t)+\tau_{t,1}^2\hat\bC_l(t)=\bS_k+\tau_{0,1}^2\bA_l+v_{0,1}\bI$. Thus the scalar prefactor does not depend on $t$, and it equals the numerator of \eqref{eq:weights}. The constant $Z$ normalizes $p_t$, and it is the same for all $t$ by this identity. For (c), the density of $\mQ^\star$ relative to the reference with flat initial condition is proportional to $\rhoh_0(\bx_0)\rho_1(\bx_1)=\sum_{k,l}a_kb_l\Nor(\bx_0;\bm_l,\bA_l)\Nor(\bx_1;\br_k,\bS_k)$. Each term, once normalized, is a factorized law of the form \eqref{eq:factor} with Gaussian potentials, hence a Gaussian SB between its own marginals, whose normalizing constant gives the weight in \eqref{eq:weights}. For (d), Theorem~\ref{thm:exact}(b) gives the terminal law $q(s,\bx,1,\by)\rho_1(\by)/\rho_s(\bx)$, and conjugacy gives \eqref{eq:terminal} with the stated component weights. \qed

\subsection{Proofs for Section~\ref{sec:stat}}\label{app:stat}

Write $m_\theta(\bx,\by)=\log\rho_\theta(\by)-\log\rho_{\theta,0}(\bx)$, so that $J(\theta)=\mE\,m_\theta(X,Y)$ and $J_n(\theta)=\frac1n\sum_im_\theta(X_i,Y_i)$, where $(X,Y)$ and $(X_i,Y_i)$ are i.i.d.\ from $\mu_0\otimes\mu_1$. Let $F(\bx,\by)=1+\|\bx\|^2+\|\by\|^2$. Under $\mu_0\otimes\mu_1$ it is sub-exponential, since both marginals have Gaussian tails.

\begin{lemma}\label{lem:envelope}
There is $C$, depending only on $d$, $\varepsilon$ and $\gamma$, such that for $\theta,\theta'\in\Theta_{K,M,\gamma}$,
\[
|m_\theta(\bx,\by)|\le CM^2F(\bx,\by)+2\log K,\qquad |m_\theta(\bx,\by)-m_{\theta'}(\bx,\by)|\le CM^2F(\bx,\by)\,\|\theta-\theta'\|_\infty.
\]
\end{lemma}

\begin{proof}
$\log\rho_\theta=\operatorname{LSE}_k\ell_k$ with $\ell_k(\by)=c_k+\bfeta_k^\top\by-\frac12\by^\top\bLambda_k\by$, and Gaussian integration gives $\log\rho_{\theta,0}=\operatorname{LSE}_k\ell^0_k$ with
\[
\ell^0_k(\bx)=c_k-\tfrac12\log\det(\bI+\varepsilon\bLambda_k)-\frac{\|\bx\|^2}{2\varepsilon}+\frac\varepsilon2\bxi_k^\top(\bI+\varepsilon\bLambda_k)^{-1}\bxi_k,\qquad\bxi_k=\bx/\varepsilon+\bfeta_k.
\]
On $\Theta_{K,M,\gamma}$ we have $\|(\bI+\varepsilon\bLambda_k)^{-1}\|\le1/\gamma$, $|\log\det(\bI+\varepsilon\bLambda_k)|\le d\log\max(1/\gamma,1+\varepsilon dM)$, and $\|\bxi_k\|\le\|\bx\|/\varepsilon+\sqrt dM$. Hence $|\ell_k|,|\ell^0_k|\le CM^2F$, and $\max_k\ell_k\le\operatorname{LSE}_k\ell_k\le\max_k\ell_k+\log K$ gives the first bound. The function $\operatorname{LSE}$ is $1$-Lipschitz for the maximum norm, so the second bound follows from bounds on the partial derivatives of $\ell_k$ and $\ell^0_k$ in $(c_k,\bfeta_k,\bLambda_k)$ along the segment from $\theta$ to $\theta'$, which lies in the convex set $\Theta_{K,M,\gamma}$. These derivatives are $1$, $\by$ and $-\frac12\by\by^\top$ for $\ell_k$, and $1$, $\varepsilon(\bI+\varepsilon\bLambda_k)^{-1}\bxi_k$ and $-\frac\varepsilon2(\bI+\varepsilon\bLambda_k)^{-1}-\frac{\varepsilon^2}2(\bI+\varepsilon\bLambda_k)^{-1}\bxi_k\bxi_k^\top(\bI+\varepsilon\bLambda_k)^{-1}$ for $\ell^0_k$. Each is bounded by $CM^2F$.
\end{proof}

\emph{Proof of Theorem~\ref{thm:finite}.} The function $J$ is continuous on the compact set $\Theta=\Theta_{K,M,\gamma}$, by Lemma~\ref{lem:envelope} and dominated convergence, so it attains its maximum at some $\theta^\circ$. Then
\[
V^\star-J(\hat\theta_n)=\big(V^\star-J(\theta^\circ)\big)+\big(J(\theta^\circ)-J_n(\theta^\circ)\big)+\big(J_n(\theta^\circ)-J_n(\hat\theta_n)\big)+\big(J_n(\hat\theta_n)-J(\hat\theta_n)\big),
\]
where the third term is at most $\tau$. It suffices to bound $\mE\sup_\Theta|J_n-J|$. Let $N\subset\Theta$ be a $\delta$-net for the maximum norm with $\delta=1/n$; then $\log|N|\le p\log(3Mn)$. By Lemma~\ref{lem:envelope},
\[
\sup_\Theta|J_n-J|\le\max_{\theta\in N}|J_n(\theta)-J(\theta)|+CM^2\delta\Big(\frac1n\sum_iF(X_i,Y_i)+\mE F\Big),
\]
and the expectation of the last term is at most $CM^2/n$. For fixed $\theta$, the centered variable $m_\theta(X,Y)-J(\theta)$ has sub-exponential norm at most $C\kappa$, by Lemma~\ref{lem:envelope}. Bernstein's inequality and a union bound over $N$ \citep[Section~2.8]{vershynin2018high} give $\mE\max_N|J_n-J|\le C\kappa(\sqrt{\log|N|/n}+\log|N|/n)$. \qed

\emph{Proof of Corollary~\ref{cor:sieve}.} The potential constructed in the proof of Theorem~\ref{thm:tight} has $K$ components, $\bLambda_k=h^{-2}\bI$ with $h^{-2}=K^{1/d}/3$, $\|\bfeta_k\|=\|\bz\|/h^2\le RK^{1/d}$, and $|c_k|\le C(R^2+\log K)+R^2/(2h^2)\le CK^{1/d}\log K$, where $R=C_R\sqrt{\log K}$. So it lies in $\Theta_{K,M_K,1}$ with $M_K=C_0K^{1/d}\log K$, and $V^\star-\sup_{\Theta_{K,M_K,1}}J\le CK^{-1/d}(\log K)^2$. With $\kappa\le CK^{2/d}(\log K)^2$ and $p\le CK$, the last term of \eqref{eq:finite} is at most $CK^{2/d+1/2}(\log K)^2\sqrt{\log n/n}$. The choice $K_n\asymp n^{d/(d+6)}$ makes both terms of order $n^{-1/(d+6)}$, up to the stated logarithmic factor. \qed

\emph{Proof of Theorem~\ref{thm:asymp}.} Let $w_\theta(d\by\mid\bx)\propto q(0,\bx,1,\by)\rho_\theta(\by)\,d\by$. Differentiation under the integral sign, justified by Lemma~\ref{lem:envelope} near $\theta^\star$, gives
\[
\nabla_\theta\log\rho_{\theta,0}(\bx)=\mE_{w_\theta}[\nabla_\theta\log\rho_\theta\mid\bx],\qquad \nabla^2_\theta\log\rho_{\theta,0}(\bx)=\mE_{w_\theta}[\nabla^2_\theta\log\rho_\theta\mid\bx]+\mathrm{Cov}_{w_\theta}(\nabla_\theta\log\rho_\theta\mid\bx).
\]
At $\theta^\star$, $w_{\theta^\star}$ is the conditional law of $Y$ given $X$ under $\mu^\star$, whose second marginal is $\mu_1$. The terms with $\nabla^2_\theta\log\rho_\theta$ therefore cancel in $\nabla^2J(\theta^\star)=\mE_{\mu_1}\nabla^2\log\rho_{\theta^\star}-\mE_{\mu_0}\nabla^2\log\rho_{\theta^\star,0}$, leaving $-\nabla^2J(\theta^\star)=\bH$. If $\bv^\top\bH\bv=0$, then $\bv^\top\bs(Y)=\mE[\bv^\top\bs(Y)\mid X]$ $\mu^\star$-a.s. Since $\mu^\star$ has a positive density on $\bR^d\times\bR^d$, $\bv^\top\bs$ is then constant, and by linear independence $\bv=\mathbf0$; so $\bH\succ0$. Also $\nabla J(\theta^\star)=\mathbf0$, because $\theta^\star$ maximizes $J$ (Proposition~\ref{prop:regularity}).

Under $\mu_0\otimes\mu_1$, the gradient $\nabla_\theta m_{\theta^\star}(X,Y)=\bs(Y)-\mE[\bs(Y')\mid X']|_{X'=X}$ has independent terms. Its covariance is $\mathrm{Cov}_{\mu_1}(\bs)+\mathrm{Cov}_{\mu_0}(\mE[\bs\mid X])=(\bH+\bB)+\bB=\bSigma$, by the law of total variance under $\mu^\star$. Lemma~\ref{lem:envelope} shows that $\theta\mapsto m_\theta$ is Lipschitz near $\theta^\star$ with a square-integrable constant. Together with the second-order expansion of $J$ at $\theta^\star$, this gives the conditions of \citet[Theorem~5.23]{vandervaart1998asymptotic}, so $\sqrt n(\hat\theta_n-\theta^\star)=\bH^{-1}\frac1{\sqrt n}\sum_i\nabla m_{\theta^\star}(X_i,Y_i)+o_P(1)\Rightarrow\Nor(\mathbf0,\bH^{-1}\bSigma\bH^{-1})$. By Theorem~\ref{thm:stability} and Taylor's theorem,
\[
n\,D(\mQ^\star\|\mQ_{\hat R_n})=n\big(J(\theta^\star)-J(\hat\theta_n)\big)=\tfrac12\big(\sqrt n(\hat\theta_n-\theta^\star)\big)^{\!\top}\bH\big(\sqrt n(\hat\theta_n-\theta^\star)\big)+o_P(1).
\]
Writing the limit as $\frac12\bG^\top\bSigma^{1/2}\bH^{-1}\bSigma^{1/2}\bG$ with $\bG$ standard normal gives \eqref{eq:asymplaw}. The mean is $\frac12\mathrm{tr}(\bH^{-1}\bSigma)=\frac p2+\mathrm{tr}(\bH^{-1}\bB)$, and $\lambda_j\ge\frac12$ because $\bSigma\succeq\bH$. For pairs drawn from $\mu^\star$, the gradient $\bs(Y)-\mE[\bs(Y)\mid X]$ has covariance $\mE\,\mathrm{Cov}(\bs(Y)\mid X)=\bH$, and the same argument applies with $\bSigma=\bH$. \qed

\subsection{Proof of Theorem~\ref{thm:reduction}}\label{app:reduction}

From \eqref{eq:bridge} and \eqref{eq:factor},
\begin{equation*}
g_t(\bx,\bx_0,\bx_1)\,\mu(d\bx_0,d\bx_1)=\big[\rhoh_0(\bx_0)\,q(0,\bx_0,t,\bx)\,\lambda_0(d\bx_0)\big]\big[q(t,\bx,1,\bx_1)\,R(d\bx_1)\big],
\end{equation*}
since the factor $q(0,\bx_0,1,\bx_1)$ cancels. The right side is a product measure in $(\bx_0,\bx_1)$. Integrating gives \eqref{eq:denom}. The score depends only on $\bx_1$, and $\bs_{\bx_1}(t,\bx)\,q(t,\bx,1,\bx_1)=\nabla_{\bx}q(t,\bx,1,\bx_1)$, so Fubini's theorem and differentiation under the integral give \eqref{eq:num}. Taking the ratio gives \eqref{eq:reduced}, and \eqref{eq:reducedatoms} is the atomic case. \qed

\subsection{Proof of Proposition~\ref{prop:variance}}\label{app:variance}

By \eqref{eq:denom}, $\mE_\mu[g]=p_t(\bx)$, and $d\Pi_{\bx,t}/d\mu=g/p_t(\bx)$. Write
\[\hat\bu_N-\bu=\Big(N^{-1}\sum_i g_i\bz_i\Big)\Big/\Big(N^{-1}\sum_i g_i\Big).\]
 The summands $g_i\bz_i$ are i.i.d.\ with mean zero, because $\mE_\mu[g\bz]=p_t(\bx)\,\mE_{\Pi_{\bx,t}}[\bz]=\mathbf{0}$ by \eqref{eq:reduced}, and with covariance $\mE_\mu[g^2\bz\bz^\top]$. The central limit theorem, the law of large numbers for the denominator, and Slutsky's lemma give \eqref{eq:clt}, with $\bV=\mE_\mu[g^2\bz\bz^\top]/p_t(\bx)^2$. \qed

\bibliographystyle{plainnat}
\bibliography{refs}

\end{document}